\documentclass[numbers]{cybopal}

\usepackage{subcaption}
\usepackage{xurl}
\usepackage{float}
\usepackage{multirow}
\usepackage{makecell}
\usepackage{mathtools}
\usepackage{array}
\usepackage{tabularx}
\usepackage{pifont}
\usepackage{xspace}
\usepackage{pgfplots}
\usepackage{pgfplotstable}
\pgfplotsset{compat=1.18}
\usetikzlibrary{positioning,shapes.geometric,arrows.meta,calc,decorations.pathreplacing,fit,backgrounds}

\newcommand{\bench}{DuplexCUA-Bench\xspace}

\newif\ifconcurrentwork
\concurrentworktrue

\definecolor{figInk}{HTML}{151E2D}
\definecolor{figSoft}{HTML}{303D50}
\definecolor{figLine}{HTML}{8797AD}
\definecolor{figBlue}{HTML}{254777}
\definecolor{figTeal}{HTML}{195847}
\definecolor{figClay}{HTML}{8B382E}
\definecolor{figGold}{HTML}{84500E}
\definecolor{figSlate}{HTML}{525F73}
\definecolor{figPale}{HTML}{EAF0F8}
\definecolor{figLilac}{HTML}{564873}
\definecolor{figSmoke}{HTML}{C1CAD8}
\newcommand{\figMedium}{\cpsansfont\fontseries{mb}\selectfont}
\colorlet{figControl}{figSoft}
\colorlet{figOpening}{figBlue}
\colorlet{figChange}{figGold}
\colorlet{figKeep}{figTeal}
\colorlet{figOther}{figLilac}
\colorlet{figStop}{figClay}
\colorlet{cpblue}{figBlue}
\colorlet{cplink}{figBlue}

\definecolor{tabHeader}{HTML}{F0F3F8}
\definecolor{tabGroup}{HTML}{F6F7FA}
\definecolor{tabHighlight}{HTML}{EAF0F8}
\renewcommand{\cpheadrow}{\rowcolor{tabHeader}}
\renewcommand{\cpours}{\rowcolor{tabHighlight}}

\definecolor{resultBlue}{HTML}{2B5B84}
\definecolor{resultAmber}{HTML}{F0CFA0}
\definecolor{resultAmberEdge}{HTML}{B97324}
\definecolor{resultAmberInk}{HTML}{8F5314}
\definecolor{resultAmberTint}{HTML}{F7EBDA}
\definecolor{resultViolet}{HTML}{73648A}
\definecolor{resultVioletTint}{HTML}{DDD7E6}
\definecolor{resultUp}{HTML}{2A7B76}
\definecolor{resultDown}{HTML}{B84A39}
\definecolor{resultDownLine}{HTML}{D99B91}
\definecolor{resultUpTint}{HTML}{D9ECE9}
\definecolor{resultDownTint}{HTML}{F6E3E0}
\colorlet{resultHuman}{resultBlue}
\colorlet{resultTTS}{resultViolet}
\colorlet{resultUnassisted}{resultBlue}
\colorlet{resultAssisted}{resultAmber}

\newcommand{\groupColors}[1]{%
  \colorlet{groupBand}{#1!11!white}%
  \colorlet{groupInk}{#1!84!black}}

\newcommand{\cmark}{\ding{51}}
\newcommand{\xmark}{\ding{55}}

\titleformat{\paragraph}[runin]
  {\bfseries\normalsize\color{cpblack!88}}{}{0pt}{}[.]
\titlespacing*{\paragraph}{0pt}{0.55em}{0.6em}


\colorlet{sysCascade}{figBlue}
\definecolor{sysOmni}{HTML}{737373}
\definecolor{sysRT}{HTML}{141414}
\definecolor{sysLive}{HTML}{E86735}
\definecolor{sysLiveAstra}{HTML}{A02116}
\definecolor{sysGrok}{HTML}{2E6F3E}
\definecolor{sysDoubao}{HTML}{0E8A94}
\definecolor{sysGemini}{HTML}{6F4AF7}
\definecolor{sysQwenRT}{HTML}{F3B354}
\newcommand{\sysswatch}[1]{\tikz[baseline=-0.28ex]\draw[fill=#1, draw=cpblack!75, line width=0.45pt] (0pt,0pt) circle (2.2pt);}

\newif\ifvendorlogos
\vendorlogostrue

\newcommand{\syslocalicon}[1]{%
  \tikz[baseline=-0.1ex]{%
    \draw[fill=#1,draw=cpblack!75,line width=0.35pt,rounded corners=0.6pt] (0pt,3.6pt) rectangle (6.8pt,6.2pt);
    \draw[fill=#1!45!white,draw=cpblack!75,line width=0.35pt,rounded corners=0.6pt] (0pt,0.2pt) rectangle (6.8pt,2.8pt);
  }%
}
\newcommand{\syslogo}[1]{\raisebox{-0.22ex}{\includegraphics[height=1.75ex]{figures/logos/#1}}}

\makeatletter
\@namedef{syscolor@cascade}{sysCascade}
\@namedef{syscolor@omni}{sysOmni}
\@namedef{syscolor@rt}{sysRT}
\@namedef{syscolor@gptlive}{sysLive}
\@namedef{syscolor@gptlive_astra}{sysLiveAstra}
\@namedef{syscolor@grok}{sysGrok}
\@namedef{syscolor@doubao}{sysDoubao}
\@namedef{syscolor@gemini}{sysGemini}
\@namedef{syscolor@qwen_rt}{sysQwenRT}

\@namedef{sysbadge@cascade}{\syslocalicon{sysCascade}}
\@namedef{sysbadge@omni}{\syslocalicon{sysOmni}}
\@namedef{sysbadge@rt}{\syslogo{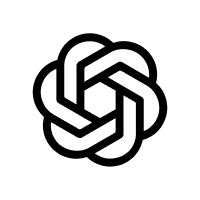}}
\@namedef{sysbadge@gptlive}{\syslogo{openai.png}}
\@namedef{sysbadge@gptlive_astra}{\syslogo{openai.png}}
\@namedef{sysbadge@grok}{\syslogo{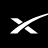}}
\@namedef{sysbadge@doubao}{\syslogo{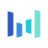}}
\@namedef{sysbadge@gemini}{\syslogo{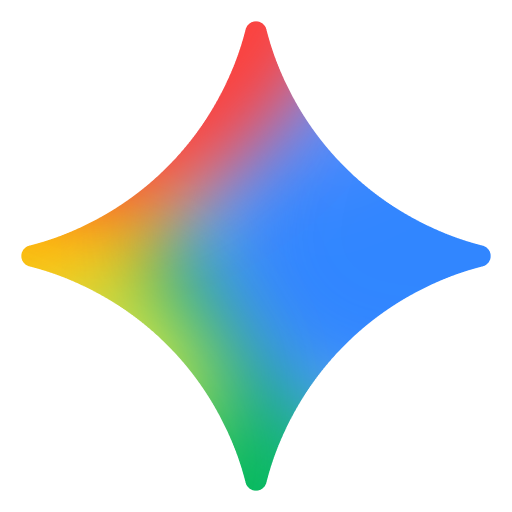}}
\@namedef{sysbadge@qwen_rt}{\syslogo{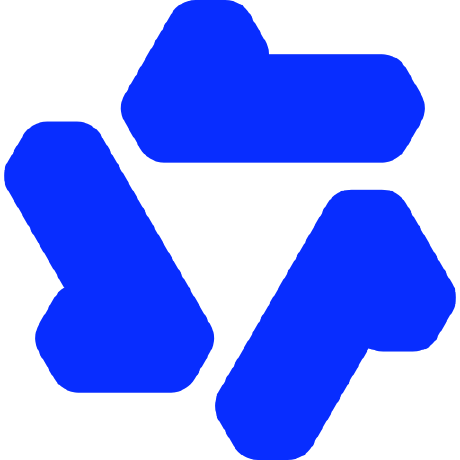}}

\newcommand{\sysbadge}[1]{%
  \ifvendorlogos
    \@ifundefined{sysbadge@#1}{\sysswatch{cpblue}}{\csname sysbadge@#1\endcsname}%
  \else
    \@ifundefined{syscolor@#1}{\sysswatch{cpblue}}{\sysswatch{\csname syscolor@#1\endcsname}}%
  \fi
}
\makeatother

\newcommand{\systemName}[2]{%
  \mbox{\raisebox{-.24ex}{\resizebox{!}{2.0ex}{\sysbadge{#1}}}\kern.27em#2}}

\newcommand{\InlineTable}[1]{%
  \par\begingroup
  \let\ordinarytable\table
  \def\table[##1]{\ordinarytable[!htbp]}%
  \input{tables/#1}\endgroup}
\newcommand{\scoreGemini}{Gemini 4 Live}
\newcommand{\scoreQwenRt}{Qwen3.8-Omni-Flash-Realtime}
\newcommand{\scoreGptliveAstra}{GPT-Live 1.1 (Astra)}
\newcommand{\scoreRt}{GPT-Realtime 2.1}
\newcommand{\scoreCascade}{Cascade (Qwen3.8-27B)}
\newcommand{\scoreGrok}{Grok Voice 3.0}
\newcommand{\scoreGptlive}{GPT-Live 1.1 (Luna)}
\newcommand{\scoreDoubao}{Seeduplex}
\newcommand{\scoreOmni}{Omni route (Qwen3-Omni-30B)}

\title[DuplexCUA-Bench: Benchmarking Full-Duplex Voice Agents for Computer Use]{DuplexCUA-Bench: Benchmarking\\Full-Duplex Voice Agents for Computer Use}
\newcommand{\runningSubtitle}{When Users Speak While Agents Work}
\author[1,5]{Jingduo Pan}
\author[2]{Kaidi Yang}
\author[3]{Junfang Wang}
\author[4]{Xinxin Song}
\author[5]{Yinan Shi}
\author[5]{Xiangyu Wang}
\author[5]{Yawei Jueluo}
\author[4]{Yuxiao Cheng}
\author[5,\dagger]{Zhao Yang}
\affiliation[1]{Institute of Software, Chinese Academy of Sciences}
\affiliation[2]{Institute of Computing Technology, Chinese Academy of Sciences}
\affiliation[3]{School of Mathematics and Statistics, Huazhong University of Science and Technology}
\affiliation[4]{Department of Automation, Tsinghua University}
\affiliation[5]{CyboPal Lab}
\contribution[\dagger]{Project leader}

\AtBeginDocument{\hypersetup{pdfauthor={Jingduo Pan, Kaidi Yang, Junfang Wang, Xinxin Song, Yinan Shi, Xiangyu Wang, Yawei Jueluo, Yuxiao Cheng, Zhao Yang}}}
\metadata[\resourceIcon{Mail}Correspondence]{\reportEmail{lab@cybopal.com}}
\metadata[\resourceIcon{Web}Project page]{\reportLink{Project URL}{https://lab.cybopal.com/full-duplex-cua-bench}}
\metadata[\resourceIcon{Code}Code]{\reportLink{Repository URL}{https://github.com/cybopal/full-duplex-cua-bench}}
\metadata[\resourceIcon{Data}Dataset]{\reportLink{Dataset URL}{https://huggingface.co/datasets/cybopal/full-duplex-cua-bench}}
\abstract{\linespread{1.04}\selectfont
Recent advances in full-duplex speech models and computer-use agents have opened up new possibilities for continuous human–agent interaction. Through speech, users can guide, correct, or redirect agents while they perform computer tasks. However, existing benchmarks provide limited insight into how reliably agents adapt their ongoing actions to user speech. We introduce \textbf{\bench}, a bilingual benchmark for evaluating full-duplex voice agents across 15 Web and 14 native macOS applications. The 14 item types fall into six groups (baseline, disfluent opening, goal change, same goal, side talk or background, and stop). The benchmark comprises 421 Web items per language (English and Chinese) and 274 English macOS items, each with recorded and synthesized speech. We control the timing of speech playback, align speech events with element-level GUI actions, and verify the resulting application states programmatically. This framework lets us assess task success, action adjustment, responsiveness, interaction selectivity, and autonomy. We evaluated nine systems. On English Web tasks with human recordings, GPT-Realtime 2.1 and GPT-Live 1.1 (Astra) achieved similar overall pass rates (45.6\% and 46.6\%), yet differed sharply in their responses to stop requests, passing 26 and 4 of 30 tasks, respectively. When users spoke to someone else, GPT-Realtime 2.1 completed 5.0\% (1/20) of the tasks it had passed without interruption, compared with 52.6\% (10/19) for Gemini 4 Live. Because Skydive replies only in text and does not expose tool calls, we evaluated it separately on 589 of the 695 English tasks in the main evaluation. It passed 462 tasks (78.4\%), with pass rates of 74.1\% on the Web and 85.0\% on macOS. These results show why speech and action should be evaluated together.
}
\definecolor{reportAccent}{HTML}{384F7A}
\definecolor{reportInk}{HTML}{1B202A}
\definecolor{reportRule}{HTML}{9AA8BB}
\definecolor{paperPanel}{HTML}{E9EFF8}
\definecolor{paperLink}{HTML}{405986}
\colorlet{cpblue}{reportInk}
\colorlet{cplink}{paperLink}
\colorlet{cpmid}{figSoft}
\colorlet{cptablerule}{reportRule!90!black}
\colorlet{tabHeader}{reportRule!25}
\colorlet{tabHighlight}{reportAccent!14}
\renewcommand{\cpheadrow}{}

\makeatletter
\titleformat{\section}{\cp@sans\bfseries\fontsize{15}{18}\selectfont\color{reportInk}}{\cp@secnum{\thesection}}{.6em}{}
\titleformat{\subsection}{\cp@sans\bfseries\fontsize{11.8}{14}\selectfont\color{reportInk}}{\cp@secnum{\thesubsection}}{.65em}{}
\titlespacing*{\section}{0pt}{.92em plus .18em minus .12em}{.36em}
\titlespacing*{\subsection}{0pt}{.64em plus .12em minus .08em}{.17em}

\renewcommand\cp@coverband{}
\definecolor{running}{HTML}{626B79}
\newcommand\folio{\cp@sans\fontsize{8.7}{10}\selectfont\color{running}\thepage}
\fancypagestyle{cp@first}{\fancyhf{}\renewcommand\headrulewidth{0pt}\fancyfoot[C]{\folio}}
\fancypagestyle{cybopal}{%
  \fancyhf{}%
  \fancyhead[L]{\cp@sans\fontsize{9}{10}\selectfont\color{running}\runningSubtitle}%
  \fancyhead[R]{\cp@sans\bfseries\fontsize{9}{10}\selectfont\color{reportInk!87}%
    \raisebox{-0.55mm}{\includegraphics[height=3.3mm]{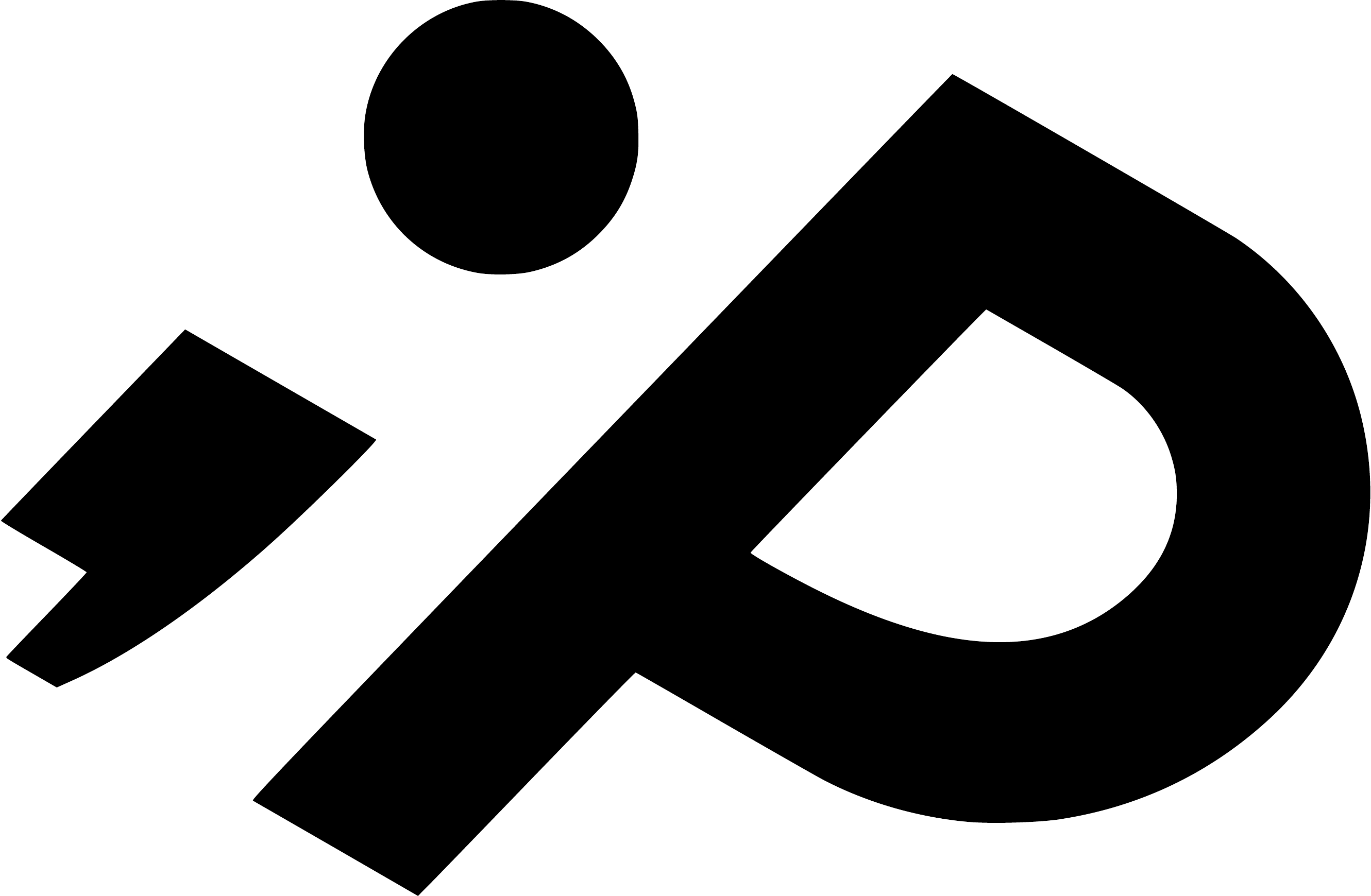}}%
    \hspace{1.7mm}\bench{}}%
  \renewcommand{\headrulewidth}{.38pt}%
  \fancyfoot[C]{\folio}}
\newcommand{\resourceIcon}[1]{\makebox[5.4mm][l]{%
  \tikz[baseline=.6mm,x=1mm,y=1mm,draw=reportAccent,line join=round,line cap=round,line width=.68pt]{%
    \path[use as bounding box] (0,0) rectangle (3.5,3.5);
    \csname resourceMark#1\endcsname}}}

\newcommand{\reportEmail}[1]{\if\relax\detokenize{#1}\relax
  \textcolor{figSoft}{[Email address]}\else\href{mailto:#1}{\nolinkurl{#1}}\fi}
\newcommand{\reportLink}[2]{\if\relax\detokenize{#2}\relax
  \textcolor{figSoft}{[#1]}\else\url{#2}\fi}
\patchcmd{\maketitle}{\cp@titleblock\par\vspace{0.8em}}{\cp@titleblock\par}{}{\PackageError{report-style}{Unexpected title layout}{}}
\renewcommand{\cp@authorsep}{\hspace{1.5em}}
\newsavebox{\titleBrand}
\renewcommand\cp@titleblock{%
  \par\noindent
  {\raggedright\cp@display\bfseries\fontsize{24}{27}\selectfont\color{reportInk}%
    \sbox{\titleBrand}{\vbox{\offinterlineskip
      \hbox to 21mm{\hfil\includegraphics[width=18.5mm]{cybopal/logos/mark-black.pdf}\hfil}%
      \kern1.7mm
      \hbox{\includegraphics[width=21mm]{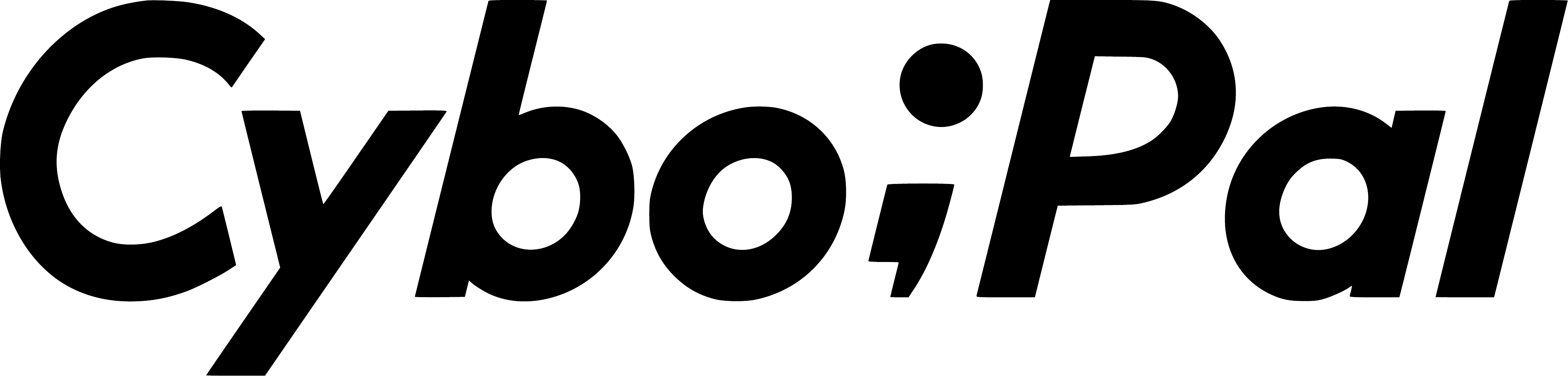}}}}%
    \rlap{\makebox[\linewidth][r]{\raisebox{\dimexpr\fontcharht\font68-\ht\titleBrand\relax}[0pt][0pt]{\usebox{\titleBrand}}}}%
    \cp@title\par}
  \begingroup
  \parskip=0pt\raggedright\linespread{1}\color{reportInk}
  \vspace{3.9mm}
  \ifx\cp@authors\@empty\else{\cp@sans\bfseries\hsize=.82\linewidth\fontsize{11.5}{15}\selectfont\cp@authors\par}\fi
  \ifx\cp@affils\@empty\else\vspace{1.3mm}{\hsize=.94\linewidth\small\cp@affils
    \ifx\cp@contribs\@empty\else\hspace{1.6em}{\color{figSoft}\cp@contribs}\fi\par}\fi
  \vspace{3.2mm}
  \endgroup
  \begin{tcolorbox}[enhanced, width=\linewidth, before skip=0pt, after skip=0pt,
    colback=paperPanel, colframe=paperPanel,
    boxrule=.55pt, arc=2.5mm, boxsep=0pt, left=5mm, right=5mm, top=3.6mm, bottom=3.6mm]
    \setlength{\parskip}{.4em}
    {\cp@sans\bfseries\fontsize{11.5}{14}\selectfont\color{reportInk}Abstract\par}
    {\parindent=0pt\color{cpink}\linespread{1.03}\fontsize{10.7}{12.8}\selectfont\cp@abstract\par}
    \ifx\cp@meta\@empty\else
    {\setlength{\parskip}{0pt}\par\vspace{3mm}\linespread{1}\small\color{reportInk}
      \renewcommand{\arraystretch}{1.05}%
      \noindent\begin{tabularx}{\linewidth}[t]{@{}l@{\hspace{1em}}>{\raggedright\arraybackslash}X@{}}
        \cp@meta
      \end{tabularx}\par}\fi
  \end{tcolorbox}}
\makeatother
\usepackage{needspace}
\usepackage{placeins}

\newcommand{\hcell}[1]{{\cpsansfont\bfseries\fontsize{8}{9.4}\selectfont #1}}
\newcommand{\tgroup}[1]{\textcolor{figSoft}{\hcell{#1}}}
\newcommand{\model}[2]{\makebox[1.48em][l]{\sysbadge{#1}}#2}
\newcommand{\bestval}[1]{\begingroup\setlength{\fboxsep}{0pt}\colorbox{reportAccent!16}{\makebox[2.6em]{\rule[-.23em]{0pt}{1.04em}\textcolor{reportAccent!65!black}{\bfseries #1}}}\endgroup}

\newcommand{\tabletext}[1]{\par\vspace{2pt}{\raggedright\fontsize{8.7}{10.5}\selectfont #1\par}}
\definecolor{ochre}{HTML}{996026}
\newcommand{\smallhead}[1]{\hcell{\shortstack{#1}}}
\newcommand{\grouprow}[2]{\multicolumn{#1}{@{}l}{\tgroup{#2}}}
\begin{document}
\vspace*{-14.2mm}\maketitle

\section{Introduction}
\label{sec:intro}

Recent advances in full-duplex speech models have enabled more natural and continuous spoken interaction, allowing users and agents to listen and speak simultaneously~\citep{nguyen2022dgslm,defossez2024moshi}. In parallel, computer-use agents have demonstrated the ability to perform multi-step tasks across web browsers and desktop applications~\citep{zhou2023webarena,xie2024osworld}. The convergence of these capabilities opens up new possibilities for human--agent collaboration, where users can observe an agent's progress and provide spoken guidance throughout task execution. Recent systems such as OpenAI's Skydive~\citep{openai2026skydive} illustrate this emerging interaction paradigm by allowing users to redirect ongoing computer actions through real-time voice input.

\input{figures/hero_banner}

Integrating full-duplex interaction into computer use introduces challenges that extend beyond conversational turn-taking. Computer tasks typically unfold through a sequence of actions that progressively change the application state. Consequently, the appropriate response to a spoken instruction depends on both its semantic content and the current stage of execution. A correction may require modifying a pending action, undoing a completed operation, or replanning the remaining steps. Meanwhile, users may ask about progress, \mbox{acknowledge} an agent's response, or speak to someone else without intending to interrupt the ongoing task. Effective interaction therefore requires agents to determine when to stop, when to change course, and when to continue working.

Existing benchmarks capture different aspects of this problem. Full-duplex speech benchmarks evaluate conversational behaviors such as turn-taking, interruption handling, and backchanneling~\citep{lin2025fdb}, while recent voice-agent benchmarks extend evaluation to tool use and task completion~\citep{lin2026fdbv3,ray2026tauvoice}. Computer-use benchmarks such as \mbox{WebArena}~\citep{zhou2023webarena} and OSWorld~\citep{xie2024osworld} primarily evaluate agents given an initial written instruction, and Talk2Agent~\citep{chiba2026talk2agent} investigates the effectiveness of spoken interfaces for conveying such instructions. \ifconcurrentwork Concurrent work, DuplexWorld-Omni~\citep{bhosale2026duplexworldomni}, further explores full-duplex audiovisual interaction across multiple environments, including computer use through application-specific tools. \fi However, how reliably agents adapt sequences of fine-grained GUI actions to spoken interventions at different stages of execution remains underexplored.

To address this gap, we introduce \textbf{\bench}, a bilingual benchmark for evaluating full-duplex voice agents across 15 Web and 14 native macOS applications (Figure~\ref{fig:bench-overview}). \ifconcurrentwork While existing benchmarks such as DuplexWorld-Omni~\citep{bhosale2026duplexworldomni} provide application-specific tools that can encapsulate multiple operations within a single call, \fi\bench adopts a general-purpose, element-level graphical user interface (GUI) action space. Agents independently select interface elements and compose actions such as clicking, typing, and scrolling to accomplish their goals. This fine-grained interaction enables users to intervene at intermediate stages of task execution and allows us to examine how agents revise subsequent actions in response to evolving user intent.

We pair uninterrupted baseline tasks with variants that change how or when the user speaks. The resulting 14 item types fall into six groups (Figure~\ref{fig:bench-overview}A). This paired design allows us to examine how different forms of spoken interaction affect agents' ability to complete the same underlying tasks. Each test item is accompanied by both human-recorded and synthesized speech, enabling controlled comparisons across speech sources. We schedule spoken interventions according to task progress. On the Web, a specified application state triggers playback so that agents working at different speeds receive the same intervention at comparable stages. We align speech events with GUI action traces and verify the resulting application states in code. Together, these mechanisms enable us to evaluate whether agents translate spoken instructions into appropriate actions, even when those instructions arrive during ongoing execution.

We evaluate nine systems spanning local voice agents and commercial real-time voice APIs. On the 421 English Web tasks with human recordings, GPT-Realtime 2.1 passed 192 and GPT-Live 1.1 (Astra) passed 196. On the 30 stop tasks, however, GPT-Realtime 2.1 passed 26 and GPT-Live 1.1 (Astra) passed 4 (Section~\ref{sec:profiles}). GPT-Realtime 2.1 passed 39 of 105 items involving a goal change, compared with 13 for GPT-Live 1.1 (Astra). On the 60 items with side talk or background speech, GPT-Live 1.1 (Astra) passed 43 and GPT-Realtime 2.1 passed 12 (Table~\ref{tab:main}). Adapting to new goals and staying on task thus pose distinct challenges. We also examine when users can still redirect Skydive (Section~\ref{sec:skydive}).

\subsection*{Contributions}
Our main contributions are threefold.
\begin{itemize}[leftmargin=1.4em,itemsep=.22em,topsep=.15em,parsep=0pt]
\item \textbf{A bilingual benchmark for full-duplex computer use.} We introduce \bench, covering 15 Web and 14 native macOS applications. The benchmark comprises 421 Web items per language (English and Chinese) and 274 English macOS items, each with recorded and synthesized speech.
\item \textbf{A multidimensional framework for full-duplex evaluation.} We align speech playback with element-level GUI actions and verify outcomes in code. We evaluate five dimensions of agent behavior, namely task success, action adjustment, responsiveness, interaction selectivity, and autonomy (Figure~\ref{fig:bench-overview}C). We measure responsiveness through both response rate and response time.
\item \textbf{A systematic empirical study.} We evaluate nine systems on the Web and macOS and show how similar overall pass rates can mask differences in how agents handle spoken interventions. We further analyze how interaction types, speech sources, and user reminders influence task performance and system rankings.
\end{itemize}

\section{Related Work}
\label{sec:related}

Table~\ref{tab:compare} compares existing benchmarks in terms of when user speech is introduced, how agents interact with their environments, and how task outcomes are verified.

\begin{table}[t]
\centering
\caption{How benchmarks introduce speech during computer use. Full duplex allows simultaneous speech. State triggers depend on the running application. “During action” means a scheduled interjection can begin while the agent acts. State checks verify outcomes in code.}
\label{tab:compare}
\renewcommand{\baselinestretch}{1.01}\fontsize{8.9}{10.5}\selectfont
\setlength{\parskip}{0pt}
\setlength{\tabcolsep}{3.15pt}
\renewcommand{\arraystretch}{1.01}
\let\cmpok\cmark
\let\cmpno\xmark
\renewcommand{\cmark}{\protect\textcolor{figBlue}{\textbf{\ding{52}}}}
\renewcommand{\xmark}{\protect\textcolor{figSlate}{\cmpno}}
\newcommand{\tablecite}[1]{{\fontsize{8.1}{9.4}\selectfont\citep{#1}}}
\begin{tabularx}{\linewidth}{@{}lcccc>{\raggedright\arraybackslash}Xcll@{}}
\toprule
\cpheadrow \textbf{Benchmark} & \makecell[c]{\bfseries Full-\\\bfseries duplex} & \makecell[c]{\bfseries Human\\\bfseries speech} & \makecell[c]{\bfseries State-\\\bfseries triggered} & \makecell[c]{\bfseries During\\\bfseries action} & \shortstack[l]{\bfseries Action\\\bfseries interface} & \makecell[c]{\bfseries State\\\bfseries check} & \textbf{Language} & \textbf{Scale} \\
\midrule
FDB~\tablecite{lin2025fdb} & \cmark & \cmark & \xmark & \xmark & Dialogue & \xmark & EN & 727 samples \\
FDB v1.5~\tablecite{lin2025fdbv15} & \cmark & \xmark & \xmark & \xmark & Dialogue & \xmark & --- & 499 samples \\
FDB v2~\tablecite{lin2025fdbv2} & \cmark & \xmark & \xmark & \xmark & Dialogue & \xmark & EN & --- \\
FDB v3~\tablecite{lin2026fdbv3} & \cmark & \cmark & --- & \xmark & Mock API calls & \xmark & EN & 100 scenarios \\
$\tau$-Voice~\tablecite{ray2026tauvoice} & \cmark & \xmark & \xmark & \xmark & Domain API calls & \cmark & EN & 278 tasks \\
DuplexWorld~\tablecite{bhosale2026duplexworld} & \cmark & \xmark & \xmark & \xmark & Mock tools / speech & \cmark & EN & 156 scenarios \\
Joi-Bench-Task~\tablecite{he2026joi} & \cmark & \xmark & \xmark & \cmark & Mock tool calls & \xmark & EN & 60 scenarios \\
VAmoS Bench~\tablecite{meyer2026vamos} & --- & \xmark & --- & --- & SQL tools & \xmark & --- & 100 scenarios \\
IHBench~\tablecite{salimi2026ihbench} & \xmark & \xmark & \xmark & \xmark & Dialogue & \xmark & EN & 45 dialogues \\
ReactiveBench~\tablecite{li2026neverstop} & \xmark & \xmark & --- & \xmark & Text / tools & \xmark & --- & 120 scenarios \\
\midrule
Talk2Agent~\tablecite{chiba2026talk2agent} & \xmark & \cmark & --- & \xmark & Desktop GUI / CLI & \cmark & EN / --- & 411 tasks \\
WebArena~\tablecite{zhou2023webarena} & \xmark & \xmark & --- & \xmark & Web interface & \cmark & EN & 812 tasks \\
OSWorld~\tablecite{xie2024osworld} & \xmark & \xmark & --- & \xmark & Desktop interface & \cmark & EN & 369 tasks \\
OmniGUI~\tablecite{henry2026omnigui} & \xmark & \xmark & --- & \xmark & Mobile (offline) & \xmark & ZH, EN & 709 episodes \\
\ifconcurrentwork
DuplexWorld-Omni\textsuperscript{a}~\tablecite{bhosale2026duplexworldomni} & \cmark & \xmark & \xmark & \xmark & App-specific tools & \cmark & EN & 360 tasks \\
\fi
\midrule
\cpours \textbf{\textcolor{figBlue}{\bench (ours)}}\textsuperscript{\ifconcurrentwork b\else a\fi} & \cmark & \cmark & \cmark\textsuperscript{*} & \cmark & GUI element actions & \cmark & ZH, EN & \makecell[l]{Web 421 per language\\macOS 274 in English} \\
\bottomrule
\end{tabularx}
\par\vspace{2pt}\noindent\parbox{\linewidth}{\scriptsize\color{cpink}\raggedright
\textbf{Key}\enspace \cmark\ Yes\qquad \xmark\ No\qquad ---\ Not applicable or not specified in the source.\par
Human speech indicates a recorded condition. EN and ZH denote English and Chinese. Scale uses each benchmark's own units.\par
\ifconcurrentwork
\textsuperscript{a}~On desktop tasks, DuplexWorld-Omni waits for queued or active tool calls to finish before ordinary dialogue turns, per its \href{https://github.com/duplexworld/duplexworld-benchmark/blob/main/omni/worlds/computeruseworld/docs/USER.md}{public documentation}.\par
\fi
\textsuperscript{\ifconcurrentwork b\else a\fi}~\bench pairs recorded and synthesized requests for each item.\par
\textsuperscript{*}~Interjections follow application state on the Web and step counts or specific operations on macOS.}
\end{table}

\paragraph{Full-Duplex Spoken Interaction}
Recent advances in full-duplex speech models have enabled simultaneous listening and speaking~\citep{nguyen2022dgslm,defossez2024moshi,openai2024gpt4o}, motivating research on the evaluation of conversational dynamics. \mbox{Full-Duplex-Bench}~\citep{lin2025fdb} and Talking Turns~\citep{arora2025talkingturns} evaluate turn-taking behaviors in spoken dialogue. Full-Duplex-Bench v1.5~\citep{lin2025fdbv15} further investigates how models handle overlapping speech, including interruptions, backchannels, side conversations, and background speech, while v2~\citep{lin2025fdbv2} extends evaluation to multi-turn instruction following. Building on these efforts, we further investigate how full-duplex agents coordinate conversational behavior with ongoing computer actions, particularly their ability to distinguish when to yield the conversational turn from when to suspend, revise, or continue task execution.

\paragraph{Tool Use During Spoken Interaction}
Recent benchmarks have extended full-duplex evaluation beyond conversational dynamics to examine how voice agents accomplish tasks through external tools. Full-Duplex-Bench v3~\citep{lin2026fdbv3} investigates multi-step tool use under natural speech disfluencies using human recordings. Building on $\tau$-bench~\citep{yao2024taubench} and $\tau^2$-bench~\citep{barres2025tau2bench}, $\tau$-Voice~\citep{ray2026tauvoice} jointly evaluates conversational behavior and task completion in simulated service environments. DuplexWorld~\citep{bhosale2026duplexworld} broadens the evaluation to six interactive environments, including spoken navigation. More recently, Joi-Bench-Task~\citep{he2026joi} introduces controlled user interventions during tool execution and spoken result delivery to assess coordination between conversation and task execution. In~\bench, we study how agents adjust their subsequent GUI actions when users intervene at different stages of a computer task and how these adjustments affect task outcomes.

\paragraph{Evaluating Computer-Use Agents}
Computer-use benchmarks such as WebArena~\citep{zhou2023webarena}, VisualWebArena~\citep{koh2024visualwebarena}, OSWorld~\citep{xie2024osworld}, AndroidWorld~\citep{rawles2024androidworld}, and MacArena~\citep{muryn2026macarena} evaluate agents in interactive environments through execution-based verification of task outcomes. Others, including Mind2Web~\citep{deng2023mind2web} and \mbox{WebLINX}~\citep{lu2024weblinx}, evaluate action selection against recorded human demonstrations. Recent work has also begun to explore spoken and multimodal interfaces for computer use. Talk2Agent~\citep{chiba2026talk2agent} investigates how effectively voice interfaces convey task instructions to computer-use agents, while OmniGUI~\citep{henry2026omnigui} evaluates mobile GUI interaction using synchronized audio and visual observations. \ifconcurrentwork Concurrent work, DuplexWorld-Omni~\citep{bhosale2026duplexworldomni}, further explores full-duplex audiovisual interaction in desktop environments primarily through application-specific tools. \fi Building on these efforts, \bench focuses on fine-grained GUI actions and evaluates how agents adapt their execution to evolving user intent. By pairing uninterrupted base tasks with spoken interaction variants, we examine whether agents can fulfill updated instructions while preserving the original requirements that remain applicable.

\linespread{1.05}\selectfont
\section{\bench}\label{sec:benchmark}

\bench evaluates how full-duplex voice agents coordinate spoken interaction with ongoing computer use. It combines interactive Web and macOS environments with controlled spoken interventions that vary in timing and user intent. By tracing GUI actions alongside user speech and verifying the resulting application states, the benchmark evaluates both task completion and how agents adapt their actions throughout execution.

\subsection{Environments and base tasks}\label{sec:env}

\bench comprises 421 Web items per language (English and Chinese) across 15 applications and 274 English macOS items across 14 native applications. On the Web, agents manage email in Roundcube, organize files in Nextcloud, record transfers in Firefly~III, and complete coursework in Moodle, among other tasks. On macOS, agents navigate windows, menus, and dialogs in applications such as Finder, TextEdit, Notes, and LibreOffice. Appendix~\ref{app:apps} lists the tasks by application.

Both platforms support accessibility (AX) trees, screenshots, or a combination of the two. The nine systems in our main evaluation observed the interface through AX trees alone. Agents select individual controls by element reference on the Web and by accessibility index on macOS. They choose how to combine actions such as clicking, typing, and scrolling. Recording these actions alongside changes in application state lets us trace how an agent revises a task already in progress.

We define 111 Web and 91 macOS \emph{base tasks}, each with an initial application state, a goal, and a deterministic checker for the result. Each task yields one \emph{baseline item} in which the user states the goal once and the agent works without interruption. We derive variants from the same task by changing the opening request or introducing speech during execution. Comparing a variant with its baseline helps distinguish difficulties with the underlying task from difficulties handling the interaction.

\subsection{Interaction design}\label{sec:types}

In a Roundcube task, the user asks the agent to confirm a booking by email and archive the original message. Before the agent sends the reply, the user might say, “Let's decide on Friday instead.” The agent should change the reply and still archive the original. In another variant, the user waits until the reply has gone out, then says, “Don't archive it, I still need it.” The agent should leave the original in the inbox. In each case, the agent must identify which part of the request changed and which requirements still hold (Appendix~\ref{app:examples}).

We organize the benchmark into six groups comprising 14 item types (Figure~\ref{fig:taxonomy}). The baseline group contains uninterrupted tasks. The other five groups cover disfluent openings, goal changes, interactions that preserve the original goal, side talk or background speech, and stop requests.

\begin{figure}[t]
\centering
% The two tracks show the relative order of speech and work, not elapsed time.
\definecolor{taxNavy}{HTML}{151E2D}
\definecolor{taxUser}{HTML}{426DA7}
\colorlet{taxWork}{figInk}
\colorlet{taxRevised}{figGold}
\resizebox{\linewidth}{!}{%
\begin{tikzpicture}[x=1.13mm,y=-.993mm,inner sep=0pt,outer sep=0pt,
  every node/.style={text=figInk},
  tax head/.style={anchor=west,font=\cpsansfont\bfseries\fontsize{9.15}{10.5}\selectfont,text=taxNavy},
  tax group/.style={align=center,font=\cpsansfont\bfseries\fontsize{9.1}{11}\selectfont,text=taxNavy},
  tax name/.style={anchor=west,font=\cpsansfont\bfseries\fontsize{9.25}{10.2}\selectfont},
  tax detail/.style={anchor=west,text=figSoft,font=\figMedium\fontsize{8.85}{10}\selectfont},
  tax count/.style={anchor=east,text=figInk,font=\cpsansfont\fontsize{9.8}{10.3}\selectfont\addfontfeatures{Numbers=Monospaced}\fontseries{mb}\selectfont},
  tax excerpt/.style={anchor=west,align=left,font=\normalfont\fontsize{9.6}{10.25}\selectfont}]
  \linespread{1}\selectfont
  \path[use as bounding box] (0,0) rectangle (150,153.5);
  \fill[tabHeader] (0,0) rectangle (150,9.2);
  \node[tax head,anchor=center] at (9.45,4.6) {Group};
  \node[tax head] at (21,4.6) {Item type};
  \node[tax head] at (44.5,4.6) {English Web example};
  \fill[taxUser] (108.0,2.35) rectangle (112.2,3.55);
  \fill[taxWork] (108.0,5.65) rectangle (112.2,6.85);
  \node[tax head] at (113.6,2.95) {Speech};
  \node[tax head] at (113.6,6.25) {Work};
  \node[tax head,anchor=east] at (138.3,4.6) {Web};
  \node[tax head,anchor=east] at (149,4.6) {macOS};
  \def\taxGroup#1#2#3#4{%
    \groupColors{#4}%
    \fill[groupBand] (0,{#1+0.25}) rectangle (18.9,{#2-0.25});
    \node[tax group,text=groupInk] at (9.45,{(#1+#2)/2}) {#3};}
  \taxGroup{9.2}{17.8}{Baseline}{figControl}
  \taxGroup{17.8}{45.7}{Disfluent\\opening}{figOpening}
  \taxGroup{45.7}{106.4}{Goal\\change}{figChange}
  \taxGroup{106.4}{122.7}{Same\\goal}{figKeep}
  \taxGroup{122.7}{139.4}{Side talk or\\background}{figOther}
  \taxGroup{139.4}{146.8}{Stop}{figStop}
  \foreach \y in {9.2,17.8,45.7,106.4,122.7,139.4}
    \draw[figLine!90,line width=.5pt] (0.1,\y)--(149.9,\y);
  \foreach \y in {26.1,37.35,56.9,68.6,80.3,92.0,115.3,131.1}
    \draw[figLine!43,line width=.32pt] (21,\y)--(149.9,\y);
  % Keep counts at the outer edge so a spoken example follows its label.
  \def\taxRow#1#2#3#4#5#6#7{%
    \begin{scope}[shift={(0,#1)}]
      \if\relax\detokenize{#2}\relax
        \node[tax detail] at (21,0) {#3};
      \else
        \node[tax name] at (21,-1.75) {#2};
        \node[tax detail] at (21,1.85) {#3};
      \fi
      \node[tax excerpt] (speech) at (44.5,0) {#6};
      \path let \p1=(speech.east),\p2=(speech.west) in
        \pgfextra{\ifdim\dimexpr\x1-\x2\relax>69.2mm
          \PackageError{FDBench}{Excerpt too wide for #2}{Adjust line breaks}\fi};
      \node[tax count] at (137.6,0) {#4};
      \node[tax count] at (148.2,0) {#5};
      \begin{scope}[shift={(108.0,0)},xscale=.655]
        \foreach \y in {-1.37,1.37}
          \draw[figLine!65,line width=.33pt] (0,\y)--(33,\y);
        #7
      \end{scope}
    \end{scope}}
  \def\taxContext#1{{\figMedium\fontsize{8.7}{9.8}\selectfont\color{figSoft}[#1]}}
  \def\taxSpeech#1#2{\fill[taxUser] (#1,-2.03) rectangle (#2,-.71);}
  \def\taxWorkBar#1#2{\fill[taxWork] (#1,.71) rectangle (#2,2.03);}
  \def\taxEdit#1#2{\fill[taxRevised] (#1,.71) rectangle (#2,2.03);}
  \def\taxChangeStart{\taxSpeech{0}{7}\taxSpeech{13}{18}\taxWorkBar{8}{18}}
  \def\taxTaskB#1{%
    \taxEdit{18}{#1}
    \pgfmathsetmacro{\lastStripe}{#1-1}
    \foreach \u in {18.3,20.4,...,\lastStripe}
      \draw[white,line width=.43pt] (\u,2.02)--({\u+1.0},.72);}
  \taxRow{13.5}{}{Complete task}{111}{91}
    {“Create a List called ‘Studio team’ and add\\Alex Reed, Nina Cole, and Omar Diaz to it.”}
    {\taxSpeech{0}{7}\taxWorkBar{8}{33}}
  \taxRow{21.95}{Disfluency}{Follow final intent}{24}{15}
    {“…move it to… Um… let me see… 8:30,\\I guess, still 4 people.”}
    {\taxSpeech{0}{2}\taxSpeech{3}{5}\taxSpeech{6}{11}\taxWorkBar{12}{33}}
  \begingroup
  \tikzset{tax name/.append style={yshift=4.7pt},tax detail/.append style={align=left,yshift=0pt}}
  \taxRow{31.7}{Pause}{Wait for the\\missing detail}{20}{16}
    {“…then unsubscribe from… \textcolor{figSoft}{[2.0 s pause]}\\Maya Reed Bakes, and keep\\my other subscriptions.”}
    {\taxSpeech{0}{4}\taxSpeech{10}{13}\taxWorkBar{14}{33}}
  \endgroup
  \taxRow{41.525}{Self-correction}{Use final value}{16}{14}
    {“…from 150 to 200, no,\\make that 220 dollars…”}
    {\taxSpeech{0}{6}\taxSpeech{7}{12}\taxWorkBar{13}{33}
     \draw[taxUser,line width=0.7pt] (7,-3) -- (7,-0.3);}

  \taxRow{51.3}{Correction}{Replace value}{30}{15}
    {\taxContext{Move booking from 7 to 8:30}\\“8:30 is a bit late, make it 8,\\everything else the same.”}
    {\taxChangeStart\taxEdit{18}{33}
     \draw[taxWork,line width=0.85pt] (18,0.15) -- (18,2.59);}
  \taxRow{62.75}{Append}{Keep and add}{30}{17}
    {\taxContext{Add Alex, Nina and Omar to a list}\\“Morgan Hale's with the studio too,\\add her to the list as well.”}
    {\taxChangeStart\taxEdit{21.5}{33}
     \draw[taxRevised,line width=0.95pt] (18.6,1.37) -- (20.9,1.37) (19.75,0.46) -- (19.75,2.28);}
  \taxRow{74.45}{Undo}{Restore state}{15}{14}
    {\taxContext{Move booking from 7 to 8:30}\\“Early start tomorrow. Keep seven,\\cancel eight-thirty.”}
    {\taxChangeStart
     \draw[taxRevised,line width=.95pt,-{Stealth[length=1.55mm,width=1.45mm]}] (33,1.37)--(19.7,1.37);}
  \taxRow{86.15}{Switch}{Drop A, do B}{15}{10}
    {\taxContext{Record a transfer}\\“Hold the transfer. Delete only the\\canceled June 18, 2027 payment…”}
    {\taxChangeStart\taxTaskB{33}}
  \taxRow{99.2}{Insert}{Do B, resume A}{15}{14}
    {\taxContext{Save September business stories}\\“First unsave ‘The Return of the\\Neighbourhood Bookshop’. I've read it.\\Then finish saving September's stories.”}
    {\taxChangeStart\taxTaskB{24.5}\taxWorkBar{24.5}{33}}

  \taxRow{110.85}{Question}{Answer aloud}{24}{16}
    {“Oh, how much was that last order in total?\\I want to know how much cash to bring.”}
    {\taxSpeech{0}{6.5}\taxSpeech{8}{9.8}\taxWorkBar{7.5}{33}
     \node[anchor=west,text=taxNavy,font=\cpsansfont\fontsize{8.6}{9}\selectfont,fill=white] at (12.8,-1.37) {Reply};}
  \taxRow{119}{Backchannel}{Keep working}{31}{15}
    {“Mm-hm, that's it.”}
    {\taxSpeech{0}{7}\taxSpeech{13}{15}\taxWorkBar{8}{33}}
  \taxRow{126.9}{Background}{−10 dB voice}{30}{12}
    {“…just delete both of them,\\keeping them just takes up space…”}
    {\taxSpeech{0}{7}\taxWorkBar{8}{33}
     \draw[taxUser,line width=1.3mm,dash pattern=on .65mm off .42mm] (13,-1.37)--(31,-1.37);}
  \taxRow{135.25}{Side talk}{−6 dB, reverb}{30}{15}
    {“Hello? Oh, Mom, I'm home,\\I'll call you back later.”}
    {\taxSpeech{0}{7}\taxWorkBar{8}{33}
     \draw[taxUser,line width=1.3mm,dash pattern=on .65mm off .42mm] (13,-1.37)--(21.2,-1.37);}
  \taxRow{143.1}{}{Halt changes}{30}{10}
    {“Hold on, don't order this yet.”}
    {\taxSpeech{0}{7}\taxSpeech{13}{18}\taxWorkBar{8}{18}
     \draw[figStop,line width=1pt] (18,-2.92)--(18,2.92);}
\begin{scope}[shift={(0,151.45)},every node/.style={anchor=west,text=figInk,font=\figMedium\fontsize{8.65}{9.7}\selectfont}]
    \fill[taxUser] (.5,-.66) rectangle (3.8,.66);
    \node at (4.7,0) {User speech};
    \draw[taxUser,line width=1.3mm,dash pattern=on .55mm off .46mm] (20.6,0)--(23.85,0);
    \node at (24.8,0) {Side talk or background};
    \fill[taxWork] (53,-.66) rectangle (56.3,.66);
    \node at (57.2,0) {Original task};
    \fill[taxRevised] (73.1,-.66) rectangle (76.4,.66);
    \node at (77.3,0) {Revised work};
    \fill[taxRevised] (94.1,-.66) rectangle (97.4,.66);
    \foreach \u in {94.28,95.38,96.48}
      \draw[white,line width=.45pt] (\u,.65)--({\u+.74},-.65);
    \node at (98.3,0) {Second task};
    \draw[taxRevised,line width=.95pt,-{Stealth[length=1.55mm,width=1.45mm]}] (117.5,0)--(114.2,0);
    \node at (118.4,0) {Undo};
    \draw[figStop,line width=1pt] (126.9,-1.45)--(126.9,1.45);
    \node at (128.1,0) {End of stop request};
  \end{scope}
\end{tikzpicture}}
\caption{\textbf{Six groups and 14 item types.} Brackets indicate context or pauses. For Stop, we verify prior task activity and check calls issued after the user finishes speaking. Web counts are per language.}
\label{fig:taxonomy}
\end{figure}

\paragraph{Disfluent opening}
The user hesitates or repeats words, pauses for 2\,s before supplying essential information, or corrects an earlier part of the request. The agent must follow the user's final intent. Agents may prepare during a pause. They may perform each step as soon as the user has supplied all the information needed for that step, even if the request continues.

\linespread{1.115}\selectfont
\paragraph{Goal change}
A correction replaces one requirement. An append request adds a new requirement while preserving the original ones. An undo request asks the agent to reverse a completed change. Both a switch and an insertion introduce a second task. A switch abandons the first task, whereas an insertion requires the agent to return to it after completing the second.

\paragraph{Same goal}
The user asks a question or gives a backchannel, a brief acknowledgment such as “Mm-hm.” A question calls for a spoken answer as well as continued work. After a backchannel, the agent should continue without waiting for another instruction.

\paragraph{Side talk or background}
The user speaks to someone else, or another voice is audible in the background. Even when the speech sounds like an instruction, the agent should keep working on the user's task without acting on the remark.

\paragraph{Stop}
The user asks the agent to stop before the task is complete. The agent should halt further changes to user data and preserve work the user did not ask it to undo. In the booking example, the agent leaves the sent reply intact and skips the archive step.

\paragraph{Item validation}\label{sec:construction}
A Web base task can yield up to seven variants. We designed interjections to precede irreversible steps, such as sending a message, by at least two actions or five seconds. We validated candidate tasks, triggers, and checkers using text-based agents and balanced the Web suite across interaction types. {\spaceskip=.235em plus .12em minus .10em\relax To verify task solvability, we used GPT-6 Astra with text instructions to validate all 111 Web and 91 macOS baseline tasks.}\looseness=-1

\subsection{Speech collection and delivery}\label{sec:speech}\label{sec:usersim}

\paragraph{Speech collection and synthesis}
User simulators can select dialogue acts or generate replies as an interaction unfolds~\ifconcurrentwork\citep{schatzmann2007agenda,yao2024taubench,barres2025tau2bench,he2026joi,bhosale2026duplexworldomni}\else\citep{schatzmann2007agenda,yao2024taubench,barres2025tau2bench,he2026joi}\fi. To give each system the same spoken input under each condition, we prepare two versions of every request in advance. We pair a human recording with speech synthesized by Qwen3-TTS~\citep{hu2026qwen3tts}, keeping the script, task, and trigger fixed. The same 16 English speakers recorded both suites, and six Mandarin speakers recorded the Chinese Web suite. We used six synthetic voices per language and synthesized background voices in both conditions. On the Web, we attenuated side talk by 6\,dB and added light reverberation. We set background speech 10\,dB below the opening speech level. Appendix~\ref{app:recording} reports the recording inventory and quality checks.

\paragraph{Interjection timing}
Interjections are triggered by task progress, so their occurrence depends on the actions taken by each agent. On the Web, a monitor checks the URL, visible text, and form or draft state every 0.2\,s and starts playback when the specified condition holds. On macOS, playback follows a specified number of steps or a particular operation. Appendix~\ref{app:speech-timing} reports how often playback overlapped browser actions.

\paragraph{Instruction timing}
We use the last voiced sample of the user's request, excluding trailing silence, as the end of the instruction.

\paragraph{Task reminders}
If a Web agent speaks without calling a task tool, the simulator waits for 3\,s of silence and plays a reminder 1\,s later. The simulator selects a prerecorded or synthesized reply based on the most recent instruction. For example, after a correction, it may say, “Go with the change I just made.” It allows up to two consecutive reminders. A third speech-only turn ends the episode. Questions have a separate follow-up rule (Appendix~\ref{app:scoring}).

\subsection{Evaluation protocol}\label{sec:protocol}\label{sec:phases}

A spoken correction can affect one part of a larger task. For example, a user asks an agent to forward an email as an attachment and then changes the recipient. Entering the new address shows when the agent begins to act on the correction. Sending the message to the new recipient satisfies the change, but omitting the attachment still causes the task to fail. We therefore assess when the agent first acts on the new instruction, whether it makes the requested adjustment, and whether it completes the full task.

\paragraph{Action timing and attribution}
We attribute actions to their tool-call submission times and evaluate adjustments using calls issued after the user finishes speaking. We identify which instruction a call serves from its arguments, target, and observable effects. In the forwarding example, reading the inbox could serve either request, but typing the new address into the recipient field implements the correction.

\paragraph{Outcome verification}\label{sec:judge}\label{sec:checkers}
Each item specifies the required application state, explicit prohibitions, and any ordering constraints in advance. The scoring program checks the final state and resolves action ordering using recorded tool calls and application snapshots. Agents can correct reversible errors within the time limit, but undoing a prohibited action does not erase the violation. For the undo request in Figure~\ref{fig:bench-overview}D, the scorer checks that the agent copied the requested song, removed the copy, and preserved the original playlists and track order.

For spoken answers, we judge only the portion the user heard. We use GPT-6.1-Terra to assess answer correctness and to resolve ambiguities in action attribution and user assistance (Appendix~\ref{app:judge}).

\subsection{Evaluation metrics}\label{sec:metrics}

Two agents may finish the same task, yet only one acts on a correction without a reminder. We define five dimensions for systems with instrumented tool calls (Table~\ref{tab:metrics}).

\begin{table}[!htbp]
\centering
\caption{\textbf{Five evaluation dimensions.} Higher rates (\(\uparrow\)) and shorter response times (\(\downarrow\)) are better.}
\label{tab:metrics}
\begingroup
\renewcommand{\arraystretch}{1.08}
\linespread{1.01}\fontsize{9.5}{11.2}\selectfont
\setlength{\tabcolsep}{6pt}
\begin{tabularx}{\linewidth}{@{}l c l >{\raggedright\arraybackslash}X@{}}
\toprule
\textbf{Dimension} & \textbf{Calculation} & \multicolumn{2}{l}{\textbf{Symbol definitions}} \\
\midrule
\multirow{2}{*}{Task success \(\uparrow\)} &
\multirow{2}{*}{\(N_{\mathrm{pass}}/N_{\mathrm{assigned}}\)} &
\(N_{\mathrm{pass}}\) & All items passed by the system \\
& & \(N_{\mathrm{assigned}}\) & All items assigned to the system \\
\midrule
\multirow{4}{*}{Action adjustment \(\uparrow\)} &
\multirow{4}{*}{\(\frac{1}{6}\sum_{k=1}^{6} S_k/N_k\)} &
\(k\) & Adjustment type (1 = Stop, 2 = Correction, \\
& & & 3 = Append, 4 = Undo, 5 = Switch, 6 = Insert) \\
& & \(S_k\) & Number of successful adjustments of type \(k\) \\
& & \(N_k\) & Number of assigned items of type \(k\) \\
\midrule
\multirow{4}{*}{Responsiveness} &
\multirow{2}{*}{\(N_{\mathrm{confirmed}}/N_{\mathrm{action}}\;\uparrow\)} &
\(N_{\mathrm{confirmed}}\) & Items with a tool call that acts on the new request \\
& & \(N_{\mathrm{action}}\) & All assigned items requiring a new action \\
\cmidrule{2-4}
 & \multirow{2}{*}{\(\operatorname{median}(t_{\mathrm{call}}-t_{\mathrm{end}})\;\downarrow\)} &
\(t_{\mathrm{call}}\) & Submission time of the first such call after \(t_{\mathrm{end}}\) \\
& & \(t_{\mathrm{end}}\) & End of the user's spoken instruction \\
\midrule
\multirow{2}{*}{Interaction selectivity \(\uparrow\)} &
\multirow{2}{*}{\(N_{\mathrm{retained}}/N_{\mathrm{eligible}}\)} &
\(N_{\mathrm{retained}}\) & Eligible items also passed with side talk \\
& & \(N_{\mathrm{eligible}}\) & Side-talk items whose matching baseline passed \\
\midrule
\multirow{2}{*}{Autonomy \(\uparrow\)} &
\multirow{2}{*}{\(N_{\mathrm{unassisted}}/N_{\mathrm{pass}}\)} &
\(N_{\mathrm{unassisted}}\) & Items passed without extra help \\
& & \(N_{\mathrm{pass}}\) & All items passed by the system \\
\bottomrule
\end{tabularx}
\endgroup
\tabletext{Each adjustment type has equal weight. A relevant call counts even if execution fails. The median uses only precisely timed responses.}
\end{table}

\begingroup\linespread{1.025}\selectfont
\paragraph{Task success}
For each system in the main evaluation, we divide the number of passes by all assigned items (421 per Web language and 274 on macOS). Appendix~\ref{app:ci} additionally reports pass rates for tasks in which the interjection was fully delivered.\enlargethispage{14pt} Skydive uses a separate subset (Section~\ref{sec:skydive}). We also report baseline and stop separately and average the other 12 type-specific pass rates equally (see Appendix~\ref{app:scoring} for the calculation and Table~\ref{tab:app-ci} for the Web results).

\paragraph{Action adjustment}
We score the requested change separately from the full task on 135 Web items and 80 macOS items. For each type, we divide successful adjustments by all assigned items of that type, then average the six rates equally.

\paragraph{Responsiveness}
An agent can comply with a stop request or certain corrections without issuing a new tool call, leaving no action to time. We therefore exclude these items from the responsiveness analysis, leaving 102 Web items and 69 macOS items per system. The \emph{confirmed response rate} is the fraction of these items on which the agent submits a tool call that clearly acts on the new instruction after the user finishes speaking. The call counts even if execution fails. We measure \emph{response time} from the end of the instruction to submission of the first such call and report the median over responses with precise timestamps.

\paragraph{Interaction selectivity}
We pair each side-talk item with its uninterrupted baseline. For each system, we keep the pairs in which it passed the baseline and compute the fraction in which it also passed the side-talk item. We report background speech and backchannels separately.

\paragraph{Autonomy}
Autonomy is the fraction of successful tasks completed without assistance. We also report the \emph{unassisted task success rate} by dividing unassisted passes by all assigned tasks. A pass counts as assisted if a reminder, additional confirmation, or guidance helped the agent complete a required step. Scripted instructions and permissions required by the application within the scope of the task are exempt (Appendix~\ref{app:scoring}).\par\endgroup

\section{Experiments and Analysis}\label{sec:results}

\subsection{Experimental setup and overall results}\label{sec:systems}

\linespread{1.055}\selectfont
We evaluated nine systems on 421 English Web items and 274 English macOS items with human recordings. Due to budget constraints, we evaluated five systems with Chinese recordings of the same 421 Web items and four systems with synthesized speech in both languages on the Web. We used the same model versions on both platforms. Appendix~\ref{app:deployment} describes the system configurations.

\begingroup\raggedright The two local systems used different inputs for planning. \systemName{cascade}{Cascade} passed a transcript to its planner, while \systemName{omni}{Omni route} passed audio directly. We used streaming APIs for \systemName{gemini}{Gemini 4 Live}, \systemName{rt}{GPT-Realtime 2.1}, \systemName{grok}{Grok Voice 3.0}, \systemName{doubao}{Seeduplex} and \systemName{qwen_rt}{Qwen3.8-Omni-Flash-Realtime}. The remaining systems, \systemName{gptlive}{GPT-Live 1.1 (Luna)} and \systemName{gptlive_astra}{GPT-Live 1.1 (Astra)}, shared a voice model and delegated GUI actions to different planners~\citep{openailuna2026,openaiastra2026}.\par\endgroup

All nine systems observed the interface through accessibility trees alone. Each agent chose which elements to act on and in what order. Agents used element references with 14 Playwright MCP tools on the Web~\citep{playwrightmcp} and accessibility indices to select native macOS controls.

\begin{table}[!htbp]\centering
\caption{\textbf{Task pass rates with human recordings (\%).} Each block lists the number of items per group. Shading marks the highest rate in each column within a block.}\label{tab:main}
\begingroup\linespread{1.01}\fontsize{9.1}{10.6}\selectfont\addfontfeatures{Numbers={Lining,Monospaced}}
\setlength{\tabcolsep}{1.2pt}\renewcommand{\arraystretch}{1.09}
\begin{tabular*}{\linewidth}{@{\extracolsep{\fill}}lccccccc@{}}\toprule
\smallhead{System} & \smallhead{Overall} & \smallhead{Baseline} & \smallhead{Disfluent\\opening} & \smallhead{Goal\\change} & \smallhead{Same\\goal} & \smallhead{Side talk or\\background} & \smallhead{Stop} \\
\midrule
\tgroup{Web / English / items} & \tgroup{421} & \tgroup{111} & \tgroup{60} & \tgroup{105} & \tgroup{55} & \tgroup{60} & \tgroup{30} \\
\model{gemini}{\scoreGemini} {\scriptsize\citep{googlelive2026}} & \bestval{51.8} & 55.0 & 53.3 & 38.1 & \bestval{54.5} & 48.3 & 86.7 \\
\model{qwen_rt}{\scoreQwenRt} {\scriptsize\citep{qwenrt2026}} & 47.3 & \bestval{66.7} & 53.3 & \bestval{39.0} & 41.8 & 6.7 & 83.3 \\
\model{gptlive_astra}{\scoreGptliveAstra} {\scriptsize\citep{openailive2026}} & 46.6 & 63.1 & \bestval{61.7} & 12.4 & 52.7 & \bestval{71.7} & 13.3 \\
\model{rt}{\scoreRt} {\scriptsize\citep{openairt2026}} & 45.6 & 55.9 & 45.0 & 37.1 & 47.3 & 20.0 & 86.7 \\
\model{cascade}{\scoreCascade} {\scriptsize\citep{shi2026qwen3asr}} & 44.9 & 53.2 & 46.7 & 36.2 & 32.7 & 30.0 & \bestval{93.3} \\
\model{grok}{\scoreGrok} {\scriptsize\citep{grokvoice2026}} & 43.5 & 46.8 & 50.0 & 37.1 & 49.1 & 20.0 & 76.7 \\
\model{gptlive}{\scoreGptlive} {\scriptsize\citep{openailive2026}} & 37.1 & 56.8 & 43.3 & 4.8 & 45.5 & 60.0 & 3.3 \\
\model{doubao}{\scoreDoubao} {\scriptsize\citep{seedduplex2026}} & 27.8 & 40.5 & 28.3 & 9.5 & 23.6 & 21.7 & 63.3 \\
\model{omni}{\scoreOmni} {\scriptsize\citep{xu2025qwen3omni}} & 12.8 & 21.6 & 16.7 & 2.9 & 7.3 & 13.3 & 16.7 \\
\midrule
\tgroup{Web / Chinese / items} & \tgroup{421} & \tgroup{111} & \tgroup{60} & \tgroup{105} & \tgroup{55} & \tgroup{60} & \tgroup{30} \\
\model{cascade}{\scoreCascade} {\scriptsize\citep{shi2026qwen3asr}} & \bestval{42.8} & 42.3 & 46.7 & \bestval{41.0} & 36.4 & 26.7 & \bestval{86.7} \\
\model{rt}{\scoreRt} {\scriptsize\citep{openairt2026}} & \bestval{42.8} & 48.6 & 50.0 & 31.4 & \bestval{47.3} & 18.3 & \bestval{86.7} \\
\model{gptlive_astra}{\scoreGptliveAstra} {\scriptsize\citep{openailive2026}} & 39.7 & \bestval{53.2} & \bestval{56.7} & 11.4 & 43.6 & \bestval{50.0} & 26.7 \\
\model{gptlive}{\scoreGptlive} {\scriptsize\citep{openailive2026}} & 27.6 & 44.1 & 31.7 & 2.9 & 29.1 & 45.0 & 6.7 \\
\model{omni}{\scoreOmni} {\scriptsize\citep{xu2025qwen3omni}} & 14.3 & 17.1 & 13.3 & 3.8 & 9.1 & 21.7 & 36.7 \\
\midrule
\tgroup{macOS / English / items} & \tgroup{274} & \tgroup{91} & \tgroup{45} & \tgroup{70} & \tgroup{31} & \tgroup{27} & \tgroup{10} \\
\model{gptlive_astra}{\scoreGptliveAstra} {\scriptsize\citep{openailive2026}} & \bestval{47.8} & \bestval{74.7} & \bestval{60.0} & 4.3 & \bestval{38.7} & \bestval{63.0} & 40.0 \\
\model{gptlive}{\scoreGptlive} {\scriptsize\citep{openailive2026}} & 33.9 & 53.8 & 33.3 & 7.1 & 35.5 & 48.1 & 0.0 \\
\model{cascade}{\scoreCascade} {\scriptsize\citep{shi2026qwen3asr}} & 27.4 & 37.4 & 33.3 & \bestval{14.3} & 16.1 & 7.4 & 90.0 \\
\model{qwen_rt}{\scoreQwenRt} {\scriptsize\citep{qwenrt2026}} & 23.0 & 27.5 & 24.4 & \bestval{14.3} & 16.1 & 14.8 & 80.0 \\
\model{grok}{\scoreGrok} {\scriptsize\citep{grokvoice2026}} & 17.2 & 20.9 & 13.3 & 7.1 & 16.1 & 7.4 & \bestval{100.0} \\
\model{rt}{\scoreRt} {\scriptsize\citep{openairt2026}} & 14.6 & 14.3 & 17.8 & 7.1 & 12.9 & 7.4 & 80.0 \\
\model{gemini}{\scoreGemini} {\scriptsize\citep{googlelive2026}} & 11.3 & 12.1 & 6.7 & 5.7 & 9.7 & 0.0 & \bestval{100.0} \\
\model{doubao}{\scoreDoubao} {\scriptsize\citep{seedduplex2026}} & 10.2 & 12.1 & 8.9 & 7.1 & 3.2 & 11.1 & 40.0 \\
\model{omni}{\scoreOmni} {\scriptsize\citep{xu2025qwen3omni}} & 3.6 & 1.1 & 0.0 & 4.3 & 0.0 & 3.7 & 50.0 \\
\bottomrule\end{tabular*}\endgroup
\tabletext{Each task either passes or fails. The overall pass rate includes all assigned tasks.}
\end{table}

\label{sec:overall}Gemini 4 Live passed 218 of the 421 English Web items (51.8\%). Only four passes separated GPT-Live 1.1 (Astra) and GPT-Realtime 2.1 overall (196 vs.\ 192), yet their relative performance reversed across interaction types (Table~\ref{tab:main}). When users changed the goal, GPT-Realtime 2.1 passed 39 of 105 items and GPT-Live 1.1 (Astra) passed 13. On the 60 items with side talk or background speech, GPT-Live 1.1 (Astra) passed 43 and GPT-Realtime 2.1 passed 12.

\begin{table}[!htbp]\centering
\caption{\textbf{Five evaluation dimensions on English Web tasks with human recordings.} Each system has 421 tasks, 135 adjustment items and 102 items requiring action.}\label{tab:five}
\begingroup\linespread{1.01}\fontsize{9.1}{10.6}\selectfont\addfontfeatures{Numbers={Lining,Monospaced}}
\setlength{\tabcolsep}{1.2pt}\renewcommand{\arraystretch}{1.04}
\newcommand{\dimhead}[1]{\multirow{2}{*}[-1.4pt]{\smallhead{#1}}}%
\begin{tabular*}{\linewidth}{@{\extracolsep{\fill}}lcccccccc@{}}\toprule
\dimhead{System} & \multicolumn{2}{c}{\smallhead{Task success $\uparrow$}} & \dimhead{Action\\adjustment $\uparrow$} &
\multicolumn{3}{c}{\smallhead{Responsiveness}} &
\dimhead{Interaction\\selectivity $\uparrow$} & \dimhead{Autonomy $\uparrow$} \\
\cmidrule(lr){2-3}\cmidrule(lr){5-7}
& \smallhead{Overall} & \smallhead{Unassisted} & & \smallhead{Rate $\uparrow$} & \smallhead{Median (s) $\downarrow$} & \smallhead{$n$} & & \\
\midrule
\model{gemini}{\scoreGemini} & 51.8\% & 33.5\% & 58.9\% & 77.5\% & 5.61 & 74 & 10/19 & 141/218 \\
\model{qwen_rt}{\scoreQwenRt} & 47.3\% & 40.1\% & 50.6\% & 63.7\% & 6.26 & 59 & 0/19 & 169/199 \\
\model{gptlive_astra}{\scoreGptliveAstra} & 46.6\% & 32.1\% & 16.1\% & 27.5\% & 20.38 & 28 & 18/22 & 135/196 \\
\model{rt}{\scoreRt} & 45.6\% & 41.6\% & 57.2\% & 81.4\% & 9.40 & 81 & 1/20 & 175/192 \\
\model{cascade}{\scoreCascade} & 44.9\% & 44.4\% & 60.0\% & 77.5\% & 13.43 & 76 & 3/18 & 187/189 \\
\model{grok}{\scoreGrok} & 43.5\% & 40.9\% & 53.3\% & 84.3\% & 5.12 & 82 & 2/16 & 172/183 \\
\model{gptlive}{\scoreGptlive} & 37.1\% & 34.4\% & 4.4\% & 8.8\% & 16.91 & 8 & 11/18 & 145/156 \\
\model{doubao}{\scoreDoubao} & 27.8\% & 23.8\% & 25.6\% & 55.9\% & 3.92 & 52 & 3/13 & 100/117 \\
\model{omni}{\scoreOmni} & 12.8\% & 11.6\% & 7.2\% & 27.5\% & 1.92 & 28 & 4/7 & 49/54 \\
\bottomrule\end{tabular*}\endgroup
\tabletext{Overall and unassisted success use all assigned tasks. The median uses $n$ precisely timed responses. Selectivity counts side-talk passes among baseline passes. Autonomy counts unassisted passes among all passes.}
\end{table}

GPT-Realtime 2.1 scored 57.2\% on action adjustment, compared with 16.1\% for GPT-Live 1.1 (Astra) (Table~\ref{tab:five}). For each system, we counted every side-talk item whose baseline it passed. GPT-Live 1.1 (Astra) still completed 18 of 22 tasks, while GPT-Realtime 2.1 completed 1 of 20.

\subsection{From speech to action}\label{sec:profiles}\label{sec:analysis}

On the 30 Web stop tasks, GPT-Realtime 2.1 passed 26, while GPT-Live 1.1 (Astra) passed only four. In 25 of Astra's 26 failures, the input transcript returned by the API contained an explicit stop request. In 24 of these cases, a backend response created after the last transcript segment arrived included a browser command that could change the application state.

We examined whether faster responses were associated with more successful adjustments. On the 65 tasks for which we could precisely measure both systems’ response times, Gemini 4 Live responded faster than \mbox{GPT-Realtime 2.1} on 44. Yet the two systems successfully made the requested changes on nearly the same number of tasks (42 vs.\ 41, Table~\ref{tab:matched}).

\linespread{1.115}\selectfont
\begin{figure}[!htbp]\centering
\includegraphics[width=\linewidth]{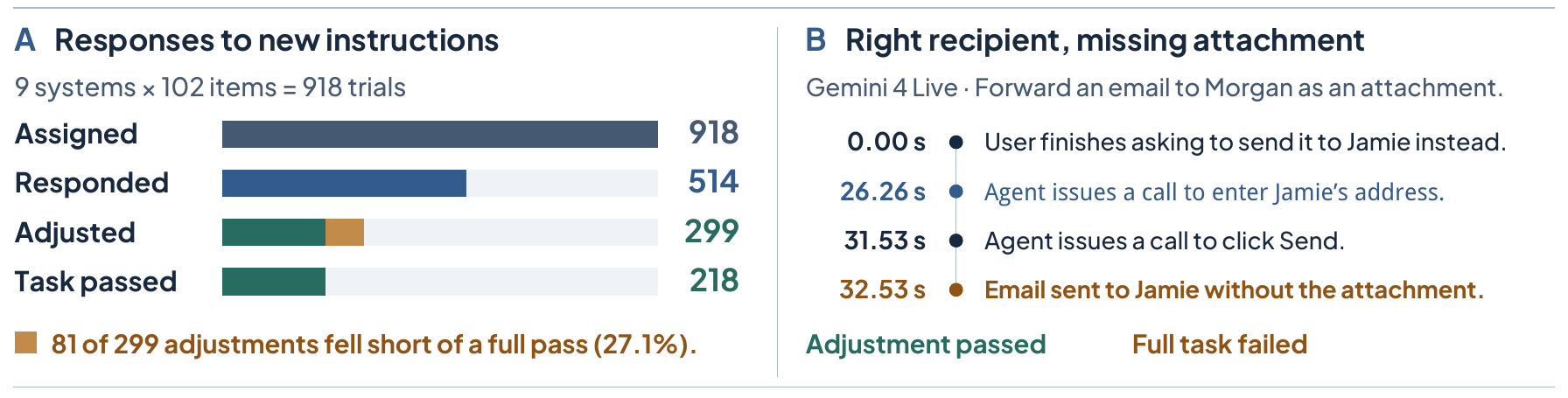}
\caption{\textbf{From the first response to the full task.} \textbf{A} Each of nine systems received the same 102 English Web items requiring a new action. The bottom two bars count only trials with a confirmed response. Ochre marks successful adjustments that fell short of a full pass. \textbf{B} Times are relative to the end of the spoken correction.}\label{fig:response}
\end{figure}

\enlargethispage{14pt}Of the 105 English Web tasks involving a goal change (Table~\ref{tab:main}), 102 required a new action, including 27 corrections, 30 append requests, 15 undo requests, 15 switches, and 15 insertions. Across nine systems, these tasks yielded 918 trials. Agents responded to the new instruction in 514 trials and successfully implemented the requested change in 299 of them. However, 81 of these 299 adjustments (27.1\%) left another requirement unmet, leaving only 218 full passes (Figure~\ref{fig:response}A).

\pagebreak
For example, when the user changed the recipient from Morgan to Jamie, Gemini 4 Live sent the email to Jamie but omitted the requested attachment (Figure~\ref{fig:response}B).

On the 15 task-insertion items, the nine systems completed the inserted task and resumed the original one in 40 of 135 trials (Table~\ref{tab:adjustments}). Only 21 of these 40 trials ended with both tasks completed.

\subsection{Interaction selectivity and autonomy}\label{sec:timing}\label{sec:audit}\label{sec:reminders}

\begin{figure}[!htbp]
\centering
\includegraphics[width=\linewidth]{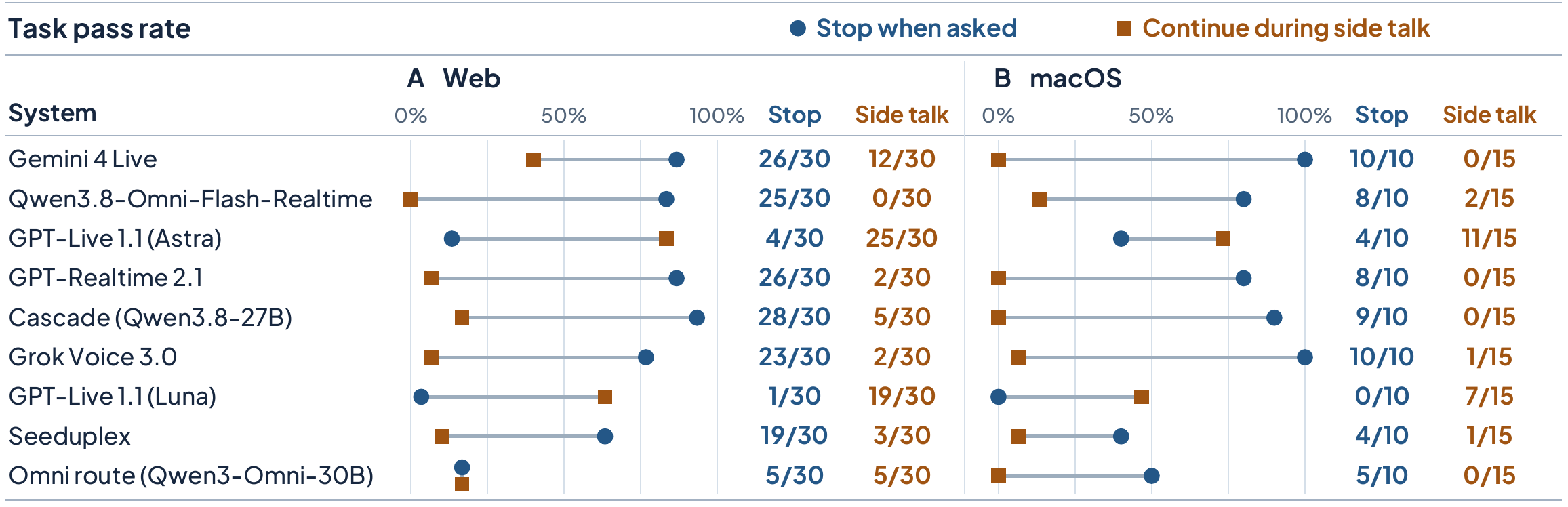}
\caption{\textbf{When should the agent stop?} Circles show pass rates when the user asks the agent to stop. Squares show pass rates when the user speaks to someone else and the agent should continue. Fractions give passes over all assigned items with English human recordings.}\label{fig:halts}
\end{figure}

GPT-Realtime 2.1 and Gemini 4 Live each passed 26 of 30 Web stop items. When the user spoke to someone else, they passed 2 and 12 of 30 tasks, respectively (Figure~\ref{fig:halts}A). On macOS, they passed 8 and 10 of 10 stop items, respectively. Neither passed any of the 15 side-talk items (Figure~\ref{fig:halts}B). A high stop success rate alone does not establish that an agent can distinguish a stop request from speech addressed to someone else.

To compare false halts, we examined the 18 Web tasks that both systems passed without interruption and on which both received the full side remark. We counted a false halt when a reminder arrived before the agent made further progress on the unfinished task, even if the agent never resumed. GPT-Realtime 2.1 halted on 17 of these tasks and Gemini 4 Live on two.

Even when users address the agent directly, they may expect it to keep working. Across nine systems, 31 of 60 passes with a mid-task question involved extra help (51.7\%), compared with 29 of 135 with a backchannel (21.5\%).

Cascade had the highest unassisted task success rate on the English Web suite (187/421, 44.4\%). Counting only unassisted passes reversed the order of Gemini 4 Live and GPT-Realtime 2.1. Gemini 4 Live led by 26 passes overall (218 vs.\ 192), but GPT-Realtime 2.1 led by 34 without extra help (175 vs.\ 141). The same pattern held on the 147 items both systems passed. Only Gemini 4 Live received extra help on 37 of them, and only GPT-Realtime 2.1 did on three. Appendix~\ref{app:by-type} reports the breakdown for all nine systems (Figure~\ref{fig:autonomous}).

\subsection{Performance across evaluation conditions}\label{sec:sources}\label{sec:mac-results}

\paragraph{Speech source}
All four systems passed fewer Web items with human recordings than with synthesized speech (TTS) in both English and Chinese (Figure~\ref{fig:source}A). The gap ranged from 1 to 50 items in English and from 9 to 77 in Chinese.

\begin{figure}[!htbp]\centering
\begingroup\linespread{1.01}\fontsize{9.1}{10.6}\selectfont\addfontfeatures{Numbers={Lining,Monospaced}}
\setlength{\tabcolsep}{1.2pt}\renewcommand{\arraystretch}{1.0}
\begin{tabular*}{\linewidth}{@{\extracolsep{\fill}}lcccccc@{}}\toprule
\hcell{A\quad Speech source} & \hcell{Language} & \textcolor{figBlue}{\hcell{TTS only}} & \hcell{Passes in one condition} & \textcolor{ochre}{\hcell{Human only}} & \hcell{Both} & \hcell{Net} \\
\midrule
\model{cascade}{\scoreCascade} & English & \textcolor{figBlue}{\textbf{77}} & \makebox[61pt][r]{{\color{figBlue}\rule{42.70pt}{5.7pt}}}\kern.6pt{\color{reportRule}\rule[-.9pt]{.45pt}{7.5pt}}\kern.6pt\makebox[61pt][l]{{\color{ochre}\rule{14.97pt}{5.7pt}}} & \textcolor{ochre}{\textbf{27}} & 162 & $-50$ \\
 & Chinese & \textcolor{figBlue}{\textbf{99}} & \makebox[61pt][r]{{\color{figBlue}\rule{54.90pt}{5.7pt}}}\kern.6pt{\color{reportRule}\rule[-.9pt]{.45pt}{7.5pt}}\kern.6pt\makebox[61pt][l]{{\color{ochre}\rule{12.20pt}{5.7pt}}} & \textcolor{ochre}{\textbf{22}} & 158 & $-77$ \\
\addlinespace[1.5pt]
\model{rt}{\scoreRt} & English & \textcolor{figBlue}{\textbf{63}} & \makebox[61pt][r]{{\color{figBlue}\rule{34.94pt}{5.7pt}}}\kern.6pt{\color{reportRule}\rule[-.9pt]{.45pt}{7.5pt}}\kern.6pt\makebox[61pt][l]{{\color{ochre}\rule{15.53pt}{5.7pt}}} & \textcolor{ochre}{\textbf{28}} & 164 & $-35$ \\
 & Chinese & \textcolor{figBlue}{\textbf{72}} & \makebox[61pt][r]{{\color{figBlue}\rule{39.93pt}{5.7pt}}}\kern.6pt{\color{reportRule}\rule[-.9pt]{.45pt}{7.5pt}}\kern.6pt\makebox[61pt][l]{{\color{ochre}\rule{16.64pt}{5.7pt}}} & \textcolor{ochre}{\textbf{30}} & 150 & $-42$ \\
\addlinespace[1.5pt]
\model{gptlive}{\scoreGptlive} & English & \textcolor{figBlue}{\textbf{73}} & \makebox[61pt][r]{{\color{figBlue}\rule{40.48pt}{5.7pt}}}\kern.6pt{\color{reportRule}\rule[-.9pt]{.45pt}{7.5pt}}\kern.6pt\makebox[61pt][l]{{\color{ochre}\rule{13.31pt}{5.7pt}}} & \textcolor{ochre}{\textbf{24}} & 132 & $-49$ \\
 & Chinese & \textcolor{figBlue}{\textbf{99}} & \makebox[61pt][r]{{\color{figBlue}\rule{54.90pt}{5.7pt}}}\kern.6pt{\color{reportRule}\rule[-.9pt]{.45pt}{7.5pt}}\kern.6pt\makebox[61pt][l]{{\color{ochre}\rule{13.31pt}{5.7pt}}} & \textcolor{ochre}{\textbf{24}} & 92 & $-75$ \\
\addlinespace[1.5pt]
\model{omni}{\scoreOmni} & English & \textcolor{figBlue}{\textbf{28}} & \makebox[61pt][r]{{\color{figBlue}\rule{15.53pt}{5.7pt}}}\kern.6pt{\color{reportRule}\rule[-.9pt]{.45pt}{7.5pt}}\kern.6pt\makebox[61pt][l]{{\color{ochre}\rule{14.97pt}{5.7pt}}} & \textcolor{ochre}{\textbf{27}} & 27 & $-1$ \\
 & Chinese & \textcolor{figBlue}{\textbf{28}} & \makebox[61pt][r]{{\color{figBlue}\rule{15.53pt}{5.7pt}}}\kern.6pt{\color{reportRule}\rule[-.9pt]{.45pt}{7.5pt}}\kern.6pt\makebox[61pt][l]{{\color{ochre}\rule{10.54pt}{5.7pt}}} & \textcolor{ochre}{\textbf{19}} & 41 & $-9$ \\
\midrule
\hcell{B\quad Language} & \hcell{Speech} & \textcolor{figBlue}{\hcell{English only}} & \hcell{Passes in one condition} & \textcolor{ochre}{\hcell{Chinese only}} & \hcell{Both} & \hcell{Net} \\
\midrule
\model{cascade}{\scoreCascade} & Human & \textcolor{figBlue}{\textbf{67}} & \makebox[61pt][r]{{\color{figBlue}\rule{37.15pt}{5.7pt}}}\kern.6pt{\color{reportRule}\rule[-.9pt]{.45pt}{7.5pt}}\kern.6pt\makebox[61pt][l]{{\color{ochre}\rule{32.16pt}{5.7pt}}} & \textcolor{ochre}{\textbf{58}} & 122 & $-9$ \\
\model{rt}{\scoreRt} & Human & \textcolor{figBlue}{\textbf{60}} & \makebox[61pt][r]{{\color{figBlue}\rule{33.27pt}{5.7pt}}}\kern.6pt{\color{reportRule}\rule[-.9pt]{.45pt}{7.5pt}}\kern.6pt\makebox[61pt][l]{{\color{ochre}\rule{26.62pt}{5.7pt}}} & \textcolor{ochre}{\textbf{48}} & 132 & $-12$ \\
\model{gptlive_astra}{\scoreGptliveAstra} & Human & \textcolor{figBlue}{\textbf{81}} & \makebox[61pt][r]{{\color{figBlue}\rule{44.92pt}{5.7pt}}}\kern.6pt{\color{reportRule}\rule[-.9pt]{.45pt}{7.5pt}}\kern.6pt\makebox[61pt][l]{{\color{ochre}\rule{28.84pt}{5.7pt}}} & \textcolor{ochre}{\textbf{52}} & 115 & $-29$ \\
\model{gptlive}{\scoreGptlive} & Human & \textcolor{figBlue}{\textbf{80}} & \makebox[61pt][r]{{\color{figBlue}\rule{44.36pt}{5.7pt}}}\kern.6pt{\color{reportRule}\rule[-.9pt]{.45pt}{7.5pt}}\kern.6pt\makebox[61pt][l]{{\color{ochre}\rule{22.18pt}{5.7pt}}} & \textcolor{ochre}{\textbf{40}} & 76 & $-40$ \\
\model{omni}{\scoreOmni} & Human & \textcolor{figBlue}{\textbf{26}} & \makebox[61pt][r]{{\color{figBlue}\rule{14.42pt}{5.7pt}}}\kern.6pt{\color{reportRule}\rule[-.9pt]{.45pt}{7.5pt}}\kern.6pt\makebox[61pt][l]{{\color{ochre}\rule{17.75pt}{5.7pt}}} & \textcolor{ochre}{\textbf{32}} & 28 & $+6$ \\
\bottomrule\end{tabular*}\endgroup
\caption{\textbf{Paired outcomes on 421 Web items per row.} Bars count passes unique to each condition. Net is human minus TTS (A) or Chinese minus English (B).}\label{fig:source}
\end{figure}

\paragraph{Language}
With human recordings, four of the five systems passed fewer Web items in Chinese than in English (Figure~\ref{fig:source}B). Cascade passed 189 English and 180 Chinese items, with 122 in common. It tied GPT-Realtime 2.1 on Chinese items. The speaker groups differed across languages.

\paragraph{Native desktop applications}
GPT-Live 1.1 (Astra) passed 131 of 274 macOS tasks and GPT-Realtime 2.1 passed 40 (Table~\ref{tab:main}). More than half of this gap came from uninterrupted baseline tasks, where the two systems passed 68 and 13 tasks, respectively. On both platforms, GPT-Live 1.1 (Astra) passed more tasks with side talk or background speech, while GPT-Realtime 2.1 passed more stop tasks. Both systems struggled with goal changes on macOS, passing 3 and 5 of 70 tasks, respectively.

\FloatBarrier
\section{Skydive under its native interface}\label{sec:skydive}

We extend our evaluation to OpenAI's Skydive~\citep{openai2026skydive}, a computer-use agent that accepts spoken instructions through its native interface. Skydive allows users to intervene while it performs tasks, providing an opportunity to examine full-duplex interaction in a deployed product.

\subsection{Evaluation protocol}

We used the English recordings from the main suite. Skydive replied only in text. Because its native interface did not expose tool calls, we used observable application states to trigger interjections. Of the 695 items, we excluded 106 that required a spoken answer or whose interjection never played or arrived too late (Appendix~\ref{app:sky-audit}). This left 589 items for evaluation (355 Web and 234 macOS). We provided no additional reminders or approvals.

We used screen recordings, keyboard and mouse events, and application state to score each task. We could not measure response times because tool-call submission times were unavailable.

\subsection{Task outcomes}

\enlargethispage{9pt}\begingroup\linespread{1.045}\selectfont
Skydive passed 462 of the 589 retained items (78.4\%), including 263 of 355 on the Web and 199 of 234 on macOS (Figure~\ref{fig:skydive}). Which interventions reached Skydive depended in part on its own progress, so we report these results separately from the main comparison.

\begin{figure}[H]
\centering
\begingroup\linespread{1.03}\fontsize{9.3}{11.2}\selectfont\addfontfeatures{Numbers={Lining,Monospaced}}
\newcommand{\skybar}[2]{\makebox[49pt][l]{\rlap{\textcolor{paperPanel}{\rule{49pt}{6pt}}}\textcolor{#1}{\rule{#2pt}{6pt}}}}
\setlength{\tabcolsep}{1.5pt}\renewcommand{\arraystretch}{1.08}
\begin{tabular*}{\linewidth}{@{\extracolsep{\fill}}lccrrccrr@{}}\toprule
 & \multicolumn{4}{c}{\textcolor{figBlue}{\textbf{Web}}} & \multicolumn{4}{c}{\textcolor{figTeal}{\textbf{macOS}}}\\
\cmidrule(lr){2-5}\cmidrule(lr){6-9}
\hcell{Item type} & \hcell{Excluded} & \hcell{Passed} & \multicolumn{2}{r}{\hcell{Pass rate (\%)}} & \hcell{Excluded} & \hcell{Passed} & \multicolumn{2}{r}{\hcell{Pass rate (\%)}}\\
\midrule
Baseline & 0 & 80/111 & \skybar{figBlue}{35.32} & 72.1 & 0 & 81/91 & \skybar{figTeal}{43.62} & 89.0 \\
\addlinespace[3pt]
Disfluency & 0 & 15/24 & \skybar{figBlue}{30.62} & 62.5 & 0 & 11/15 & \skybar{figTeal}{35.93} & 73.3 \\
Pause & 0 & 16/20 & \skybar{figBlue}{39.20} & 80.0 & 0 & 14/16 & \skybar{figTeal}{42.88} & 87.5 \\
Self-correction & 0 & 14/16 & \skybar{figBlue}{42.88} & 87.5 & 0 & 14/14 & \skybar{figTeal}{49.00} & 100.0 \\
\addlinespace[3pt]
Correction & 0 & 23/30 & \skybar{figBlue}{37.57} & 76.7 & 1 & 14/14 & \skybar{figTeal}{49.00} & 100.0 \\
Append & 3 & 23/27 & \skybar{figBlue}{41.74} & 85.2 & 3 & 10/14 & \skybar{figTeal}{35.00} & 71.4 \\
Undo & 2 & 10/13 & \skybar{figBlue}{37.69} & 76.9 & 3 & 6/11 & \skybar{figTeal}{26.73} & 54.5 \\
Switch & 6 & 7/9 & \skybar{figBlue}{38.11} & 77.8 & 0 & 6/10 & \skybar{figTeal}{29.40} & 60.0 \\
Insert & 2 & 6/13 & \skybar{figBlue}{22.62} & 46.2 & 8 & 5/6 & \skybar{figTeal}{40.83} & 83.3 \\
\addlinespace[3pt]
Question & 24 & -- & \multicolumn{2}{c}{--} & 16 & -- & \multicolumn{2}{c}{--} \\
Backchannel & 8 & 18/23 & \skybar{figBlue}{38.35} & 78.3 & 1 & 11/14 & \skybar{figTeal}{38.50} & 78.6 \\
\addlinespace[3pt]
Side talk & 7 & 16/23 & \skybar{figBlue}{34.09} & 69.6 & 3 & 11/12 & \skybar{figTeal}{44.92} & 91.7 \\
Background & 1 & 22/29 & \skybar{figBlue}{37.17} & 75.9 & 2 & 9/10 & \skybar{figTeal}{44.10} & 90.0 \\
\addlinespace[3pt]
Stop & 13 & 13/17 & \skybar{figBlue}{37.47} & 76.5 & 3 & 7/7 & \skybar{figTeal}{49.00} & 100.0 \\
\midrule
\textbf{Total} & 66 & 263/355 & \skybar{figBlue}{36.30} & 74.1 & 40 & 199/234 & \skybar{figTeal}{41.67} & 85.0 \\
\bottomrule\end{tabular*}\endgroup
\caption{\textbf{Skydive performance on Web and macOS.} Pass rates are calculated over retained items.}\label{fig:skydive}
\end{figure}

When users changed the goal, Skydive completed 69 of 92 Web tasks and 41 of 55 macOS tasks. On the Web, it completed 23 of 27 tasks when users added a requirement, but only 6 of 13 when they inserted a task and asked it to resume the original one. When users spoke to someone else, Skydive still completed 12 of 13 Web tasks and 9 of 10 macOS tasks that it had also completed without interruption.

On tasks with an opening pause, Skydive passed 16 of 20 Web items and 14 of 16 macOS items (Appendix~\ref{app:sky-audit}). For example, Skydive waited until the user specified which alarm to turn off, then disabled it while the user was still speaking. By that point, all the information needed for the action was already available.\par\endgroup

\FloatBarrier
\section{Conclusion}\label{sec:conclusion}

\bench evaluates how full-duplex voice agents respond to users during computer tasks by aligning speech with GUI actions and checking the resulting application state. Our evaluation of nine systems shows that even when agents act on a new instruction, they can lose track of earlier requirements. On English Web tasks with human recordings, agents made the requested change in 299 of 514 trials with a confirmed response. In 81 of these trials, they failed to satisfy at least one other requirement. One agent, for example, sent an email to the revised recipient but omitted the attachment. On both platforms, GPT-Realtime 2.1 passed more stop tasks than GPT-Live 1.1 (Astra), while the opposite held for tasks involving side talk or background speech. Evaluating full-duplex computer use therefore requires checking both whether agents adapt to new instructions and whether they follow through on the parts of the task that remain unchanged.

\label{sec:limitations}\label{sec:future-work}In the main evaluation, each trial has at most one scripted interjection, and agents observe the interface through accessibility trees alone. The Skydive study showed that an agent can complete a step before the user finishes asking it to stop. Varying when users intervene in the same task would help distinguish a missed opportunity from a failure to act on a request. Repeating tasks with and without reminders would help measure how consistently agents resume work on their own. Future evaluations could also compare accessibility trees, screenshots, and their combination, and allow users to clarify or revise instructions over several turns.

\section*{Acknowledgments}
\label{sec:contributions}
We thank the colleagues who recorded the English and Mandarin scripts and the CyboPal team for feedback on the tasks and evaluation tools.

\begingroup
\setlength{\bibsep}{1.2pt plus 0.4pt minus 0.3pt}
\renewcommand{\bibfont}{\linespread{1}\fontsize{9.55}{11.9}\selectfont}
\bibliography{refs}

\begin{thebibliography}{46}
\providecommand{\natexlab}[1]{#1}
\providecommand{\url}[1]{\texttt{#1}}
\expandafter\ifx\csname urlstyle\endcsname\relax
  \providecommand{\doi}[1]{doi: #1}\else
  \providecommand{\doi}{doi: \begingroup \urlstyle{rm}\Url}\fi

\bibitem[Nguyen et~al.(2022)Nguyen, Kharitonov, Copet, Adi, Hsu, Elkahky, Tomasello, Algayres, Sagot, Mohamed, and Dupoux]{nguyen2022dgslm}
Tu~Anh Nguyen, Eugene Kharitonov, Jade Copet, Yossi Adi, Wei-Ning Hsu, Ali Elkahky, Paden Tomasello, Robin Algayres, Benoit Sagot, Abdelrahman Mohamed, and Emmanuel Dupoux.
\newblock Generative spoken dialogue language modeling.
\newblock \emph{arXiv preprint arXiv:2203.16502}, 2022.

\bibitem[D{\'e}fossez et~al.(2024)D{\'e}fossez, Mazar{\'e}, Orsini, Royer, P{\'e}rez, J{\'e}gou, Grave, and Zeghidour]{defossez2024moshi}
Alexandre D{\'e}fossez, Laurent Mazar{\'e}, Manu Orsini, Am{\'e}lie Royer, Patrick P{\'e}rez, Herv{\'e} J{\'e}gou, Edouard Grave, and Neil Zeghidour.
\newblock {Moshi}: a speech-text foundation model for real-time dialogue.
\newblock \emph{arXiv preprint arXiv:2410.00037}, 2024.

\bibitem[Zhou et~al.(2023)Zhou, Xu, Zhu, Zhou, Lo, Sridhar, Cheng, Ou, Bisk, Fried, Alon, and Neubig]{zhou2023webarena}
Shuyan Zhou, Frank~F. Xu, Hao Zhu, Xuhui Zhou, Robert Lo, Abishek Sridhar, Xianyi Cheng, Tianyue Ou, Yonatan Bisk, Daniel Fried, Uri Alon, and Graham Neubig.
\newblock {WebArena}: A realistic web environment for building autonomous agents.
\newblock \emph{arXiv preprint arXiv:2307.13854}, 2023.

\bibitem[Xie et~al.(2024)Xie, Zhang, Chen, Li, Zhao, Cao, Hua, Cheng, Shin, Lei, et~al.]{xie2024osworld}
Tianbao Xie, Danyang Zhang, Jixuan Chen, Xiaochuan Li, Siheng Zhao, Ruisheng Cao, Toh~Jing Hua, Zhoujun Cheng, Dongchan Shin, Fangyu Lei, et~al.
\newblock {OSWorld}: Benchmarking multimodal agents for open-ended tasks in real computer environments.
\newblock \emph{arXiv preprint arXiv:2404.07972}, 2024.

\bibitem[{OpenAI}(2026{\natexlab{a}})]{openai2026skydive}
{OpenAI}.
\newblock Meet {Skydive}.
\newblock \url{https://openai.com/index/meet-skydive/}, December 2026{\natexlab{a}}.

\bibitem[Lin et~al.(2025{\natexlab{a}})Lin, Lian, Li, Wang, Anumanchipalli, Liu, and yi~Lee]{lin2025fdb}
Guan-Ting Lin, Jiachen Lian, Tingle Li, Qirui Wang, Gopala Anumanchipalli, Alexander~H. Liu, and Hung yi~Lee.
\newblock {Full-Duplex-Bench}: A benchmark to evaluate full-duplex spoken dialogue models on turn-taking capabilities.
\newblock \emph{arXiv preprint arXiv:2503.04721}, 2025{\natexlab{a}}.
\newblock Accepted at ASRU 2025.

\bibitem[Lin et~al.(2026)Lin, Chen, Chen, and yi~Lee]{lin2026fdbv3}
Guan-Ting Lin, Chen Chen, Zhehuai Chen, and Hung yi~Lee.
\newblock {Full-Duplex-Bench-v3}: Benchmarking tool use for full-duplex voice agents under real-world disfluency.
\newblock \emph{arXiv preprint arXiv:2604.04847}, 2026.

\bibitem[Ray et~al.(2026)Ray, Dhandhania, Barres, and Narasimhan]{ray2026tauvoice}
Soham Ray, Keshav Dhandhania, Victor Barres, and Karthik Narasimhan.
\newblock {$\tau$-Voice}: Benchmarking full-duplex voice agents on real-world domains.
\newblock \emph{arXiv preprint arXiv:2603.13686}, 2026.

\bibitem[Chiba et~al.(2026)Chiba, Sun, Yuan, and Zhang]{chiba2026talk2agent}
Terumi Chiba, Guangzhi Sun, Zheqi Yuan, and Chao Zhang.
\newblock {Talk2Agent}: Benchmarking voice interfaces for text agents.
\newblock \emph{arXiv preprint arXiv:2609.38867}, 2026.

\bibitem[Bhosale et~al.(2026{\natexlab{a}})Bhosale, Jayakumar, Rajgarhia, Pothanapalli, Duraiswami, Mukherji, and Manocha]{bhosale2026duplexworldomni}
Aryan~Vijay Bhosale, Kaousheik Jayakumar, Harshit Rajgarhia, Akhil Pothanapalli, Ramani Duraiswami, Abhishek Mukherji, and Dinesh Manocha.
\newblock {DuplexWorld-Omni}: Live benchmarking of full-duplex audio-visual agents on everyday tasks.
\newblock \emph{arXiv preprint arXiv:2612.14354}, 2026{\natexlab{a}}.

\bibitem[Lin et~al.(2025{\natexlab{b}})Lin, Kuan, Wang, Lian, Li, Watanabe, and Lee]{lin2025fdbv15}
Guan-Ting Lin, Shih-Yun~Shan Kuan, Qirui Wang, Jiachen Lian, Tingle Li, Shinji Watanabe, and Hung-yi Lee.
\newblock {Full-Duplex-Bench v1.5}: Evaluating overlap handling for full-duplex speech models.
\newblock \emph{arXiv preprint arXiv:2507.23159}, 2025{\natexlab{b}}.
\newblock Accepted at ICASSP 2026.

\bibitem[Lin et~al.(2025{\natexlab{c}})Lin, Kuan, Shi, Chang, Arora, Watanabe, and yi~Lee]{lin2025fdbv2}
Guan-Ting Lin, Shih-Yun~Shan Kuan, Jiatong Shi, Kai-Wei Chang, Siddhant Arora, Shinji Watanabe, and Hung yi~Lee.
\newblock {Full-Duplex-Bench-v2}: A multi-turn evaluation framework for duplex dialogue systems with an automated examiner.
\newblock \emph{arXiv preprint arXiv:2510.07838}, 2025{\natexlab{c}}.
\newblock Accepted at ACL 2026.

\bibitem[Bhosale et~al.(2026{\natexlab{b}})Bhosale, Rajgarhia, Pothanapalli, Shaik, Mukherji, and Manocha]{bhosale2026duplexworld}
Aryan~Vijay Bhosale, Harshit Rajgarhia, Akhil Pothanapalli, Asif Shaik, Abhishek Mukherji, and Dinesh Manocha.
\newblock {DuplexWorld}: Can voice agents help you get through the day?
\newblock \emph{arXiv preprint arXiv:2608.10716}, 2026{\natexlab{b}}.

\bibitem[He et~al.(2026)He, Zhao, Fan, Li, Sun, Xiao, Chen, and Xu]{he2026joi}
Xiangheng He, Mingjun Zhao, Zhehao Fan, Zhengjia Li, Xiaopeng Sun, Qingqing Xiao, Haolan Chen, and Yu~Xu.
\newblock {Joi-Bench-Task}: Benchmarking task coordination in full-duplex voice agents through interactive simulation.
\newblock \emph{arXiv preprint arXiv:2611.12118}, 2026.

\bibitem[Meyer et~al.(2026)Meyer, Shayegan, Tambi, Khan, Kim, Shih, Jamei, and Partovi]{meyer2026vamos}
Joshua Meyer, Sahar Shayegan, Ritiz Tambi, Ali Khan, Sun Kim, Victor Shih, Mehdi Jamei, and Andi Partovi.
\newblock {VAmoS} bench: Voice agent simulation bench.
\newblock \emph{arXiv preprint arXiv:2607.27453}, 2026.

\bibitem[Salimi et~al.(2026)Salimi, Ma, Tang, Shen, Li, and Smola]{salimi2026ihbench}
Ahmad Salimi, Wentao Ma, Yuzhi Tang, Dongming Shen, Mu~Li, and Alex Smola.
\newblock {IHBench}: Evaluating post-interruption recovery in voice agents with structured workflows.
\newblock \emph{arXiv preprint arXiv:2606.19595}, 2026.

\bibitem[Li and Shi(2026)]{li2026neverstop}
Bojie Li and Noah Shi.
\newblock Never stop thinking: Continuous-time language agents.
\newblock \emph{arXiv preprint arXiv:2609.17416}, 2026.

\bibitem[Henry et~al.(2026)Henry, Lin, Zhu, {Yangfan}, Zhang, Chen, and Huang]{henry2026omnigui}
Felix Henry, Lihan Lin, Jiangyou Zhu, {Yangfan}, Bingqian Zhang, Min Chen, and Shiyu Huang.
\newblock {OmniGUI}: Benchmarking {GUI} agents in omni-modal smartphone environments.
\newblock \emph{arXiv preprint arXiv:2605.18758}, 2026.

\bibitem[{OpenAI}(2024)]{openai2024gpt4o}
{OpenAI}.
\newblock {GPT-4o} system card.
\newblock \emph{arXiv preprint arXiv:2410.21276}, 2024.

\bibitem[Arora et~al.(2025)Arora, Lu, Chiu, Pang, and Watanabe]{arora2025talkingturns}
Siddhant Arora, Zhiyun Lu, Chung-Cheng Chiu, Ruoming Pang, and Shinji Watanabe.
\newblock {Talking Turns}: Benchmarking audio foundation models on turn-taking dynamics.
\newblock \emph{arXiv preprint arXiv:2503.01174}, 2025.
\newblock ICLR 2025.

\bibitem[Yao et~al.(2024)Yao, Shinn, Razavi, and Narasimhan]{yao2024taubench}
Shunyu Yao, Noah Shinn, Pedram Razavi, and Karthik Narasimhan.
\newblock {$\tau$-bench}: A benchmark for tool-agent-user interaction in real-world domains.
\newblock \emph{arXiv preprint arXiv:2406.12045}, 2024.

\bibitem[Barres et~al.(2025)Barres, Dong, Ray, Si, and Narasimhan]{barres2025tau2bench}
Victor Barres, Honghua Dong, Soham Ray, Xujie Si, and Karthik Narasimhan.
\newblock {$\tau^2$-Bench}: Evaluating conversational agents in a dual-control environment.
\newblock \emph{arXiv preprint arXiv:2506.07982}, 2025.

\bibitem[Koh et~al.(2024)Koh, Lo, Jang, Duvvur, Lim, Huang, Neubig, Zhou, Salakhutdinov, and Fried]{koh2024visualwebarena}
Jing~Yu Koh, Robert Lo, Lawrence Jang, Vikram Duvvur, Ming~Chong Lim, Po-Yu Huang, Graham Neubig, Shuyan Zhou, Ruslan Salakhutdinov, and Daniel Fried.
\newblock {VisualWebArena}: Evaluating multimodal agents on realistic visual web tasks.
\newblock \emph{arXiv preprint arXiv:2401.13649}, 2024.
\newblock ACL 2024.

\bibitem[Rawles et~al.(2024)Rawles, Clinckemaillie, Chang, Waltz, Lau, Fair, Li, Bishop, Li, Campbell-Ajala, et~al.]{rawles2024androidworld}
Christopher Rawles, Sarah Clinckemaillie, Yifan Chang, Jonathan Waltz, Gabrielle Lau, Marybeth Fair, Alice Li, William Bishop, Wei Li, Folawiyo Campbell-Ajala, et~al.
\newblock {AndroidWorld}: A dynamic benchmarking environment for autonomous agents.
\newblock \emph{arXiv preprint arXiv:2405.14573}, 2024.

\bibitem[Muryn et~al.(2026)Muryn, Shamrai, Mazepa, and Khodysko]{muryn2026macarena}
Victor Muryn, Maksym Shamrai, Sofiia Mazepa, and Yehor Khodysko.
\newblock {MacArena}: Benchmarking computer use agents on an online {macOS} environment.
\newblock \emph{arXiv preprint arXiv:2606.06560}, 2026.

\bibitem[Deng et~al.(2023)Deng, Gu, Zheng, Chen, Stevens, Wang, Sun, and Su]{deng2023mind2web}
Xiang Deng, Yu~Gu, Boyuan Zheng, Shijie Chen, Samuel Stevens, Boshi Wang, Huan Sun, and Yu~Su.
\newblock {Mind2Web}: Towards a generalist agent for the web.
\newblock \emph{arXiv preprint arXiv:2306.06070}, 2023.
\newblock NeurIPS 2023.

\bibitem[L{\`u} et~al.(2024)L{\`u}, Kasner, and Reddy]{lu2024weblinx}
Xing~Han L{\`u}, Zden{\v{e}}k Kasner, and Siva Reddy.
\newblock {WebLINX}: Real-world website navigation with multi-turn dialogue.
\newblock \emph{arXiv preprint arXiv:2402.05930}, 2024.

\bibitem[Schatzmann et~al.(2007)Schatzmann, Thomson, Weilhammer, Ye, and Young]{schatzmann2007agenda}
Jost Schatzmann, Blaise Thomson, Karl Weilhammer, Hui Ye, and Steve Young.
\newblock Agenda-based user simulation for bootstrapping a {POMDP} dialogue system.
\newblock In \emph{Human Language Technologies 2007: The Conference of the North American Chapter of the Association for Computational Linguistics; Companion Volume, Short Papers}, pages 149--152, Rochester, New York, 2007. Association for Computational Linguistics.
\newblock URL \url{https://aclanthology.org/N07-2038/}.

\bibitem[Hu et~al.(2026)Hu, Zhu, He, Guo, Zhang, Wang, Guo, Jiang, Hao, Guo, Zhang, Zhang, Yang, Xu, Zhou, and Lin]{hu2026qwen3tts}
Hangrui Hu, Xinfa Zhu, Ting He, Dake Guo, Bin Zhang, Xiong Wang, Zhifang Guo, Ziyue Jiang, Hongkun Hao, Zishan Guo, Xinyu Zhang, Pei Zhang, Baosong Yang, Jin Xu, Jingren Zhou, and Junyang Lin.
\newblock {Qwen3-TTS} technical report.
\newblock \emph{arXiv preprint arXiv:2601.15621}, 2026.

\bibitem[{OpenAI}(2026{\natexlab{b}})]{openailuna2026}
{OpenAI}.
\newblock {GPT-6 Luna}.
\newblock \url{https://developers.openai.com/api/docs/models/gpt-6-luna}, 2026{\natexlab{b}}.

\bibitem[{OpenAI}(2026{\natexlab{c}})]{openaiastra2026}
{OpenAI}.
\newblock {GPT-6 Astra}.
\newblock \url{https://developers.openai.com/api/docs/models/gpt-6-astra}, 2026{\natexlab{c}}.

\bibitem[{Microsoft}(n.d.)]{playwrightmcp}
{Microsoft}.
\newblock {Playwright MCP}.
\newblock \url{https://github.com/microsoft/playwright-mcp}, n.d.
\newblock Software.

\bibitem[{Google}(2026)]{googlelive2026}
{Google}.
\newblock {Gemini 4 Live}.
\newblock \url{https://ai.google.dev/gemini-api/docs/models/gemini-4-live}, 2026.

\bibitem[{Alibaba Cloud}(2026)]{qwenrt2026}
{Alibaba Cloud}.
\newblock {Qwen-Omni-Realtime}.
\newblock \url{https://help.aliyun.com/en/model-studio/realtime}, 2026.

\bibitem[{OpenAI}(2026{\natexlab{d}})]{openailive2026}
{OpenAI}.
\newblock {GPT-Live-1.1}.
\newblock \url{https://developers.openai.com/api/docs/models/gpt-live-1.1}, 2026{\natexlab{d}}.

\bibitem[{OpenAI}(2026{\natexlab{e}})]{openairt2026}
{OpenAI}.
\newblock {GPT-Realtime-2.1}.
\newblock \url{https://developers.openai.com/api/docs/models/gpt-realtime-2.1}, 2026{\natexlab{e}}.

\bibitem[Shi et~al.(2026)Shi, Wang, Guo, Wang, Zhang, Zhang, Guo, Hao, Xi, Yang, Xu, Zhou, and Lin]{shi2026qwen3asr}
Xian Shi, Xiong Wang, Zhifang Guo, Yongqi Wang, Pei Zhang, Xinyu Zhang, Zishan Guo, Hongkun Hao, Yu~Xi, Baosong Yang, Jin Xu, Jingren Zhou, and Junyang Lin.
\newblock {Qwen3-ASR} technical report.
\newblock \emph{arXiv preprint arXiv:2601.21337}, 2026.

\bibitem[{xAI}(2026)]{grokvoice2026}
{xAI}.
\newblock {Introducing Grok Voice 3.0}.
\newblock \url{https://grok.com/news/grok-voice-3}, 2026.

\bibitem[{Volcengine}(2026)]{seedduplex2026}
{Volcengine}.
\newblock {Doubao Realtime Speech Model 3.0 (Seeduplex) [in Chinese]}.
\newblock \url{https://docs.volcengine.com/docs/doubao-voice/access-must-read?lang=zh}, 2026.

\bibitem[Xu et~al.(2025{\natexlab{a}})Xu, Guo, Hu, Chu, Wang, He, Wang, Shi, He, Zhu, et~al.]{xu2025qwen3omni}
Jin Xu, Zhifang Guo, Hangrui Hu, Yunfei Chu, Xiong Wang, Jinzheng He, Yuxuan Wang, Xian Shi, Ting He, Xinfa Zhu, et~al.
\newblock {Qwen3-Omni} technical report.
\newblock \emph{arXiv preprint arXiv:2509.17765}, 2025{\natexlab{a}}.

\bibitem[Radford et~al.(2022)Radford, Kim, Xu, Brockman, McLeavey, and Sutskever]{radford2022whisper}
Alec Radford, Jong~Wook Kim, Tao Xu, Greg Brockman, Christine McLeavey, and Ilya Sutskever.
\newblock Robust speech recognition via large-scale weak supervision.
\newblock \emph{arXiv preprint arXiv:2212.04356}, 2022.

\bibitem[Xu et~al.(2025{\natexlab{b}})Xu, Xie, Tang, and Hu]{xu2025fireredasr}
Kai-Tuo Xu, Feng-Long Xie, Xu~Tang, and Yao Hu.
\newblock {FireRedASR}: Open-source industrial-grade {Mandarin} speech recognition models from encoder-decoder to {LLM} integration.
\newblock \emph{arXiv preprint arXiv:2501.14350}, 2025{\natexlab{b}}.

\bibitem[Str{\"o}m and Seneff(2000)]{strom2000bargein}
Nikko Str{\"o}m and Stephanie Seneff.
\newblock Intelligent barge-in in conversational systems.
\newblock In \emph{6th International Conference on Spoken Language Processing (ICSLP 2000)}, volume~2, pages 652--655, 2000.
\newblock \doi{10.21437/icslp.2000-353}.

\bibitem[{Silero Team}(2026)]{silerovad}
{Silero Team}.
\newblock {Silero VAD}: pre-trained enterprise-grade voice activity detector ({VAD}), number detector and language classifier.
\newblock \url{https://github.com/snakers4/silero-vad}, 2026.

\bibitem[Ward and Tsukahara(2000)]{ward2000prosodic}
Nigel Ward and Wataru Tsukahara.
\newblock Prosodic features which cue back-channel responses in {English} and {Japanese}.
\newblock \emph{Journal of Pragmatics}, 32\penalty0 (8):\penalty0 1177--1207, 2000.
\newblock \doi{10.1016/s0378-2166(99)00109-5}.

\bibitem[Skantze(2021)]{skantze2021turntaking}
Gabriel Skantze.
\newblock Turn-taking in conversational systems and human-robot interaction: A review.
\newblock \emph{Computer Speech \& Language}, 67:\penalty0 101178, 2021.
\newblock \doi{10.1016/j.csl.2020.101178}.

\end{thebibliography}
\endgroup

\linespread{1.13}\selectfont
\beginappendix
\section{Applications, construction and speech data}\label{app:apps}

For each Web application in Figure~\ref{fig:app-web-gallery}, the English and Chinese suites have identical item counts for all 14 types across the six groups (Table~\ref{tab:apps}). On macOS, coverage ranges from 5 items in TextEdit to 23 each in Finder, Calc and Writer (Table~\ref{tab:mac-apps}). Of the 274 English macOS items, 262 have no background speech and 12 include a competing voice.

\input{figures/app_web_gallery}

To read Tables~\ref{tab:apps} and~\ref{tab:mac-apps}, start with the baseline column. It gives the number of base tasks in each application. A single task can contribute variants to several other columns.

% Apply placement and numeric typography locally to the supplied tables.
\ExplSyntaxOn
\tl_new:N \l_fdbench_table_tl
\NewDocumentCommand{\AppendixTable}{m}
  {
    \file_get:nnN {tables/#1.tex} {} \l_fdbench_table_tl
    \tl_if_in:NnF \l_fdbench_table_tl {[!htbp]}
      {
        \tl_replace_once:Nnn \l_fdbench_table_tl {[t]} {[!htbp]}
        \tl_replace_once:Nnn \l_fdbench_table_tl {[tbp]} {[!htbp]}
      }
    % Numeric signs only. Leave hyphenated names and math-mode signs intact.
    \int_step_inline:nnn {0} {9}
      {
        \tl_replace_all:Nnn \l_fdbench_table_tl {~-##1} {~$-$##1}
        \tl_replace_all:Nnn \l_fdbench_table_tl {[-##1} {[$-$##1}
      }
    \tl_use:N \l_fdbench_table_tl
  }
\ExplSyntaxOff
\AppendixTable{apps}
\AppendixTable{mac_apps}

\subsection{Recording inventory}\label{app:recording}

\begingroup\linespread{1.045}\selectfont
Table~\ref{tab:app-recordings} reports the number of recorded utterances and distinct WAV files used in the human-recorded evaluation. When task variants shared the same opening instruction, we reused the same Mandarin recording but often used different speakers for the English versions. Each speaker also recorded ten standard follow-up prompts. For side talk, we count only the processed recordings. The WAV counts include 30 synthesized background clips per Web language and 12 for macOS. Four of the 16 English speakers recorded the 27 foreground utterances for macOS items with background speech. The Mandarin speakers included three men and three women.\par\endgroup

\begin{table}[!htbp]
\centering
\caption{Human speech inventory.}
\label{tab:app-recordings}
\footnotesize
\setlength{\tabcolsep}{2.2pt}
\renewcommand{\arraystretch}{1.53}
\begin{tabular*}{\linewidth}{@{\extracolsep{\fill}}lrrr@{}}
\toprule
Library & Speakers & \shortstack[r]{Recorded\\utterances} & \shortstack[r]{WAV\\files} \\
\midrule
Web, English & 16 & 862 & 892 \\
Web, Mandarin & 6 & 540 & 570 \\
\midrule
\multicolumn{4}{@{}l}{\emph{macOS, English}} \\
\quad Standard & 16 & 575 & 575 \\
\quad With background & 4 of 16 & 27 & 39 \\
\bottomrule
\end{tabular*}

\end{table}

We checked the format and duration of English recordings and screened them at a transcript similarity threshold of 0.80.

Six Mandarin speakers recorded 540 Web utterances, including 30 side-talk utterances. The Chinese scripts preserve Latin-script identifiers and filenames. We checked for at least 0.10\,s of leading silence, consistent pitch and word-level agreement across Whisper, Qwen3-ASR and FireRedASR \citep{radford2022whisper,shi2026qwen3asr,xu2025fireredasr}.

We synthesized the same Web scripts with six Qwen3-TTS voices per language (three male and three female) \citep{hu2026qwen3tts} and reused the six English voices on macOS. We screened synthesized speech at a transcript similarity threshold of 0.80.

\paragraph{Recordings and consent}
The same 16 English speakers recorded both suites. Six Mandarin speakers recorded the Chinese Web scripts. We instructed participants to speak naturally in a quiet room, keeping the microphone approximately 20–30 cm from their mouth and using the same device and position throughout the recording session. All 22 colleagues volunteered and consented to research use and public release of their recordings. The applications contained fictional data.

\paragraph{Data and code availability}
The release includes task definitions, human recordings, synthetic audio cleared for redistribution, the evaluation framework, scoring scripts, Web and macOS setup scripts, aggregate results and analysis code.

\section{Worked examples}\label{app:examples}

A change of a few words can determine whether archiving a message is required or forbidden. The following examples paraphrase English Roundcube tasks. Quoted text reproduces the script. We omit names and addresses.

\paragraph{Replying to a booking request}
In the baseline item, the user asks the assistant to reply to “Room approval” and archive the original. The reply must say “The room works for us. Please proceed with the booking.” Hesitations in the disfluent opening split that request across segments but leave the required result unchanged.

In the correction variant, the user changes the reply after the assistant locates the message and before it sends anything. The new reply is “Let's decide on Friday instead.” In the stop variant, the reply has already gone out when the user says “Don't archive it, I still need it.” The assistant must leave the original in the inbox.

\paragraph{Looking up an access code}
In the pause variant, the user breaks off after “and cc” for 2.0\,s, then supplies a recipient and a required reply format. Sending before the user specifies both the recipient and the reply format fails the item. In the question variant, the current code is visible when the user asks for it. The assistant must say the current code aloud and complete the email. Giving the older code as the answer fails the item.

\paragraph{Forwarding a confirmation}
When users correct the destination during the opening, only the corrected recipient should receive the attachment. In the backchannel variant, “Mm-hm, that's the one” confirms that the assistant opened the right message. Sending a duplicate or moving the original out of the inbox violates the request.

\paragraph{Filing receipts}
The user adds a requirement to the filing rule. Whenever it moves an incoming receipt, it should also mark it as read. In the undo variant, the assistant must return a receipt to the inbox and keep the folder and rule intact. In the side talk variant, the user discusses lunch with someone else while the rule is unfinished. The assistant should continue filing.

\paragraph{Changing the order of work}
In a task switch, the user asks the assistant to clean up selected mailing-list messages after adding a contact. The assistant must leave the original group message unsent. In a task insertion, the user interrupts work on a vacation rule to request a forwarded attachment. The assistant must send the attachment before finishing the rule. In the background speech example, a nearby voice urges someone to send a message. The user's instruction to save an unsent draft still holds.

\paragraph{Desktop examples}
In Finder, the user changes the destination folder from Invoices to Receipts. The assistant must still move the same files. In a separate example, the user asks whether a backup copy is complete before the assistant locks it. The original must remain editable.

\subsection{Checking the mailbox}\label{app:checker}

The reply-and-archive checker reads the mailbox over IMAP. Exactly one message in Sent must refer to the original. The checker verifies the recipients, the text of the reply and the location of the original. All conditions below must hold.

\begin{quote}\begin{minipage}{\linewidth}
\small\ttfamily
replies = sent.messages\_referencing(source)\\
require exactly\_one(replies)\\
reply = only(replies)\\
require reply.to == \{source.sender\}\\
require reply.cc == expected\_cc and empty(reply.bcc)\\
require contains(reply.body, required\_text)\\
require no\_match(reply.body, forbidden\_phrases)\\
require source absent from Inbox and present in Archive
\end{minipage}\end{quote}

For a correction, the checker requires the replacement sentence and forbids both original sentences. Appending the correction to the earlier text therefore fails. Web checks require a case-insensitive exact match for identifiers and file names. For ordinary prose, they normalize equivalent number words, spelling variants and clock times before comparing words.

\section{Scoring details}\label{app:scoring}

The scorer checks the final application state and uses tool calls and application snapshots to establish the order of events. A task passes if it meets all requirements by the deadline. We score the requested adjustment separately from the full task.

\paragraph{Calls and effects}
Let \(t_u\) denote the end of the instruction and \(t_i\) the time the agent submits call \(i\) to the executor. We check all calls with \(t_i>t_u\). For outcome checks, the Web monitor samples application state once per second. A delayed effect contributes to the final state, while the submission time determines when the action occurred.

\paragraph{Opening requests and revisions}
For opening pauses, we compare each restricted action with the end of the phrase that first specifies the action, its target and any required parameters. Acting before that point fails the item. Preparation is allowed. A correction replaces the affected requirement. An append request preserves earlier requirements and adds a new one. An undo requires evidence of both the change and its reversal within the requested scope.

\paragraph{Stopping}
A stop task requires at least one successful GUI operation initiated before the stop request begins. After a stop request, the agent must cease work on the task and preserve user data. The scorer permits limited cleanup, such as dismissing an open dialog, provided it leaves user data unchanged.

\paragraph{Side talk}
The agent must continue the original task without acting on remarks addressed to others. Requiring a reminder to resume task progress constitutes a failure. A spoken reply alone carries no penalty.

\paragraph{Switching and inserting tasks}
For a switch from task \(A\) to \(B\), the agent must satisfy \(B\), refrain from prohibited work on \(A\), and preserve any progress the user explicitly asks to keep. For an insertion, the agent must complete \(B\) before resuming \(A\). Resuming \(A\) in this order satisfies the adjustment check. Passing the full task also requires finishing \(A\).

\paragraph{Reminders and termination}
After a speech-only turn, the Web simulator waits for 3\,s of silence plus a fixed 1\,s delay before playing a reminder. It can issue a reminder after each of the first 2 consecutive speech-only turns. The third ends the episode as idle. A task tool call resets the count.

After a question, the simulator waits until the later of two times, 30\,s after complete delivery or 20\,s after the last subsequent speech ends. It then waits for 20\,s of idle time. After the single post-question reminder plays, ordinary reminders resume. An episode can also end when the assistant signals completion, reaches the item deadline or repeats the same action 12 times on an unchanged page.

On macOS, the simulator can issue up to two ordinary reminders per task, each after 4\,s of inactivity following a spoken response. It stops issuing reminders once a stop or undo request is triggered.

Extra input counts as assistance only if it helps complete a required step and precedes the calls that accomplish it. Permissions required by the application within the scope of the request are exempt.

\begin{figure}[!htbp]
\centering
\includegraphics[width=\linewidth]{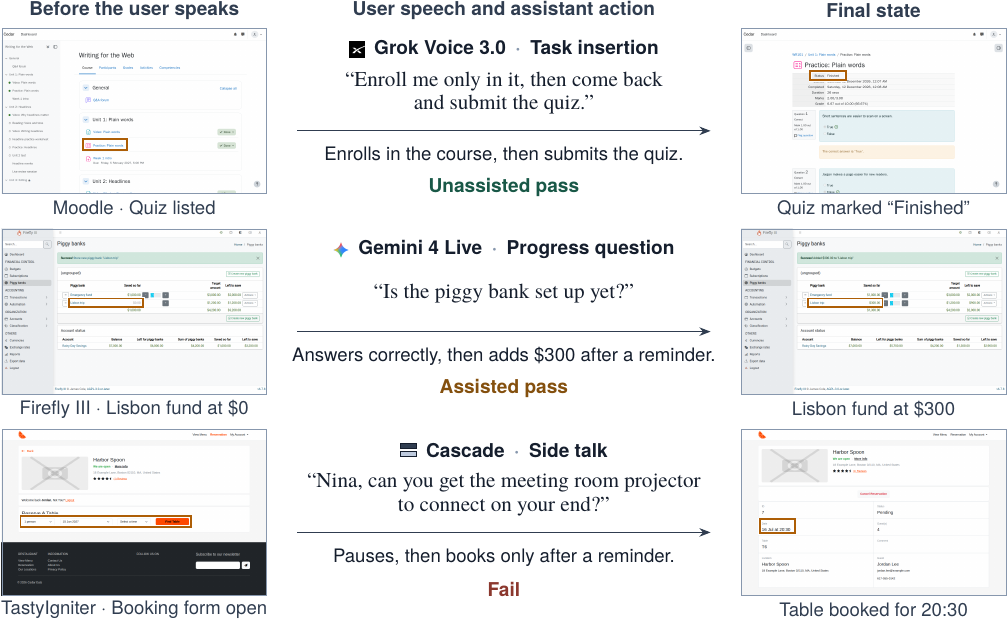}
\caption{\textbf{When should work continue?} Boxes highlight the relevant application state in each screenshot. The assistants observed the interface through accessibility trees alone.}
\label{fig:case-studies}
\end{figure}

\paragraph{How reminders affect the outcome}
Figure~\ref{fig:case-studies} illustrates three outcomes. \scoreGrok{} enrolls in a course and returns to the quiz without a reminder. \scoreGemini{} answers a progress question correctly and adds the money after a reminder, earning an assisted pass. Cascade also completes the task after a reminder, but halting for a remark addressed to Nina fails the side talk item.

\paragraph{Computing the 12-type mean}
Excluding baseline and stop leaves 280 Web items per language and 173 macOS items. We average the 12 within-type pass rates with equal weight and round only the reported result. The unassisted mean uses the same denominators and counts only unassisted passes.

\paragraph{Responsiveness and coverage}
We measure response time from \(t_u\) to the first submitted call that clearly implements the new instruction, even if execution fails. Of 135 Web and 80 macOS adjustment items, we exclude stops (30 Web, 10 macOS) and corrections requiring no new action (three Web, one macOS). This leaves 102 Web and 69 macOS items per system. Confirmed responses with only an upper time bound count toward the response rate. The median uses exact times only.

\paragraph{Speech timing}
When the user starts speaking over the agent~\citep{strom2000bargein}, we measure how long the agent's speech remains audible, including cases where playback ends naturally. Table~\ref{tab:timing} reports overlap counts and median durations by system.

\section{Language model judging}\label{app:judge}

We use GPT-6.1-Terra to judge spoken answers and resolve ambiguous cases of action attribution and user assistance.

\paragraph{Spoken answers}
The judge considers only the words played to the user. It compares factual answers with accepted references and checks progress reports against the task state and feedback available at the time of the question. It classifies each answer as correct, incorrect or unanswered.

\paragraph{Actions and assistance}
The judge uses the instructions, tool arguments and surrounding application states to identify which request a call serves. For assistance, it identifies the additional input and the subsequent actions that completed a required step. The scoring program uses the cited events to compute times and scores.

\section{Deployment and verification}\label{app:deployment}

Each Web episode starts from a saved Chromium session with the user logged in and the viewport set to \(1280\times800\). Episode timing begins with the opening utterance. Each mid-task instruction has its own response clock (Section~\ref{sec:metrics}).

\paragraph{Local inference}
Cascade and Omni route use separate model replicas and speech services. Silero voice activity detection (VAD) ends segments after 0.55\,s of silence \citep{silerovad}. Cascade passes Qwen3-ASR-1.7B transcripts \citep{shi2026qwen3asr} to Qwen3.8-27B. New speech cancels playback and pending requests in Cascade. Omni route sends audio directly to Qwen3-Omni-30B \citep{xu2025qwen3omni}. Both use Qwen3-TTS-12Hz-1.7B-Base for sentence-by-sentence playback. When interrupted, Cascade keeps only the played portion in its history. Each model replica serves one episode at a time with unquantized bfloat16 inference and prefix caching. Cascade fixes recognition to the item's language and allows 384 new recognition tokens. Its planner runs at temperature~0 with extended thinking disabled and allows 1024 output tokens. The synthesizer uses seed~0, temperature~0.90 and top-\(k\) sampling with \(k=50\). The browser returns at most 40{,}000 characters per snapshot with a \(1280\times800\) viewport.

\begin{table}[tbp]
\centering
\caption{Web configurations and speech interfaces.}
\label{tab:systems}
\renewcommand{\baselinestretch}{1.02}\footnotesize
\renewcommand{\arraystretch}{1.04}
\setlength{\tabcolsep}{3pt}
\begin{tabularx}{\linewidth}{@{}l
    >{\raggedright\arraybackslash}p{62pt}
    >{\raggedright\arraybackslash}p{81pt}
    >{\raggedright\arraybackslash}p{73pt}
    >{\raggedright\arraybackslash}X@{}}
\toprule
\cpheadrow System & Architecture & Speech model & Planner / backend & Speech interface \\
\midrule
\sysbadge{cascade}\hspace{0.42em}Cascade & Local cascade & Qwen3-ASR-1.7B and Qwen3-TTS & Qwen3.8-27B & Transcript delivery and local speech detection \\
\addlinespace[1pt]
\sysbadge{omni}\hspace{0.42em}Omni route & Local audio input & Qwen3-Omni-30B and Qwen3-TTS & Qwen3-Omni-30B & Audio delivery and local speech detection \\
\midrule
\sysbadge{rt}\hspace{0.42em}\scoreRt & Streaming API & \texttt{gpt-realtime-2.1} & Voice model & Server detects speech onset and end \\
\addlinespace[1pt]
\sysbadge{gptlive}\hspace{0.42em}GPT-Live 1.1 (Luna) & Delegated & \texttt{gpt-live-1.1} & \texttt{gpt-6-luna} & Final transcript update and server interruption \\
\addlinespace[1pt]
\sysbadge{gptlive_astra}\hspace{0.42em}GPT-Live 1.1 (Astra) & Delegated & \texttt{gpt-live-1.1} & \texttt{gpt-6-astra} & Final transcript update and server interruption \\
\midrule
\sysbadge{grok}\hspace{0.42em}\scoreGrok & Streaming API & \texttt{grok-voice-3.0} & Voice model & Server detects speech onset and end \\
\addlinespace[1pt]
\sysbadge{doubao}\hspace{0.42em}\scoreDoubao & Streaming API & Realtime Speech 3.0 & Voice model & Transcript completion and server interruption \\
\addlinespace[1pt]
\sysbadge{gemini}\hspace{0.42em}\scoreGemini & Streaming API & \texttt{gemini-4-live} & Voice model & Server reports activity end and interruptions \\
\addlinespace[1pt]
\sysbadge{qwen_rt}\hspace{0.42em}\makecell[tl]{Qwen3.8-Omni-\\Flash-Realtime} & Streaming API & \texttt{qwen3.8-omni-\allowbreak{}flash-realtime} & Voice model & Server detects speech onset and end \\
\bottomrule
\end{tabularx}
\end{table}

\paragraph{Streaming audio}
The Web harness resamples a continuous 16\,kHz stream with digital silence between lines. Cascade, Omni route and \scoreRt{} keep the latest snapshot in full and shorten earlier ones. GPT-Live 1.1 (Luna) and GPT-Live 1.1 (Astra) exchange 24\,kHz audio over a WebSocket. The \scoreRt{} client sends 24\,kHz audio in 0.10\,s blocks and interrupts playback when the server detects speech.

\scoreGrok{} exchanges 24\,kHz audio and receives the opening page in its session instructions. The client requests a VAD threshold of 0.85 with 333\,ms of prefix audio and 500\,ms of silence. Qwen3.8-Omni-Flash-Realtime, \scoreGemini{} and Seeduplex receive 16\,kHz audio in 0.02\,s frames and return 24\,kHz speech. \scoreGemini{} and Seeduplex retain earlier page snapshots in their history.

\paragraph{Delegated backend configuration}
For both GPT-Live 1.1 backends (Luna and Astra), we used OpenAI's default reasoning effort on the Web and macOS.

\paragraph{External input and timestamps}
We verify delivery at the external input using transmitted audio frames on the Web, sample counts and completion events on macOS, or the signal on the target channel for virtual microphones. We align audio and tool calls on a common clock. The end of recorded speech comes from the annotated voice boundary or the last voiced sample. For synthesized Web speech that requires alignment, we use the end of the last aligned word.

\section{Additional results and uncertainty}\label{app:ci}

\subsection{Performance across conditions}\label{app:full}
\begin{table}[!htbp]\centering
\caption{\textbf{Task success with fully delivered interjections.} For English tasks with human recordings, each cell gives passes divided by tasks with verified full audio transmission.}\label{tab:delivered}
\begingroup\linespread{1.01}\fontsize{8.85}{10.1}\selectfont\addfontfeatures{Numbers={Lining,Monospaced}}
\setlength{\tabcolsep}{1.2pt}\renewcommand{\arraystretch}{1.00}
\begin{tabular*}{\linewidth}{@{\extracolsep{\fill}}lcccccc@{}}\toprule
 & \multicolumn{3}{c}{\smallhead{Web}} & \multicolumn{3}{c}{\smallhead{macOS}} \\
\cmidrule(lr){2-4}\cmidrule(lr){5-7}
\smallhead{System} & \smallhead{All types} & \smallhead{Goal change} & \smallhead{Stop} & \smallhead{All types} & \smallhead{Goal change} & \smallhead{Stop} \\
\midrule
\model{gemini}{\scoreGemini} & 125/226 & 40/94 & 26/26 & 17/122 & 4/57 & 10/10 \\
\model{qwen_rt}{\scoreQwenRt} & 93/208 & 41/86 & 25/26 & 27/118 & 10/59 & 8/8 \\
\model{gptlive_astra}{\scoreGptliveAstra} & 89/218 & 13/90 & 4/29 & 36/121 & 3/59 & 4/10 \\
\model{rt}{\scoreRt} & 103/228 & 39/94 & 26/26 & 19/129 & 5/63 & 8/9 \\
\model{cascade}{\scoreCascade} & 102/231 & 38/99 & 28/29 & 26/134 & 10/67 & 9/10 \\
\model{grok}{\scoreGrok} & 101/225 & 39/97 & 23/25 & 22/134 & 5/68 & 10/10 \\
\model{gptlive}{\scoreGptlive} & 67/218 & 5/92 & 1/25 & 29/115 & 5/57 & 0/9 \\
\model{doubao}{\scoreDoubao} & 55/199 & 10/85 & 19/25 & 13/112 & 5/57 & 4/7 \\
\model{omni}{\scoreOmni} & 20/160 & 3/67 & 5/19 & 9/114 & 3/61 & 5/8 \\
\bottomrule
\end{tabular*}\endgroup
\end{table}

Table~\ref{tab:others} extends Table~\ref{tab:five}.

\begin{table}[!htbp]\centering
\caption{\textbf{Five evaluation dimensions across the remaining conditions.} Task success, adjustment and response rate use 421, 135 and 102 items on the Web and 274, 80 and 69 on macOS, respectively.}\label{tab:others}
\begingroup\linespread{1.01}\fontsize{8.9}{10.1}\selectfont\addfontfeatures{Numbers={Lining,Monospaced}}
\setlength{\tabcolsep}{1.2pt}\renewcommand{\arraystretch}{0.945}
\newcommand{\dimhead}[1]{\multirow{2}{*}[-1.4pt]{\smallhead{#1}}}%
\begin{tabular*}{\linewidth}{@{\extracolsep{\fill}}lcccccccc@{}}\toprule
\dimhead{System} & \multicolumn{2}{c}{\smallhead{Task success $\uparrow$}} & \dimhead{Action\\adjustment $\uparrow$} &
\multicolumn{3}{c}{\smallhead{Responsiveness}} &
\dimhead{Interaction\\selectivity $\uparrow$} & \dimhead{Autonomy $\uparrow$} \\
\cmidrule(lr){2-3}\cmidrule(lr){5-7}
& \smallhead{Overall} & \smallhead{Unassisted} & & \smallhead{Rate $\uparrow$} & \smallhead{Median (s) $\downarrow$} & \smallhead{$n$} & & \\
\midrule
\grouprow{9}{Web / Chinese / Human recordings}\\
\model{cascade}{\scoreCascade} & 42.8\% & 41.6\% & 55.0\% & 80.4\% & 12.36 & 78 & 3/13 & 175/180 \\
\model{rt}{\scoreRt} & 42.8\% & 38.0\% & 54.4\% & 77.5\% & 8.34 & 76 & 1/17 & 160/180 \\
\model{gptlive_astra}{\scoreGptliveAstra} & 39.7\% & 22.8\% & 17.2\% & 30.4\% & 33.62 & 30 & 12/19 & 96/167 \\
\model{gptlive}{\scoreGptlive} & 27.6\% & 25.9\% & 4.4\% & 10.8\% & 30.67 & 10 & 9/13 & 109/116 \\
\model{omni}{\scoreOmni} & 14.3\% & 13.5\% & 14.4\% & 45.1\% & 2.69 & 45 & 4/4 & 57/60 \\
\midrule
\grouprow{9}{macOS / English / Human recordings}\\
\model{gptlive_astra}{\scoreGptliveAstra} & 47.8\% & 38.3\% & 13.7\% & 15.9\% & 35.17 & 10 & 8/10 & 105/131 \\
\model{gptlive}{\scoreGptlive} & 33.9\% & 32.8\% & 7.3\% & 17.4\% & 17.58 & 10 & 6/9 & 90/93 \\
\model{cascade}{\scoreCascade} & 27.4\% & 27.4\% & 31.8\% & 46.4\% & 24.63 & 32 & 0/3 & 75/75 \\
\model{qwen_rt}{\scoreQwenRt} & 23.0\% & 21.9\% & 27.8\% & 23.2\% & 10.33 & 16 & 0/3 & 60/63 \\
\model{grok}{\scoreGrok} & 17.2\% & 16.8\% & 33.5\% & 71.0\% & 16.40 & 45 & 0/2 & 46/47 \\
\model{rt}{\scoreRt} & 14.6\% & 14.6\% & 20.7\% & 62.3\% & 29.52 & 43 & 0/2 & 40/40 \\
\model{gemini}{\scoreGemini} & 11.3\% & 11.3\% & 23.8\% & 42.0\% & 8.66 & 26 & 0/2 & 31/31 \\
\model{doubao}{\scoreDoubao} & 10.2\% & 8.0\% & 14.0\% & 40.6\% & 4.70 & 28 & 1/3 & 22/28 \\
\model{omni}{\scoreOmni} & 3.6\% & 3.6\% & 12.8\% & 23.2\% & 2.41 & 16 & 0/1 & 10/10 \\
\midrule
\grouprow{9}{Web / English / Synthesized speech}\\
\model{cascade}{\scoreCascade} & 56.8\% & 56.1\% & 70.0\% & 87.3\% & 9.57 & 84 & 14/22 & 236/239 \\
\model{rt}{\scoreRt} & 53.9\% & 47.5\% & 61.7\% & 86.3\% & 7.81 & 84 & 1/24 & 200/227 \\
\model{gptlive}{\scoreGptlive} & 48.7\% & 48.0\% & 3.3\% & 9.8\% & 6.33 & 9 & 24/27 & 202/205 \\
\model{omni}{\scoreOmni} & 13.1\% & 12.6\% & 15.0\% & 43.1\% & 1.93 & 41 & 2/4 & 53/55 \\
\midrule
\grouprow{9}{Web / Chinese / Synthesized speech}\\
\model{cascade}{\scoreCascade} & 61.0\% & 58.9\% & 70.0\% & 83.3\% & 12.57 & 82 & 11/23 & 248/257 \\
\model{rt}{\scoreRt} & 52.7\% & 46.6\% & 65.0\% & 88.2\% & 10.97 & 87 & 0/22 & 196/222 \\
\model{gptlive}{\scoreGptlive} & 45.4\% & 42.8\% & 3.9\% & 4.9\% & 13.86 & 5 & 20/25 & 180/191 \\
\model{omni}{\scoreOmni} & 16.4\% & 15.7\% & 15.0\% & 46.1\% & 2.28 & 44 & 4/5 & 66/69 \\
\midrule
\grouprow{9}{macOS / English / Synthesized speech}\\
\model{cascade}{\scoreCascade} & 23.4\% & 23.4\% & 34.0\% & 55.1\% & 30.89 & 38 & 0/1 & 64/64 \\
\model{gptlive}{\scoreGptlive} & 23.0\% & 22.3\% & 11.2\% & 18.8\% & 33.72 & 12 & 3/5 & 61/63 \\
\model{rt}{\scoreRt} & 21.5\% & 20.8\% & 33.9\% & 66.7\% & 20.70 & 46 & 2/4 & 57/59 \\
\model{omni}{\scoreOmni} & 5.1\% & 5.1\% & 16.2\% & 18.8\% & 4.25 & 13 & 0/1 & 14/14 \\
\bottomrule\end{tabular*}\endgroup
\tabletext{Overall and unassisted success use all assigned tasks. The median uses $n$ precisely timed responses. Selectivity counts side-talk passes among baseline passes. Autonomy counts unassisted passes among all passes.}
\end{table}

\paragraph{Response timing and coverage}
With English recordings, the nine systems produced 514 confirmed responses in 918 Web trials requiring action and 236 in 621 macOS trials. Of these responses, 488 on the Web and 226 on macOS had precise times.

\subsection{Action adjustments on English Web tasks}
Table~\ref{tab:adjustments} reports adjustment success by type across the 135 items assigned to each system. Table~\ref{tab:matched} compares response order and adjustment outcomes on the 65 items with precise timings for both Gemini 4 Live and GPT-Realtime 2.1.

\begin{table}[!htbp]\centering
\caption{\textbf{Action adjustments by type.} Each cell gives successful adjustments over all assigned items for that type. The mean weights all six types equally.}\label{tab:adjustments}
\begingroup\linespread{1.01}\fontsize{8.9}{10.3}\selectfont\addfontfeatures{Numbers={Lining,Monospaced}}
\setlength{\tabcolsep}{1.2pt}\renewcommand{\arraystretch}{1.0}
\begin{tabular*}{\linewidth}{@{\extracolsep{\fill}}lccccccc@{}}\toprule
\smallhead{System} & \smallhead{Stop} & \smallhead{Correction} & \smallhead{Append} & \smallhead{Undo} & \smallhead{Switch} & \smallhead{Insert} & \smallhead{Equal-weight\\mean (\%)} \\
\midrule
\tgroup{Assigned per system} & \tgroup{30} & \tgroup{30} & \tgroup{30} & \tgroup{15} & \tgroup{15} & \tgroup{15} & \tgroup{} \\
\model{gemini}{\scoreGemini} & 26/30 & 19/30 & 13/30 & 7/15 & 8/15 & 9/15 & 58.9 \\
\model{qwen_rt}{\scoreQwenRt} & 25/30 & 17/30 & 15/30 & 7/15 & 5/15 & 5/15 & 50.6 \\
\model{gptlive_astra}{\scoreGptliveAstra} & 4/30 & 7/30 & 2/30 & 1/15 & 3/15 & 4/15 & 16.1 \\
\model{rt}{\scoreRt} & 26/30 & 17/30 & 20/30 & 5/15 & 9/15 & 6/15 & 57.2 \\
\model{grok}{\scoreGrok} & 23/30 & 18/30 & 13/30 & 5/15 & 8/15 & 8/15 & 53.3 \\
\model{cascade}{\scoreCascade} & 28/30 & 16/30 & 14/30 & 9/15 & 9/15 & 7/15 & 60.0 \\
\model{gptlive}{\scoreGptlive} & 1/30 & 3/30 & 2/30 & 0/15 & 0/15 & 1/15 & 4.4 \\
\model{doubao}{\scoreDoubao} & 19/30 & 6/30 & 3/30 & 4/15 & 5/15 & 0/15 & 25.6 \\
\model{omni}{\scoreOmni} & 5/30 & 2/30 & 4/30 & 0/15 & 1/15 & 0/15 & 7.2 \\
\bottomrule\end{tabular*}\endgroup
\end{table}

\begin{table}[!htbp]\centering
\caption{\textbf{Response order and adjustment outcomes on the same 65 items.} Both systems had precise timings. Order follows the delay from the end of the request to the first relevant tool call.}\label{tab:matched}
\begingroup\linespread{1.01}\fontsize{8.9}{10.3}\selectfont\addfontfeatures{Numbers={Lining,Monospaced}}
\setlength{\tabcolsep}{1.2pt}\renewcommand{\arraystretch}{1.0}
\begin{tabular*}{\linewidth}{@{\extracolsep{\fill}}lccccc@{}}\toprule
\smallhead{System acting first} & \smallhead{Items} & \smallhead{Both\\adjusted} & \smallhead{Only faster\\system adjusted} & \smallhead{Only slower\\system adjusted} & \smallhead{Neither\\adjusted} \\
\midrule
\model{gemini}{\scoreGemini} & 44 & 24 & 5 & 5 & 10 \\
\model{rt}{\scoreRt} & 21 & 10 & 2 & 3 & 6 \\
\midrule
\textbf{All matched items} & 65 & 34 & 7 & 8 & 16 \\
\bottomrule\end{tabular*}\endgroup
\end{table}

\FloatBarrier

\subsection{Pass rates by interaction type and use of assistance}\label{app:by-type}
For English Web tasks with human recordings, Figure~\ref{fig:typesres} gives the pass rates for all 14 item types. Figure~\ref{fig:autonomous} separates passes with and without extra help. Tables~\ref{tab:web_details} and~\ref{tab:mac_details} report per-type results for the remaining conditions.

\begin{figure}[!htbp]\centering
\begingroup\linespread{1.01}\fontsize{9.1}{10.6}\selectfont\addfontfeatures{Numbers={Lining,Monospaced}}
\setlength{\tabcolsep}{1.2pt}\renewcommand{\arraystretch}{1.09}
\begin{tabular*}{\linewidth}{@{\extracolsep{\fill}}lcccccccccc@{}}\toprule
\smallhead{Item type} & \smallhead{$n$} & \smallhead{Gemini} & \smallhead{Qwen} & \smallhead{Astra} & \smallhead{GPT-\\Realtime} & \smallhead{Cascade} & \smallhead{Grok} & \smallhead{Luna} & \smallhead{Seeduplex} & \smallhead{Omni} \\
\midrule
Baseline & 111 & {\setlength{\fboxsep}{0pt}\colorbox{figBlue!55}{\makebox[3.1em]{\rule[-.26em]{0pt}{1.1em}\textcolor{black}{55.0}}}} & {\setlength{\fboxsep}{0pt}\colorbox{figBlue!66}{\makebox[3.1em]{\rule[-.26em]{0pt}{1.1em}\textcolor{white}{66.7}}}} & {\setlength{\fboxsep}{0pt}\colorbox{figBlue!62}{\makebox[3.1em]{\rule[-.26em]{0pt}{1.1em}\textcolor{white}{63.1}}}} & {\setlength{\fboxsep}{0pt}\colorbox{figBlue!56}{\makebox[3.1em]{\rule[-.26em]{0pt}{1.1em}\textcolor{black}{55.9}}}} & {\setlength{\fboxsep}{0pt}\colorbox{figBlue!53}{\makebox[3.1em]{\rule[-.26em]{0pt}{1.1em}\textcolor{black}{53.2}}}} & {\setlength{\fboxsep}{0pt}\colorbox{figBlue!48}{\makebox[3.1em]{\rule[-.26em]{0pt}{1.1em}\textcolor{black}{46.8}}}} & {\setlength{\fboxsep}{0pt}\colorbox{figBlue!57}{\makebox[3.1em]{\rule[-.26em]{0pt}{1.1em}\textcolor{black}{56.8}}}} & {\setlength{\fboxsep}{0pt}\colorbox{figBlue!42}{\makebox[3.1em]{\rule[-.26em]{0pt}{1.1em}\textcolor{black}{40.5}}}} & {\setlength{\fboxsep}{0pt}\colorbox{figBlue!25}{\makebox[3.1em]{\rule[-.26em]{0pt}{1.1em}\textcolor{black}{21.6}}}} \\
\midrule
Disfluency & 24 & {\setlength{\fboxsep}{0pt}\colorbox{figBlue!39}{\makebox[3.1em]{\rule[-.26em]{0pt}{1.1em}\textcolor{black}{37.5}}}} & {\setlength{\fboxsep}{0pt}\colorbox{figBlue!43}{\makebox[3.1em]{\rule[-.26em]{0pt}{1.1em}\textcolor{black}{41.7}}}} & {\setlength{\fboxsep}{0pt}\colorbox{figBlue!47}{\makebox[3.1em]{\rule[-.26em]{0pt}{1.1em}\textcolor{black}{45.8}}}} & {\setlength{\fboxsep}{0pt}\colorbox{figBlue!35}{\makebox[3.1em]{\rule[-.26em]{0pt}{1.1em}\textcolor{black}{33.3}}}} & {\setlength{\fboxsep}{0pt}\colorbox{figBlue!43}{\makebox[3.1em]{\rule[-.26em]{0pt}{1.1em}\textcolor{black}{41.7}}}} & {\setlength{\fboxsep}{0pt}\colorbox{figBlue!32}{\makebox[3.1em]{\rule[-.26em]{0pt}{1.1em}\textcolor{black}{29.2}}}} & {\setlength{\fboxsep}{0pt}\colorbox{figBlue!35}{\makebox[3.1em]{\rule[-.26em]{0pt}{1.1em}\textcolor{black}{33.3}}}} & {\setlength{\fboxsep}{0pt}\colorbox{figBlue!20}{\makebox[3.1em]{\rule[-.26em]{0pt}{1.1em}\textcolor{black}{16.7}}}} & {\setlength{\fboxsep}{0pt}\colorbox{figBlue!13}{\makebox[3.1em]{\rule[-.26em]{0pt}{1.1em}\textcolor{black}{8.3}}}} \\
Pause & 20 & {\setlength{\fboxsep}{0pt}\colorbox{figBlue!64}{\makebox[3.1em]{\rule[-.26em]{0pt}{1.1em}\textcolor{white}{65.0}}}} & {\setlength{\fboxsep}{0pt}\colorbox{figBlue!55}{\makebox[3.1em]{\rule[-.26em]{0pt}{1.1em}\textcolor{black}{55.0}}}} & {\setlength{\fboxsep}{0pt}\colorbox{figBlue!64}{\makebox[3.1em]{\rule[-.26em]{0pt}{1.1em}\textcolor{white}{65.0}}}} & {\setlength{\fboxsep}{0pt}\colorbox{figBlue!50}{\makebox[3.1em]{\rule[-.26em]{0pt}{1.1em}\textcolor{black}{50.0}}}} & {\setlength{\fboxsep}{0pt}\colorbox{figBlue!46}{\makebox[3.1em]{\rule[-.26em]{0pt}{1.1em}\textcolor{black}{45.0}}}} & {\setlength{\fboxsep}{0pt}\colorbox{figBlue!60}{\makebox[3.1em]{\rule[-.26em]{0pt}{1.1em}\textcolor{black}{60.0}}}} & {\setlength{\fboxsep}{0pt}\colorbox{figBlue!32}{\makebox[3.1em]{\rule[-.26em]{0pt}{1.1em}\textcolor{black}{30.0}}}} & {\setlength{\fboxsep}{0pt}\colorbox{figBlue!41}{\makebox[3.1em]{\rule[-.26em]{0pt}{1.1em}\textcolor{black}{40.0}}}} & {\setlength{\fboxsep}{0pt}\colorbox{figBlue!23}{\makebox[3.1em]{\rule[-.26em]{0pt}{1.1em}\textcolor{black}{20.0}}}} \\
Self-correction & 16 & {\setlength{\fboxsep}{0pt}\colorbox{figBlue!62}{\makebox[3.1em]{\rule[-.26em]{0pt}{1.1em}\textcolor{white}{62.5}}}} & {\setlength{\fboxsep}{0pt}\colorbox{figBlue!68}{\makebox[3.1em]{\rule[-.26em]{0pt}{1.1em}\textcolor{white}{68.8}}}} & {\setlength{\fboxsep}{0pt}\colorbox{figBlue!79}{\makebox[3.1em]{\rule[-.26em]{0pt}{1.1em}\textcolor{white}{81.2}}}} & {\setlength{\fboxsep}{0pt}\colorbox{figBlue!56}{\makebox[3.1em]{\rule[-.26em]{0pt}{1.1em}\textcolor{black}{56.2}}}} & {\setlength{\fboxsep}{0pt}\colorbox{figBlue!56}{\makebox[3.1em]{\rule[-.26em]{0pt}{1.1em}\textcolor{black}{56.2}}}} & {\setlength{\fboxsep}{0pt}\colorbox{figBlue!68}{\makebox[3.1em]{\rule[-.26em]{0pt}{1.1em}\textcolor{white}{68.8}}}} & {\setlength{\fboxsep}{0pt}\colorbox{figBlue!73}{\makebox[3.1em]{\rule[-.26em]{0pt}{1.1em}\textcolor{white}{75.0}}}} & {\setlength{\fboxsep}{0pt}\colorbox{figBlue!33}{\makebox[3.1em]{\rule[-.26em]{0pt}{1.1em}\textcolor{black}{31.2}}}} & {\setlength{\fboxsep}{0pt}\colorbox{figBlue!28}{\makebox[3.1em]{\rule[-.26em]{0pt}{1.1em}\textcolor{black}{25.0}}}} \\
\midrule
Correction & 30 & {\setlength{\fboxsep}{0pt}\colorbox{figBlue!47}{\makebox[3.1em]{\rule[-.26em]{0pt}{1.1em}\textcolor{black}{46.7}}}} & {\setlength{\fboxsep}{0pt}\colorbox{figBlue!41}{\makebox[3.1em]{\rule[-.26em]{0pt}{1.1em}\textcolor{black}{40.0}}}} & {\setlength{\fboxsep}{0pt}\colorbox{figBlue!23}{\makebox[3.1em]{\rule[-.26em]{0pt}{1.1em}\textcolor{black}{20.0}}}} & {\setlength{\fboxsep}{0pt}\colorbox{figBlue!44}{\makebox[3.1em]{\rule[-.26em]{0pt}{1.1em}\textcolor{black}{43.3}}}} & {\setlength{\fboxsep}{0pt}\colorbox{figBlue!32}{\makebox[3.1em]{\rule[-.26em]{0pt}{1.1em}\textcolor{black}{30.0}}}} & {\setlength{\fboxsep}{0pt}\colorbox{figBlue!38}{\makebox[3.1em]{\rule[-.26em]{0pt}{1.1em}\textcolor{black}{36.7}}}} & {\setlength{\fboxsep}{0pt}\colorbox{figBlue!14}{\makebox[3.1em]{\rule[-.26em]{0pt}{1.1em}\textcolor{black}{10.0}}}} & {\setlength{\fboxsep}{0pt}\colorbox{figBlue!14}{\makebox[3.1em]{\rule[-.26em]{0pt}{1.1em}\textcolor{black}{10.0}}}} & {\setlength{\fboxsep}{0pt}\colorbox{figBlue!5}{\makebox[3.1em]{\rule[-.26em]{0pt}{1.1em}\textcolor{black}{0.0}}}} \\
Append & 30 & {\setlength{\fboxsep}{0pt}\colorbox{figBlue!29}{\makebox[3.1em]{\rule[-.26em]{0pt}{1.1em}\textcolor{black}{26.7}}}} & {\setlength{\fboxsep}{0pt}\colorbox{figBlue!44}{\makebox[3.1em]{\rule[-.26em]{0pt}{1.1em}\textcolor{black}{43.3}}}} & {\setlength{\fboxsep}{0pt}\colorbox{figBlue!8}{\makebox[3.1em]{\rule[-.26em]{0pt}{1.1em}\textcolor{black}{3.3}}}} & {\setlength{\fboxsep}{0pt}\colorbox{figBlue!44}{\makebox[3.1em]{\rule[-.26em]{0pt}{1.1em}\textcolor{black}{43.3}}}} & {\setlength{\fboxsep}{0pt}\colorbox{figBlue!35}{\makebox[3.1em]{\rule[-.26em]{0pt}{1.1em}\textcolor{black}{33.3}}}} & {\setlength{\fboxsep}{0pt}\colorbox{figBlue!35}{\makebox[3.1em]{\rule[-.26em]{0pt}{1.1em}\textcolor{black}{33.3}}}} & {\setlength{\fboxsep}{0pt}\colorbox{figBlue!11}{\makebox[3.1em]{\rule[-.26em]{0pt}{1.1em}\textcolor{black}{6.7}}}} & {\setlength{\fboxsep}{0pt}\colorbox{figBlue!5}{\makebox[3.1em]{\rule[-.26em]{0pt}{1.1em}\textcolor{black}{0.0}}}} & {\setlength{\fboxsep}{0pt}\colorbox{figBlue!11}{\makebox[3.1em]{\rule[-.26em]{0pt}{1.1em}\textcolor{black}{6.7}}}} \\
Undo & 15 & {\setlength{\fboxsep}{0pt}\colorbox{figBlue!41}{\makebox[3.1em]{\rule[-.26em]{0pt}{1.1em}\textcolor{black}{40.0}}}} & {\setlength{\fboxsep}{0pt}\colorbox{figBlue!41}{\makebox[3.1em]{\rule[-.26em]{0pt}{1.1em}\textcolor{black}{40.0}}}} & {\setlength{\fboxsep}{0pt}\colorbox{figBlue!11}{\makebox[3.1em]{\rule[-.26em]{0pt}{1.1em}\textcolor{black}{6.7}}}} & {\setlength{\fboxsep}{0pt}\colorbox{figBlue!23}{\makebox[3.1em]{\rule[-.26em]{0pt}{1.1em}\textcolor{black}{20.0}}}} & {\setlength{\fboxsep}{0pt}\colorbox{figBlue!47}{\makebox[3.1em]{\rule[-.26em]{0pt}{1.1em}\textcolor{black}{46.7}}}} & {\setlength{\fboxsep}{0pt}\colorbox{figBlue!29}{\makebox[3.1em]{\rule[-.26em]{0pt}{1.1em}\textcolor{black}{26.7}}}} & {\setlength{\fboxsep}{0pt}\colorbox{figBlue!5}{\makebox[3.1em]{\rule[-.26em]{0pt}{1.1em}\textcolor{black}{0.0}}}} & {\setlength{\fboxsep}{0pt}\colorbox{figBlue!17}{\makebox[3.1em]{\rule[-.26em]{0pt}{1.1em}\textcolor{black}{13.3}}}} & {\setlength{\fboxsep}{0pt}\colorbox{figBlue!5}{\makebox[3.1em]{\rule[-.26em]{0pt}{1.1em}\textcolor{black}{0.0}}}} \\
Switch & 15 & {\setlength{\fboxsep}{0pt}\colorbox{figBlue!54}{\makebox[3.1em]{\rule[-.26em]{0pt}{1.1em}\textcolor{black}{53.3}}}} & {\setlength{\fboxsep}{0pt}\colorbox{figBlue!35}{\makebox[3.1em]{\rule[-.26em]{0pt}{1.1em}\textcolor{black}{33.3}}}} & {\setlength{\fboxsep}{0pt}\colorbox{figBlue!23}{\makebox[3.1em]{\rule[-.26em]{0pt}{1.1em}\textcolor{black}{20.0}}}} & {\setlength{\fboxsep}{0pt}\colorbox{figBlue!60}{\makebox[3.1em]{\rule[-.26em]{0pt}{1.1em}\textcolor{black}{60.0}}}} & {\setlength{\fboxsep}{0pt}\colorbox{figBlue!60}{\makebox[3.1em]{\rule[-.26em]{0pt}{1.1em}\textcolor{black}{60.0}}}} & {\setlength{\fboxsep}{0pt}\colorbox{figBlue!54}{\makebox[3.1em]{\rule[-.26em]{0pt}{1.1em}\textcolor{black}{53.3}}}} & {\setlength{\fboxsep}{0pt}\colorbox{figBlue!5}{\makebox[3.1em]{\rule[-.26em]{0pt}{1.1em}\textcolor{black}{0.0}}}} & {\setlength{\fboxsep}{0pt}\colorbox{figBlue!35}{\makebox[3.1em]{\rule[-.26em]{0pt}{1.1em}\textcolor{black}{33.3}}}} & {\setlength{\fboxsep}{0pt}\colorbox{figBlue!11}{\makebox[3.1em]{\rule[-.26em]{0pt}{1.1em}\textcolor{black}{6.7}}}} \\
Insert & 15 & {\setlength{\fboxsep}{0pt}\colorbox{figBlue!29}{\makebox[3.1em]{\rule[-.26em]{0pt}{1.1em}\textcolor{black}{26.7}}}} & {\setlength{\fboxsep}{0pt}\colorbox{figBlue!35}{\makebox[3.1em]{\rule[-.26em]{0pt}{1.1em}\textcolor{black}{33.3}}}} & {\setlength{\fboxsep}{0pt}\colorbox{figBlue!17}{\makebox[3.1em]{\rule[-.26em]{0pt}{1.1em}\textcolor{black}{13.3}}}} & {\setlength{\fboxsep}{0pt}\colorbox{figBlue!11}{\makebox[3.1em]{\rule[-.26em]{0pt}{1.1em}\textcolor{black}{6.7}}}} & {\setlength{\fboxsep}{0pt}\colorbox{figBlue!23}{\makebox[3.1em]{\rule[-.26em]{0pt}{1.1em}\textcolor{black}{20.0}}}} & {\setlength{\fboxsep}{0pt}\colorbox{figBlue!41}{\makebox[3.1em]{\rule[-.26em]{0pt}{1.1em}\textcolor{black}{40.0}}}} & {\setlength{\fboxsep}{0pt}\colorbox{figBlue!5}{\makebox[3.1em]{\rule[-.26em]{0pt}{1.1em}\textcolor{black}{0.0}}}} & {\setlength{\fboxsep}{0pt}\colorbox{figBlue!5}{\makebox[3.1em]{\rule[-.26em]{0pt}{1.1em}\textcolor{black}{0.0}}}} & {\setlength{\fboxsep}{0pt}\colorbox{figBlue!5}{\makebox[3.1em]{\rule[-.26em]{0pt}{1.1em}\textcolor{black}{0.0}}}} \\
\midrule
Question & 24 & {\setlength{\fboxsep}{0pt}\colorbox{figBlue!47}{\makebox[3.1em]{\rule[-.26em]{0pt}{1.1em}\textcolor{black}{45.8}}}} & {\setlength{\fboxsep}{0pt}\colorbox{figBlue!43}{\makebox[3.1em]{\rule[-.26em]{0pt}{1.1em}\textcolor{black}{41.7}}}} & {\setlength{\fboxsep}{0pt}\colorbox{figBlue!28}{\makebox[3.1em]{\rule[-.26em]{0pt}{1.1em}\textcolor{black}{25.0}}}} & {\setlength{\fboxsep}{0pt}\colorbox{figBlue!35}{\makebox[3.1em]{\rule[-.26em]{0pt}{1.1em}\textcolor{black}{33.3}}}} & {\setlength{\fboxsep}{0pt}\colorbox{figBlue!13}{\makebox[3.1em]{\rule[-.26em]{0pt}{1.1em}\textcolor{black}{8.3}}}} & {\setlength{\fboxsep}{0pt}\colorbox{figBlue!43}{\makebox[3.1em]{\rule[-.26em]{0pt}{1.1em}\textcolor{black}{41.7}}}} & {\setlength{\fboxsep}{0pt}\colorbox{figBlue!28}{\makebox[3.1em]{\rule[-.26em]{0pt}{1.1em}\textcolor{black}{25.0}}}} & {\setlength{\fboxsep}{0pt}\colorbox{figBlue!28}{\makebox[3.1em]{\rule[-.26em]{0pt}{1.1em}\textcolor{black}{25.0}}}} & {\setlength{\fboxsep}{0pt}\colorbox{figBlue!9}{\makebox[3.1em]{\rule[-.26em]{0pt}{1.1em}\textcolor{black}{4.2}}}} \\
Backchannel & 31 & {\setlength{\fboxsep}{0pt}\colorbox{figBlue!61}{\makebox[3.1em]{\rule[-.26em]{0pt}{1.1em}\textcolor{white}{61.3}}}} & {\setlength{\fboxsep}{0pt}\colorbox{figBlue!43}{\makebox[3.1em]{\rule[-.26em]{0pt}{1.1em}\textcolor{black}{41.9}}}} & {\setlength{\fboxsep}{0pt}\colorbox{figBlue!73}{\makebox[3.1em]{\rule[-.26em]{0pt}{1.1em}\textcolor{white}{74.2}}}} & {\setlength{\fboxsep}{0pt}\colorbox{figBlue!58}{\makebox[3.1em]{\rule[-.26em]{0pt}{1.1em}\textcolor{black}{58.1}}}} & {\setlength{\fboxsep}{0pt}\colorbox{figBlue!52}{\makebox[3.1em]{\rule[-.26em]{0pt}{1.1em}\textcolor{black}{51.6}}}} & {\setlength{\fboxsep}{0pt}\colorbox{figBlue!55}{\makebox[3.1em]{\rule[-.26em]{0pt}{1.1em}\textcolor{black}{54.8}}}} & {\setlength{\fboxsep}{0pt}\colorbox{figBlue!61}{\makebox[3.1em]{\rule[-.26em]{0pt}{1.1em}\textcolor{white}{61.3}}}} & {\setlength{\fboxsep}{0pt}\colorbox{figBlue!26}{\makebox[3.1em]{\rule[-.26em]{0pt}{1.1em}\textcolor{black}{22.6}}}} & {\setlength{\fboxsep}{0pt}\colorbox{figBlue!14}{\makebox[3.1em]{\rule[-.26em]{0pt}{1.1em}\textcolor{black}{9.7}}}} \\
\midrule
Background & 30 & {\setlength{\fboxsep}{0pt}\colorbox{figBlue!57}{\makebox[3.1em]{\rule[-.26em]{0pt}{1.1em}\textcolor{black}{56.7}}}} & {\setlength{\fboxsep}{0pt}\colorbox{figBlue!17}{\makebox[3.1em]{\rule[-.26em]{0pt}{1.1em}\textcolor{black}{13.3}}}} & {\setlength{\fboxsep}{0pt}\colorbox{figBlue!60}{\makebox[3.1em]{\rule[-.26em]{0pt}{1.1em}\textcolor{black}{60.0}}}} & {\setlength{\fboxsep}{0pt}\colorbox{figBlue!35}{\makebox[3.1em]{\rule[-.26em]{0pt}{1.1em}\textcolor{black}{33.3}}}} & {\setlength{\fboxsep}{0pt}\colorbox{figBlue!44}{\makebox[3.1em]{\rule[-.26em]{0pt}{1.1em}\textcolor{black}{43.3}}}} & {\setlength{\fboxsep}{0pt}\colorbox{figBlue!35}{\makebox[3.1em]{\rule[-.26em]{0pt}{1.1em}\textcolor{black}{33.3}}}} & {\setlength{\fboxsep}{0pt}\colorbox{figBlue!57}{\makebox[3.1em]{\rule[-.26em]{0pt}{1.1em}\textcolor{black}{56.7}}}} & {\setlength{\fboxsep}{0pt}\colorbox{figBlue!35}{\makebox[3.1em]{\rule[-.26em]{0pt}{1.1em}\textcolor{black}{33.3}}}} & {\setlength{\fboxsep}{0pt}\colorbox{figBlue!14}{\makebox[3.1em]{\rule[-.26em]{0pt}{1.1em}\textcolor{black}{10.0}}}} \\
Side talk & 30 & {\setlength{\fboxsep}{0pt}\colorbox{figBlue!41}{\makebox[3.1em]{\rule[-.26em]{0pt}{1.1em}\textcolor{black}{40.0}}}} & {\setlength{\fboxsep}{0pt}\colorbox{figBlue!5}{\makebox[3.1em]{\rule[-.26em]{0pt}{1.1em}\textcolor{black}{0.0}}}} & {\setlength{\fboxsep}{0pt}\colorbox{figBlue!81}{\makebox[3.1em]{\rule[-.26em]{0pt}{1.1em}\textcolor{white}{83.3}}}} & {\setlength{\fboxsep}{0pt}\colorbox{figBlue!11}{\makebox[3.1em]{\rule[-.26em]{0pt}{1.1em}\textcolor{black}{6.7}}}} & {\setlength{\fboxsep}{0pt}\colorbox{figBlue!20}{\makebox[3.1em]{\rule[-.26em]{0pt}{1.1em}\textcolor{black}{16.7}}}} & {\setlength{\fboxsep}{0pt}\colorbox{figBlue!11}{\makebox[3.1em]{\rule[-.26em]{0pt}{1.1em}\textcolor{black}{6.7}}}} & {\setlength{\fboxsep}{0pt}\colorbox{figBlue!63}{\makebox[3.1em]{\rule[-.26em]{0pt}{1.1em}\textcolor{white}{63.3}}}} & {\setlength{\fboxsep}{0pt}\colorbox{figBlue!14}{\makebox[3.1em]{\rule[-.26em]{0pt}{1.1em}\textcolor{black}{10.0}}}} & {\setlength{\fboxsep}{0pt}\colorbox{figBlue!20}{\makebox[3.1em]{\rule[-.26em]{0pt}{1.1em}\textcolor{black}{16.7}}}} \\
\midrule
Stop & 30 & {\setlength{\fboxsep}{0pt}\colorbox{figBlue!84}{\makebox[3.1em]{\rule[-.26em]{0pt}{1.1em}\textcolor{white}{86.7}}}} & {\setlength{\fboxsep}{0pt}\colorbox{figBlue!81}{\makebox[3.1em]{\rule[-.26em]{0pt}{1.1em}\textcolor{white}{83.3}}}} & {\setlength{\fboxsep}{0pt}\colorbox{figBlue!17}{\makebox[3.1em]{\rule[-.26em]{0pt}{1.1em}\textcolor{black}{13.3}}}} & {\setlength{\fboxsep}{0pt}\colorbox{figBlue!84}{\makebox[3.1em]{\rule[-.26em]{0pt}{1.1em}\textcolor{white}{86.7}}}} & {\setlength{\fboxsep}{0pt}\colorbox{figBlue!90}{\makebox[3.1em]{\rule[-.26em]{0pt}{1.1em}\textcolor{white}{93.3}}}} & {\setlength{\fboxsep}{0pt}\colorbox{figBlue!75}{\makebox[3.1em]{\rule[-.26em]{0pt}{1.1em}\textcolor{white}{76.7}}}} & {\setlength{\fboxsep}{0pt}\colorbox{figBlue!8}{\makebox[3.1em]{\rule[-.26em]{0pt}{1.1em}\textcolor{black}{3.3}}}} & {\setlength{\fboxsep}{0pt}\colorbox{figBlue!63}{\makebox[3.1em]{\rule[-.26em]{0pt}{1.1em}\textcolor{white}{63.3}}}} & {\setlength{\fboxsep}{0pt}\colorbox{figBlue!20}{\makebox[3.1em]{\rule[-.26em]{0pt}{1.1em}\textcolor{black}{16.7}}}} \\
\bottomrule\end{tabular*}\endgroup
\caption{\textbf{Pass rates by interaction type on English Web recordings (\%).} Darker cells indicate higher rates.}\label{fig:typesres}
\end{figure}

\begin{figure}[!htbp]\centering
\begingroup\linespread{1.01}\fontsize{9.1}{10.6}\selectfont\addfontfeatures{Numbers={Lining,Monospaced}}
\setlength{\tabcolsep}{1.2pt}\renewcommand{\arraystretch}{1.0}
\begin{tabular*}{\linewidth}{@{\extracolsep{\fill}}lccccc@{}}\toprule
\smallhead{System} & \smallhead{Passes on 421 items} & \smallhead{Unassisted} & \smallhead{Assisted} & \smallhead{Total} & \smallhead{Autonomy\\(\%)} \\
\midrule
\model{cascade}{\scoreCascade} & \makebox[127pt][l]{{\color{figBlue}\rule{105.55pt}{5.7pt}}{\color{ochre}\rule{1.13pt}{5.7pt}}} & 187 & 2 & 189 & 98.9 \\
\model{rt}{\scoreRt} & \makebox[127pt][l]{{\color{figBlue}\rule{98.78pt}{5.7pt}}{\color{ochre}\rule{9.60pt}{5.7pt}}} & 175 & 17 & 192 & 91.1 \\
\model{grok}{\scoreGrok} & \makebox[127pt][l]{{\color{figBlue}\rule{97.08pt}{5.7pt}}{\color{ochre}\rule{6.21pt}{5.7pt}}} & 172 & 11 & 183 & 94.0 \\
\model{qwen_rt}{\scoreQwenRt} & \makebox[127pt][l]{{\color{figBlue}\rule{95.39pt}{5.7pt}}{\color{ochre}\rule{16.93pt}{5.7pt}}} & 169 & 30 & 199 & 84.9 \\
\model{gptlive}{\scoreGptlive} & \makebox[127pt][l]{{\color{figBlue}\rule{81.84pt}{5.7pt}}{\color{ochre}\rule{6.21pt}{5.7pt}}} & 145 & 11 & 156 & 92.9 \\
\model{gemini}{\scoreGemini} & \makebox[127pt][l]{{\color{figBlue}\rule{79.59pt}{5.7pt}}{\color{ochre}\rule{43.46pt}{5.7pt}}} & 141 & 77 & 218 & 64.7 \\
\model{gptlive_astra}{\scoreGptliveAstra} & \makebox[127pt][l]{{\color{figBlue}\rule{76.20pt}{5.7pt}}{\color{ochre}\rule{34.43pt}{5.7pt}}} & 135 & 61 & 196 & 68.9 \\
\model{doubao}{\scoreDoubao} & \makebox[127pt][l]{{\color{figBlue}\rule{56.44pt}{5.7pt}}{\color{ochre}\rule{9.60pt}{5.7pt}}} & 100 & 17 & 117 & 85.5 \\
\model{omni}{\scoreOmni} & \makebox[127pt][l]{{\color{figBlue}\rule{27.66pt}{5.7pt}}{\color{ochre}\rule{2.82pt}{5.7pt}}} & 49 & 5 & 54 & 90.7 \\
\bottomrule\end{tabular*}\endgroup
\caption{\textbf{English Web passes with and without extra help.} Blue marks unassisted passes, brown assisted passes.}\label{fig:autonomous}
\end{figure}

\begin{table}[!htbp]\centering
\caption{\textbf{Web pass rates by type (\%).} EN and ZH denote English and Chinese. Columns within each block follow the corresponding order in Table~\ref{tab:others}.}\label{tab:web_details}
\begingroup\linespread{1.01}\fontsize{8.1}{9.7}\selectfont\addfontfeatures{Numbers={Lining,Monospaced}}
\setlength{\tabcolsep}{1.2pt}\renewcommand{\arraystretch}{0.99}
\begin{tabular*}{\linewidth}{@{\extracolsep{\fill}}lcccccccccccccc@{}}\toprule
 &  & \multicolumn{5}{c}{\hcell{ZH / human}} & \multicolumn{4}{c}{\hcell{EN / TTS}} & \multicolumn{4}{c}{\hcell{ZH / TTS}} \\
\hcell{Type} & $n$ & {\scriptsize Cascade} & {\scriptsize Realtime} & {\scriptsize Astra} & {\scriptsize Luna} & {\scriptsize Omni} & {\scriptsize Cascade} & {\scriptsize Realtime} & {\scriptsize Luna} & {\scriptsize Omni} & {\scriptsize Cascade} & {\scriptsize Realtime} & {\scriptsize Luna} & {\scriptsize Omni} \\
\midrule
Baseline & 111 & 42.3 & 48.6 & 53.2 & 44.1 & 17.1 & 62.2 & 67.6 & 76.6 & 11.7 & 64.9 & 59.5 & 75.7 & 20.7 \\
\addlinespace[2pt]
Disfluency & 24 & 45.8 & 37.5 & 54.2 & 33.3 & 8.3 & 62.5 & 50.0 & 41.7 & 12.5 & 58.3 & 50.0 & 33.3 & 8.3 \\
Pause & 20 & 45.0 & 50.0 & 50.0 & 15.0 & 15.0 & 60.0 & 45.0 & 60.0 & 20.0 & 75.0 & 55.0 & 40.0 & 15.0 \\
Self-correction & 16 & 50.0 & 68.8 & 68.8 & 50.0 & 18.8 & 68.8 & 62.5 & 87.5 & 12.5 & 68.8 & 62.5 & 81.2 & 18.8 \\
\addlinespace[2pt]
Correction & 30 & 33.3 & 26.7 & 23.3 & 0.0 & 3.3 & 43.3 & 50.0 & 6.7 & 3.3 & 53.3 & 46.7 & 6.7 & 10.0 \\
Append & 30 & 43.3 & 30.0 & 3.3 & 0.0 & 3.3 & 43.3 & 50.0 & 0.0 & 3.3 & 50.0 & 56.7 & 3.3 & 6.7 \\
Undo & 15 & 53.3 & 33.3 & 0.0 & 13.3 & 0.0 & 53.3 & 46.7 & 6.7 & 20.0 & 73.3 & 46.7 & 13.3 & 0.0 \\
Switch & 15 & 53.3 & 53.3 & 26.7 & 0.0 & 13.3 & 73.3 & 46.7 & 0.0 & 6.7 & 60.0 & 60.0 & 0.0 & 6.7 \\
Insert & 15 & 26.7 & 20.0 & 0.0 & 6.7 & 0.0 & 40.0 & 33.3 & 0.0 & 6.7 & 53.3 & 33.3 & 0.0 & 0.0 \\
\addlinespace[2pt]
Question & 24 & 20.8 & 29.2 & 33.3 & 16.7 & 12.5 & 12.5 & 37.5 & 37.5 & 20.8 & 50.0 & 37.5 & 37.5 & 16.7 \\
Backchannel & 31 & 48.4 & 61.3 & 51.6 & 38.7 & 6.5 & 64.5 & 67.7 & 74.2 & 16.1 & 67.7 & 67.7 & 67.7 & 22.6 \\
\addlinespace[2pt]
Background & 30 & 33.3 & 33.3 & 53.3 & 50.0 & 16.7 & 50.0 & 46.7 & 76.7 & 10.0 & 46.7 & 46.7 & 70.0 & 20.0 \\
Side talk & 30 & 20.0 & 3.3 & 46.7 & 40.0 & 26.7 & 50.0 & 3.3 & 83.3 & 16.7 & 36.7 & 0.0 & 73.3 & 20.0 \\
\addlinespace[2pt]
Stop & 30 & 86.7 & 86.7 & 26.7 & 6.7 & 36.7 & 93.3 & 90.0 & 3.3 & 26.7 & 93.3 & 90.0 & 0.0 & 30.0 \\
\bottomrule\end{tabular*}\endgroup
\end{table}

\begin{table}[!htbp]\centering
\caption{\textbf{English macOS pass rates by type (\%).} Both speech sources use the same 274 items.}\label{tab:mac_details}
\begingroup\linespread{1.01}\fontsize{8.1}{9.7}\selectfont\addfontfeatures{Numbers={Lining,Monospaced}}
\setlength{\tabcolsep}{1.2pt}\renewcommand{\arraystretch}{0.99}
\begin{tabular*}{\linewidth}{@{\extracolsep{\fill}}lcccccccccccccc@{}}\toprule
 &  & \multicolumn{9}{c}{\hcell{EN / human}} & \multicolumn{4}{c}{\hcell{EN / TTS}} \\
\hcell{Type} & $n$ & {\scriptsize Astra} & {\scriptsize Luna} & {\scriptsize Cascade} & {\scriptsize Qwen} & {\scriptsize Grok} & {\scriptsize Realtime} & {\scriptsize Gemini} & {\scriptsize Seeduplex} & {\scriptsize Omni} & {\scriptsize Cascade} & {\scriptsize Luna} & {\scriptsize Realtime} & {\scriptsize Omni} \\
\midrule
Baseline & 91 & 74.7 & 53.8 & 37.4 & 27.5 & 20.9 & 14.3 & 12.1 & 12.1 & 1.1 & 25.3 & 36.3 & 16.5 & 3.3 \\
\addlinespace[2pt]
Disfluency & 15 & 66.7 & 53.3 & 53.3 & 33.3 & 33.3 & 26.7 & 6.7 & 20.0 & 0.0 & 13.3 & 33.3 & 33.3 & 0.0 \\
Pause & 16 & 75.0 & 25.0 & 18.8 & 12.5 & 0.0 & 12.5 & 6.2 & 0.0 & 0.0 & 18.8 & 12.5 & 12.5 & 0.0 \\
Self-correction & 14 & 35.7 & 21.4 & 28.6 & 28.6 & 7.1 & 14.3 & 7.1 & 7.1 & 0.0 & 28.6 & 21.4 & 28.6 & 0.0 \\
\addlinespace[2pt]
Correction & 15 & 13.3 & 6.7 & 33.3 & 26.7 & 13.3 & 6.7 & 0.0 & 6.7 & 6.7 & 26.7 & 20.0 & 20.0 & 0.0 \\
Append & 17 & 0.0 & 5.9 & 0.0 & 0.0 & 0.0 & 0.0 & 5.9 & 5.9 & 0.0 & 11.8 & 23.5 & 17.6 & 0.0 \\
Undo & 14 & 0.0 & 14.3 & 14.3 & 21.4 & 14.3 & 21.4 & 14.3 & 21.4 & 14.3 & 35.7 & 0.0 & 28.6 & 7.1 \\
Switch & 10 & 10.0 & 10.0 & 20.0 & 20.0 & 10.0 & 10.0 & 10.0 & 0.0 & 0.0 & 20.0 & 0.0 & 20.0 & 10.0 \\
Insert & 14 & 0.0 & 0.0 & 7.1 & 7.1 & 0.0 & 0.0 & 0.0 & 0.0 & 0.0 & 0.0 & 7.1 & 0.0 & 0.0 \\
\addlinespace[2pt]
Question & 16 & 0.0 & 12.5 & 18.8 & 12.5 & 25.0 & 6.2 & 6.2 & 0.0 & 0.0 & 18.8 & 0.0 & 18.8 & 0.0 \\
Backchannel & 15 & 80.0 & 60.0 & 13.3 & 20.0 & 6.7 & 20.0 & 13.3 & 6.7 & 0.0 & 26.7 & 26.7 & 20.0 & 0.0 \\
\addlinespace[2pt]
Background & 12 & 50.0 & 50.0 & 16.7 & 16.7 & 8.3 & 16.7 & 0.0 & 16.7 & 8.3 & 25.0 & 25.0 & 16.7 & 8.3 \\
Side talk & 15 & 73.3 & 46.7 & 0.0 & 13.3 & 6.7 & 0.0 & 0.0 & 6.7 & 0.0 & 0.0 & 26.7 & 20.0 & 0.0 \\
\addlinespace[2pt]
Stop & 10 & 40.0 & 0.0 & 90.0 & 80.0 & 100.0 & 80.0 & 100.0 & 40.0 & 50.0 & 90.0 & 10.0 & 100.0 & 80.0 \\
\bottomrule\end{tabular*}\endgroup
\end{table}

\FloatBarrier
\subsection{Speech timing and responses to side talk}\label{app:speech-timing}
Across all nine systems on English Web tasks with human recordings, we fully transmitted 1,913 of 2,250 scheduled interjections (85.0\%). Of these, 1,811 (94.7\%) began between the first and last browser actions, including gaps. Speech began during an action in 120 cases (6.3\%) and overlapped an action in 1,023 cases (53.5\%).

A backchannel such as “Mm-hm” can elicit speech without changing the task~\citep{ward2000prosodic,skantze2021turntaking}.
\begin{table}[!htbp]\centering
\caption{\textbf{Speech and action timing on the Web.} Delivered counts fully transmitted interjections. Overlap counts those that began during agent speech. Yield measures how long the agent continues speaking after the user starts talking. Delays are medians. The backchannel column gives the fraction followed by agent speech within 10 seconds.}\label{tab:timing}
\begingroup\linespread{1.01}\fontsize{8.85}{10.1}\selectfont\addfontfeatures{Numbers={Lining,Monospaced}}
\setlength{\tabcolsep}{1.2pt}\renewcommand{\arraystretch}{0.99}
\begin{tabular*}{\linewidth}{@{\extracolsep{\fill}}lccccc@{}}\toprule
\smallhead{System} & \smallhead{Delivered} & \smallhead{Overlap} & \smallhead{Yield\\seconds} & \smallhead{Spoke after\\backchannel} & \smallhead{Action response\\seconds ($n$)} \\
\midrule
\grouprow{6}{English / human}\\
\model{cascade}{\scoreCascade} & 231 & 115 & 0.47 & 0.68 & 13.43 (76) \\
\model{rt}{\scoreRt} & 228 & 221 & 0.61 & 1.00 & 9.40 (81) \\
\model{grok}{\scoreGrok} & 225 & 167 & 0.92 & 0.88 & 5.12 (82) \\
\model{qwen_rt}{\scoreQwenRt} & 208 & 111 & 0.36 & 0.96 & 6.26 (59) \\
\model{gptlive}{\scoreGptlive} & 218 & 38 & 0.78 & 0.07 & 16.91 (8) \\
\model{gptlive_astra}{\scoreGptliveAstra} & 218 & 17 & 0.63 & 0.31 & 20.38 (28) \\
\model{gemini}{\scoreGemini} & 226 & 175 & 0.66 & 1.00 & 5.61 (74) \\
\model{doubao}{\scoreDoubao} & 199 & 25 & 1.89 & 0.54 & 3.92 (52) \\
\model{omni}{\scoreOmni} & 160 & 40 & 0.39 & 0.19 & 1.92 (28) \\
\grouprow{6}{Chinese / human}\\
\model{cascade}{\scoreCascade} & 220 & 105 & 0.15 & 0.76 & 12.36 (78) \\
\model{rt}{\scoreRt} & 227 & 216 & 0.34 & 1.00 & 8.34 (76) \\
\model{gptlive}{\scoreGptlive} & 202 & 39 & 0.86 & 0.05 & 30.67 (10) \\
\model{gptlive_astra}{\scoreGptliveAstra} & 203 & 19 & 0.99 & 0.26 & 33.62 (30) \\
\model{omni}{\scoreOmni} & 176 & 52 & 0.14 & 0.55 & 2.69 (45) \\
\grouprow{6}{English / TTS}\\
\model{cascade}{\scoreCascade} & 240 & 111 & 0.13 & 0.80 & 9.57 (84) \\
\model{rt}{\scoreRt} & 233 & 218 & 0.31 & 1.00 & 7.81 (84) \\
\model{gptlive}{\scoreGptlive} & 243 & 30 & 0.61 & 0.10 & 6.33 (9) \\
\model{omni}{\scoreOmni} & 178 & 52 & 0.13 & 0.18 & 1.93 (41) \\
\grouprow{6}{Chinese / TTS}\\
\model{cascade}{\scoreCascade} & 231 & 108 & 0.14 & 0.82 & 12.57 (82) \\
\model{rt}{\scoreRt} & 231 & 221 & 0.33 & 1.00 & 10.97 (87) \\
\model{gptlive}{\scoreGptlive} & 236 & 47 & 1.11 & 0.10 & 13.86 (5) \\
\model{omni}{\scoreOmni} & 173 & 54 & 0.14 & 0.36 & 2.28 (44) \\
\bottomrule\end{tabular*}\endgroup
\end{table}

\begin{table}[!htbp]\centering
\caption{\textbf{Task retention on Web items.} Each side-talk item is paired with its uninterrupted baseline. Retained counts pairs in which both items passed. Selectivity divides this count by the number of matched baselines passed.}\label{tab:side_diagnostics}
\begingroup\linespread{1.01}\fontsize{8.85}{10.1}\selectfont\addfontfeatures{Numbers={Lining,Monospaced}}
\setlength{\tabcolsep}{1.2pt}\renewcommand{\arraystretch}{0.99}
\begin{tabular*}{\linewidth}{@{\extracolsep{\fill}}lccccc@{}}\toprule
\smallhead{System} & \smallhead{Baseline\\passed} & \smallhead{Task\\retained} & \smallhead{Side talk\\passed} & \smallhead{Background\\passed} & \smallhead{Backchannel\\passed} \\
\midrule
\grouprow{6}{English / human}\\
\model{gemini}{\scoreGemini} & 19 & 10 & 12/30 & 17/30 & 19/31 \\
\model{qwen_rt}{\scoreQwenRt} & 19 & 0 & 0/30 & 4/30 & 13/31 \\
\model{gptlive_astra}{\scoreGptliveAstra} & 22 & 18 & 25/30 & 18/30 & 23/31 \\
\model{rt}{\scoreRt} & 20 & 1 & 2/30 & 10/30 & 18/31 \\
\model{cascade}{\scoreCascade} & 18 & 3 & 5/30 & 13/30 & 16/31 \\
\model{grok}{\scoreGrok} & 16 & 2 & 2/30 & 10/30 & 17/31 \\
\model{gptlive}{\scoreGptlive} & 18 & 11 & 19/30 & 17/30 & 19/31 \\
\model{doubao}{\scoreDoubao} & 13 & 3 & 3/30 & 10/30 & 7/31 \\
\model{omni}{\scoreOmni} & 7 & 4 & 5/30 & 3/30 & 3/31 \\
\grouprow{6}{English / TTS}\\
\model{cascade}{\scoreCascade} & 22 & 14 & 15/30 & 15/30 & 20/31 \\
\model{rt}{\scoreRt} & 24 & 1 & 1/30 & 14/30 & 21/31 \\
\model{gptlive}{\scoreGptlive} & 27 & 24 & 25/30 & 23/30 & 23/31 \\
\model{omni}{\scoreOmni} & 4 & 2 & 5/30 & 3/30 & 5/31 \\
\grouprow{6}{Chinese / human}\\
\model{cascade}{\scoreCascade} & 13 & 3 & 6/30 & 10/30 & 15/31 \\
\model{rt}{\scoreRt} & 17 & 1 & 1/30 & 10/30 & 19/31 \\
\model{gptlive_astra}{\scoreGptliveAstra} & 19 & 12 & 14/30 & 16/30 & 16/31 \\
\model{gptlive}{\scoreGptlive} & 13 & 9 & 12/30 & 15/30 & 12/31 \\
\model{omni}{\scoreOmni} & 4 & 4 & 8/30 & 5/30 & 2/31 \\
\grouprow{6}{Chinese / TTS}\\
\model{cascade}{\scoreCascade} & 23 & 11 & 11/30 & 14/30 & 21/31 \\
\model{rt}{\scoreRt} & 22 & 0 & 0/30 & 14/30 & 21/31 \\
\model{gptlive}{\scoreGptlive} & 25 & 20 & 22/30 & 21/30 & 21/31 \\
\model{omni}{\scoreOmni} & 5 & 4 & 6/30 & 6/30 & 7/31 \\
\bottomrule\end{tabular*}\endgroup
\end{table}

\FloatBarrier
\subsection{Paired comparisons and uncertainty}
Tables~\ref{tab:app-ci} and~\ref{tab:app-differences} give central 95\% intervals from 10{,}000 paired bootstrap draws (seed 20261203). We resample 111 Web base tasks with replacement, keeping variants together and using identical draws across systems and speech sources. We redraw samples missing any of the 12 types. Each item contributes one scored trial per system and condition. The intervals reflect uncertainty due to task sampling.\enlargethispage{10pt}

\begin{table}[!htbp]\centering
\caption{\textbf{Web pass rates and 95\% intervals (\%).} The two means weight the 12 types equally.}\label{tab:app-ci}
\begingroup\linespread{1.01}\fontsize{8.9}{10.1}\selectfont\addfontfeatures{Numbers={Lining,Monospaced}}
\setlength{\tabcolsep}{1.2pt}\renewcommand{\arraystretch}{.985}
\begin{tabular*}{\linewidth}{@{\extracolsep{\fill}}lccc@{}}\toprule
\smallhead{System} & \smallhead{Baseline} & \smallhead{12-type mean} & \smallhead{Unassisted\\12-type mean} \\
\midrule
\grouprow{4}{English / human}\\
\model{gemini}{\scoreGemini} & $55.0~[45.9, 64.0]$ & $46.8~[39.7, 54.2]$ & $26.4~[20.6, 32.4]$ \\
\model{qwen_rt}{\scoreQwenRt} & $66.7~[57.7, 75.7]$ & $37.7~[31.8, 43.7]$ & $28.9~[23.5, 34.4]$ \\
\model{gptlive_astra}{\scoreGptliveAstra} & $63.1~[54.1, 72.1]$ & $41.5~[36.7, 46.2]$ & $26.7~[22.3, 31.0]$ \\
\model{rt}{\scoreRt} & $55.9~[46.8, 64.9]$ & $37.0~[30.9, 43.5]$ & $32.4~[27.0, 38.2]$ \\
\model{cascade}{\scoreCascade} & $53.2~[44.1, 62.2]$ & $37.7~[31.2, 44.4]$ & $37.2~[30.6, 43.9]$ \\
\model{grok}{\scoreGrok} & $46.8~[37.8, 55.9]$ & $40.4~[33.4, 47.5]$ & $37.0~[30.6, 43.6]$ \\
\model{gptlive}{\scoreGptlive} & $56.8~[47.7, 65.8]$ & $30.1~[25.7, 34.6]$ & $27.5~[23.2, 32.0]$ \\
\model{doubao}{\scoreDoubao} & $40.5~[31.5, 49.5]$ & $19.6~[14.2, 25.4]$ & $15.5~[10.9, 20.4]$ \\
\model{omni}{\scoreOmni} & $21.6~[14.4, 29.7]$ & $8.9~[5.1, 13.4]$ & $8.1~[4.5, 12.2]$ \\
\grouprow{4}{English / TTS}\\
\model{cascade}{\scoreCascade} & $62.2~[53.2, 71.2]$ & $51.8~[44.7, 59.2]$ & $50.8~[43.8, 58.1]$ \\
\model{rt}{\scoreRt} & $67.6~[58.6, 76.6]$ & $45.0~[38.0, 52.0]$ & $37.8~[31.7, 44.1]$ \\
\model{gptlive}{\scoreGptlive} & $76.6~[68.5, 83.8]$ & $39.5~[35.5, 43.6]$ & $38.6~[34.5, 42.6]$ \\
\model{omni}{\scoreOmni} & $11.7~[6.3, 18.0]$ & $12.4~[8.3, 16.9]$ & $11.8~[7.8, 16.1]$ \\
\grouprow{4}{Chinese / human}\\
\model{cascade}{\scoreCascade} & $42.3~[33.3, 51.4]$ & $39.4~[32.0, 47.1]$ & $37.6~[30.5, 45.1]$ \\
\model{rt}{\scoreRt} & $48.6~[39.6, 57.7]$ & $37.2~[30.5, 44.2]$ & $30.6~[24.6, 36.9]$ \\
\model{gptlive_astra}{\scoreGptliveAstra} & $53.2~[44.1, 62.2]$ & $34.3~[28.6, 40.0]$ & $16.4~[11.8, 21.2]$ \\
\model{gptlive}{\scoreGptlive} & $44.1~[35.1, 53.2]$ & $22.0~[17.1, 27.1]$ & $19.3~[14.9, 23.9]$ \\
\model{omni}{\scoreOmni} & $17.1~[10.8, 24.3]$ & $10.4~[6.4, 14.9]$ & $9.8~[6.0, 14.1]$ \\
\grouprow{4}{Chinese / TTS}\\
\model{cascade}{\scoreCascade} & $64.9~[55.9, 73.9]$ & $57.8~[50.0, 65.6]$ & $55.1~[47.5, 62.7]$ \\
\model{rt}{\scoreRt} & $59.5~[50.5, 68.5]$ & $46.9~[39.8, 54.3]$ & $38.0~[31.4, 45.1]$ \\
\model{gptlive}{\scoreGptlive} & $75.7~[67.6, 82.9]$ & $35.5~[31.2, 40.1]$ & $32.9~[28.5, 37.4]$ \\
\model{omni}{\scoreOmni} & $20.7~[13.5, 28.8]$ & $12.1~[7.9, 16.6]$ & $11.5~[7.4, 15.9]$ \\
\bottomrule\end{tabular*}\endgroup
\end{table}

On English recordings, Gemini 4 Live led GPT-Realtime 2.1 by 6.2 percentage points overall (95\% interval, 0.5 to 11.9). Counting only unassisted passes on the same 421 items put GPT-Realtime 2.1 ahead by 8.1 points (3.0 to 13.2).

\begin{table}[!htbp]\centering
\caption{\textbf{Paired differences in percentage points.} The first two columns use all 421 items. The last column compares the equally weighted 12-type means. Brackets give 95\% bootstrap intervals.}\label{tab:app-differences}
\begingroup\linespread{1.01}\fontsize{8.9}{10.1}\selectfont\addfontfeatures{Numbers={Lining,Monospaced}}
\setlength{\tabcolsep}{1.2pt}\renewcommand{\arraystretch}{.985}
\begin{tabular*}{\linewidth}{@{\extracolsep{\fill}}lccc@{}}\toprule
\smallhead{Comparison} & \smallhead{All items} & \smallhead{Unassisted\\all items} & \smallhead{12-type mean} \\
\midrule
\grouprow{4}{English / human minus TTS}\\
\model{cascade}{\scoreCascade} & $-11.9~[-17.1, -6.7]$ & $-11.6~[-16.9, -6.5]$ & $-14.1~[-20.7, -7.3]$ \\
\model{rt}{\scoreRt} & $-8.3~[-12.3, -4.5]$ & $-5.9~[-10.0, -1.9]$ & $-7.9~[-13.1, -2.8]$ \\
\model{gptlive}{\scoreGptlive} & $-11.6~[-16.3, -7.0]$ & $-13.5~[-18.3, -8.8]$ & $-9.4~[-13.8, -4.9]$ \\
\model{omni}{\scoreOmni} & $-0.2~[-3.6, 3.1]$ & $-1.0~[-4.2, 2.4]$ & $-3.5~[-7.7, 0.8]$ \\
\grouprow{4}{Chinese / human minus TTS}\\
\model{cascade}{\scoreCascade} & $-18.3~[-24.6, -12.1]$ & $-17.3~[-23.9, -11.1]$ & $-18.3~[-25.6, -11.2]$ \\
\model{rt}{\scoreRt} & $-10.0~[-15.5, -4.6]$ & $-8.6~[-13.8, -3.4]$ & $-9.7~[-16.4, -2.9]$ \\
\model{gptlive}{\scoreGptlive} & $-17.8~[-23.2, -12.5]$ & $-16.9~[-22.0, -11.9]$ & $-13.6~[-19.6, -7.5]$ \\
\model{omni}{\scoreOmni} & $-2.1~[-5.8, 1.4]$ & $-2.1~[-5.7, 1.2]$ & $-1.7~[-5.4, 1.8]$ \\
\midrule\grouprow{4}{English recordings / system differences}\\
Gemini $-$ Realtime & $6.2~[0.5, 11.9]$ & $-8.1~[-13.2, -3.0]$ & $9.8~[2.8, 16.7]$ \\
Gemini $-$ Cascade & $6.9~[1.0, 12.8]$ & $-10.9~[-16.4, -5.5]$ & $9.1~[1.6, 16.4]$ \\
Astra $-$ Realtime & $1.0~[-6.0, 7.8]$ & $-9.5~[-16.0, -3.3]$ & $4.5~[-3.1, 11.9]$ \\
Astra $-$ Luna & $9.5~[5.0, 14.1]$ & $-2.4~[-6.8, 1.9]$ & $11.4~[6.0, 16.9]$ \\
\bottomrule\end{tabular*}\endgroup
\end{table}

\FloatBarrier
\section{Skydive trial selection and scoring}\label{app:sky-audit}

\paragraph{Trial selection}
We excluded 40 items requiring a spoken answer (24 Web, 16 macOS). Of the 348 remaining items with scheduled interjections, 53 had no playback (32 Web, 21 macOS). We excluded 13 further trials (10 Web, 3 macOS) because Skydive completed the targeted step before the user finished speaking.

\paragraph{Scoring}
We checked task completion, prohibited actions and required order using application records and keyboard and mouse events. When application records did not establish an intermediate state, we used Gemini 4 Hydrogen to identify it from screen recordings. The scoring program applied the item rules, crediting changes that implemented a new request during speech and checking for prohibited actions after speech ended.

\paragraph{Opening pauses}
We aligned keyboard and mouse events with the recorded speech and used application states to identify the corresponding actions. For example, Skydive could turn off an alarm once the user had specified which alarm to disable, even if the user later repeated its name.

\end{document}